\pdfoutput=1
\PassOptionsToPackage{table}{xcolor}
\documentclass[10pt,twocolumn,letterpaper]{article}

\usepackage[pagenumbers]{cvpr} 

\usepackage{microtype}

\renewcommand{\paragraph}[1]{\vspace{.5em}\noindent\textbf{#1.}}

\usepackage{xspace}
\newcommand{\paper}[1]{\textsc{DashWorld}\xspace}
\usepackage{soul}
\setuldepth{foobar}

\usepackage{booktabs}
\usepackage{multirow}
\usepackage{makecell}
\usepackage[table]{xcolor}
\usepackage{array}
\usepackage{threeparttable}

\definecolor{DWHeader}{HTML}{DCEAF4}
\definecolor{DWSubHeader}{HTML}{EEF5FA}
\definecolor{DWGroup}{HTML}{F6F8FB}

\newcommand{\best}[1]{\textbf{#1}}
\newcommand{\grouprow}[2]{\rowcolor{DWGroup}\multicolumn{#1}{l}{\textbf{#2}}\\}

\newcommand{\second}[1]{\underline{#1}}

\usepackage{listings}
\definecolor{directblue}{RGB}{39,94,176}
\definecolor{indirectorange}{RGB}{186,90,40}
\definecolor{preservedgreen}{RGB}{55,133,91}
\definecolor{HostedBlue}{HTML}{216784}
\definecolor{LocalOrange}{HTML}{934920}

\usepackage{pifont}

\definecolor{dashCharcoal}{HTML}{243247}

\newcommand{\namecolored}{%
  \textsc{%
    \textcolor{dashCharcoal}{Dash}%
    \textcolor{teal}{World}%
  }\xspace
}

\usepackage{fontawesome5}

\definecolor{cvprblue}{rgb}{0.21,0.49,0.74}
\usepackage[pagebackref,breaklinks,colorlinks,allcolors=cvprblue]{hyperref}

\hypersetup{
  pdftitle={DashWorld: Benchmarking Visual World Modeling on Dashboards},
  pdfauthor={Amirhossein Dabiriaghdam, Amirhossein Abaskohi,
    Mir Rayat Imtiaz Hossain, Adyesha Singhdeo,
    Lele Wang, Giuseppe Carenini},
  pdfkeywords={Visual World Modeling, Dashboards,
    Vision-Language Models, Benchmark}
}

\usepackage{amsmath,amssymb,booktabs,tabularx,array,xcolor}
\usepackage{url}

\title{\namecolored{}: Benchmarking Visual World Modeling on Dashboards}

\author{%
  \textbf{Amirhossein Dabiriaghdam} \quad
  \textbf{Amirhossein Abaskohi} \quad
  \textbf{Mir Rayat Imtiaz Hossain} \\[3pt]
  \textbf{Adyesha Singhdeo} \quad
  \textbf{Lele Wang} \quad
  \textbf{Giuseppe Carenini} \\[8pt]
  University of British Columbia \\[6pt]
  {\small
    \textcolor{teal}{\faLink}\,
    \href{https://dashworldbench.github.io/}
    {\texttt{\textcolor{dashCharcoal}{DashWorldBench.GitHub.io}}}
  }
}

\begin{document}
\maketitle
\begin{abstract}
Interactive dashboards are critical for data analysis in healthcare, business, and other domains. To collaborate effectively in this setting, however, an AI model must do more than understand what a dashboard currently shows: it must predict the visual consequences of an interaction, such as filtering, selection, or navigation, before observing its outcome. In essence, it needs a reliable world model of the dashboard, allowing it to plan and evaluate candidate interactions without executing them. 
Yet whether recent vision-language models (VLMs) and instruction-based image editing (IIE) models can serve as such world models remains largely unexplored. 
To investigate this capability, we introduce \paper{}, a benchmark comprising 188 real-world dashboards across six categories and 12 languages. \paper{} includes five complementary tasks that require models to select, generate, or describe either the outcome of an interaction or the action behind an observed transition.
Experiments on open- and closed-source VLMs and IIE models indicate that 
recognizing the outcome of an interaction is far easier than predicting it and establish \paper{} as a benchmark for advancing interactive dashboard understanding and visual world modeling.
\end{abstract}    
\section{Introduction}
\label{sec:intro}

\begin{figure}[!t]
    \centering
    \includegraphics[width=0.9\linewidth]{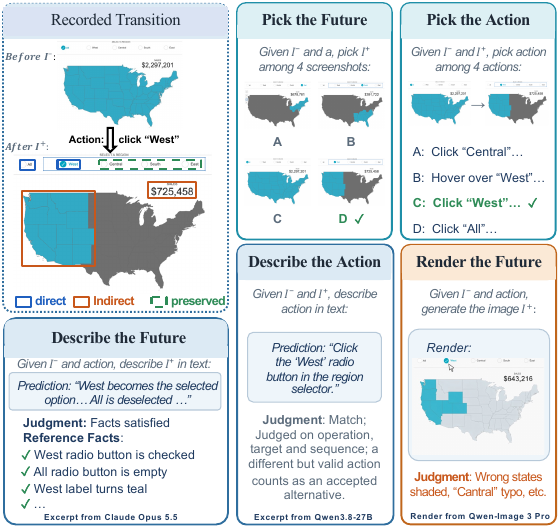}
        \caption{
        \textbf{One recorded transition across the five \paper{} tasks.} Transition: Clicking ``West'' filters a sales map; the change is direct at the filter (\textcolor{directblue}{blue}), propagates to the map and the value (\textcolor{indirectorange}{orange}), and leaves other regions unchanged (\textcolor{preservedgreen}{green}). Pick the Future and Pick the Action choose among four options; Describe the Future is scored against reference facts; Describe the Action is judged on operation, target and sequence, with valid alternatives accepted; Render the Future generates the next state.}
    \label{fig:dw_teaser}
\vspace{-5pt}
\end{figure}

Predicting how environments evolve in response to actions is a central goal of world modeling~\cite{ha2018worldmodels,pmlr-v235-bruce24a,assran2025vjepa2}. While existing approaches primarily explore simulated and physical environments~\cite{pmlr-v235-bruce24a,valevski2025diffusion,nvidia2026cosmos,wayve2025gaia3,gao2026dreamdojo,assran2025vjepa2}, interactive analytical dashboards present distinct challenges. Their visual dynamics depend on underlying data, interaction semantics, and dependencies among visual components~\cite{heer2012interactive,satyanarayan2017vegalite}. Even simple actions, such as selecting a category or adjusting a filter, can affect multiple coordinated views in ways that may not be apparent from the initial screenshot.

Charts and dashboards are widely used for data exploration, monitoring, and decision-making~\cite{8443395}, with applications in healthcare~\cite{10.1093/jamia/ocae158,info:doi/10.2196/77361}, business~\cite{HJELLE2024104011,ZIMMERMANN2024955}, environmental monitoring~\cite{w17020278}, and learning analytics~\cite{Graf2026}. Understanding these visualizations requires more than interpreting static content, as users filter data, select categories, adjust temporal granularity, and navigate between views. For AI models to effectively support such analysis, they must not only interpret the current dashboard state but also anticipate how user interactions transform the displayed information.

Unlike static charts, interactive analytical dashboards consist
of interconnected visualizations, including charts,
maps, tables, filters, and summary statistics~\cite{8443395}. 
Interactions with one component can
affect other components through linked selections
and filtering~\cite{heer2012interactive,satyanarayan2017vegalite}.
Accurately predicting such transitions requires models to reason about the direct and indirect effects of an interaction, and the preservation of unaffected content. 
Generating a visually plausible interface is insufficient if the model
introduces unintended changes. This makes interactive dashboards an ideal testbed for action-conditioned visual state prediction.

Recent benchmarks evaluate VLMs and Instruction-based Image Editing (IIE) models on UI/chart generation, understanding, and reasoning~\cite{li2026gebench,fu2026gui,masry-etal-2025-chartqapro,tang2026chartmuseum}. DashboardQA~\cite{kartha2026dashboardqa} and ChartAct~\cite{huang2026chartactbenchmarkdynamicchart} extend this to interactive visual exploration and question answering. However these benchmarks only evaluate if the model observes the result of each interaction before reasoning about it not whether it could have predicted these changes. We address this gap by evaluating whether models can predict the visual consequences of an interaction without observing its outcome, reflecting their ability to model dashboard dynamics. Such capabilities could enable AI agents to plan interactions without executing them. While related GUI benchmarks explore state-transition prediction and generation~\cite{yang2026evogui,li2026gebench}, analytical dashboards present distinct challenges involving data-dependent changes across coordinated visualizations.

To investigate this, we introduce \textbf{\paper{}}, a benchmark for understanding and predicting interaction-driven changes in 
dashboards. We curate \textbf{188 real-world dashboards} from Tableau Public\footnote{\url{https://public.tableau.com/app/discover/}}, covering \textbf{12 languages} and six domains: 
Business, Environment, Time Series, Learning, Maps, and Health. Human collectors record \textbf{2410} transitions, each comprising an initial screenshot, an action or coherent action sequence, and the resulting screenshot. Our iterative agentic question-generation pipeline retrieves plausible alternatives, evaluates questions for ambiguity and potential shortcuts, and requests supplementary browser interactions when additional evidence is needed. Through this process, the pipeline ultimately constructs evaluation instances grounded in 655 distinct retained transitions.
\paper{} comprises five complementary tasks (Fig. \ref{fig:dw_teaser}): \textbf{Pick the Future}, \textbf{Pick the Action}, \textbf{Render the Future}, \textbf{Describe the Future}, \textbf{Describe the Action}. Together, they evaluate models' ability to recognize, generate, describe, and infer interaction outcomes and actions. For generated screenshots, we separately assess required changes and preservation of unaffected content, as whole-image similarity may obscure localized errors.

We evaluate both open- and closed-source VLMs and IIE models across applicable tasks. While the strongest models achieve near-ceiling multiple-choice accuracy (98.6\% on Pick the Future and 98.3\% on Pick the Action), they capture at most 53.2\% of reference facts in state description, with some high-performing models capturing fewer than a third. In visual prediction, the best editor achieves 53.9\% of required changes, while open-weight editors achieve only 0.8--6.3\%, often reproducing the input.
Our contributions are threefold: \textbf{(I)} We introduce \textbf{\paper{}}, a benchmark of real-world, multilingual dashboards for evaluating interaction dynamics across five complementary tasks. \textbf{(II)} We develop a human- and agent-driven transition collection framework and an agentic question-generation pipeline that combines targeted evidence collection with ambiguity and shortcut checks. \textbf{(III)} We evaluate diverse model families on visual and textual state prediction and action inference, and analyze performance across dashboard languages.

The benchmark and evaluation code will be released through our
\href{https://github.com/DabiriAghdam/DashWorld}{GitHub repository}.
\section{Related Work}
\label{sec:rw}

\textbf{Chart \& Dashboard Understanding.}
Several benchmarks~\cite{masry-etal-2025-chartqapro,tang2026chartmuseum} have evaluated the chart understanding and reasoning capabilities of VLMs on challenging questions involving real-world charts. Other approaches~\cite{mukherjee2025encqa,huang2025evochart} investigate different aspects of chart understanding including multilingual chart understanding~\cite{xu2026polychartqa}. Beyond interpreting existing visualizations, VAMPS~\cite{dabiriaghdam2026vamps} evaluates models'
ability to construct and interpret mathematical visualizations for problem solving. Recent works~\cite{kartha2026dashboardqa,zhang2026dashact, huang2026chartactbenchmarkdynamicchart} have extended these evaluations to interactive charts and dashboards. These benchmarks evaluate the ability of multimodal models and agents to answer questions, predict actions, and reason over interactive visualizations. In a related direction, Dashboard2Code~\cite{niu2026dashboard2code} investigates the reconstruction of executable dashboards while preserving their visual appearance and interactive behavior. While these existing benchmarks focus on question answering, task execution, and reconstruction, \paper{} evaluates predicting dashboard states from user interactions.

\noindent

\textbf{Understanding Interaction Dynamics of GUI.}
Beyond chart understanding, several benchmarks have investigated the ability of multimodal models to understand and interact with GUIs, particularly task execution and navigation~\cite{rawles2025androidworld, lu2025guiodyssey} while others evaluate the grounding capabilities~\cite{sacco2026pointerbench,kim2026igg}. However, these benchmarks primarily focus on identifying interface elements, predicting actions, and completing tasks rather than predicting the resulting interface states. Recent approaches~\cite{li2026mobileworldbench,yang2026evogui,li2026gebench,fu2026gui} have extended these evaluations to GUI world modeling, where models are required to predict how interface states change in response to user actions. While these benchmarks provide insights into GUI world modeling, they do not focus on analytical dashboards, where interactions can affect multiple interconnected visualizations. \paper{} addresses this gap by evaluating interaction outcome prediction and preservation of unaffected visual content.

\noindent
\textbf{Visual World Modeling \& State Prediction.}
Several works have explored visual world modeling~\cite{ha2018worldmodels} in gaming, robotics, and autonomous driving, where models predict how environments evolve in response to actions. Game-based world models~\cite{pmlr-v235-bruce24a, valevski2025diffusion, alonso2024diffusion} generate future visual states based on previous observations and actions. More recent models~\cite{deepmind2026genie4,worldlabs2025marble} explore real-time interactive environments and persistent 3D world generation.
Similarly, robotics-based models~\cite{zhou2025dinowm,assran2025vjepa2,gao2026dreamdojo} learn visual dynamics for prediction and planning, while others~\cite{nvidia2026cosmos, wayve2025gaia3} explore world modeling for physical environments and autonomous driving.
In a related direction, IIE models~\cite{alibaba2026qwenimage3,bfl2026flux3klein,seedream2025seedream} generate and modify visual content based on textual instructions. Although these demonstrate strong capabilities in visual generation and prediction, their ability to predict interaction-driven changes in dashboards remains unexplored. \paper{} evaluates these capabilities by assessing whether generated screenshots reflect the required changes while preserving unaffected parts.
\section{\paper{}}
\label{sec:dashworld}

\paper{} evaluates whether visual models can predict the consequences of user interactions in analytical dashboards. Given an initial screenshot and a user action, a model must reason about the resulting interface state, including changes to directly manipulated elements, effects on linked views, and preservation of unaffected content. We construct the benchmark from human-recorded interactions with real-world dashboards and use an agentic question-generation pipeline to mine alternative outcomes, identify ambiguous questions, and collect additional evidence when needed. The resulting benchmark supports five complementary tasks spanning state recognition, action inference, image generation, and textual prediction.

\begin{figure*}[t]
    \centering
    \includegraphics[width=0.82\linewidth]{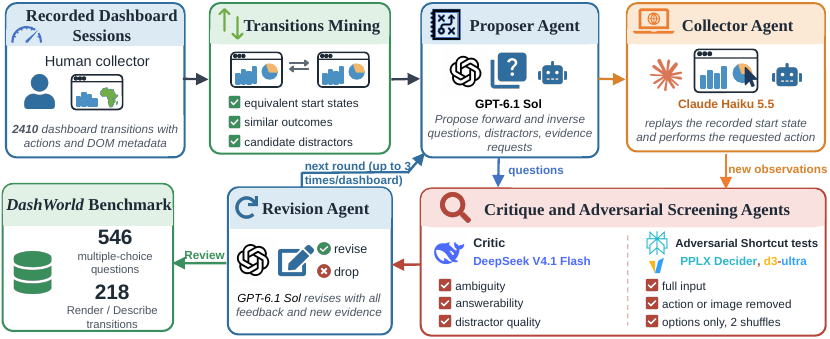}
    \caption{
    \textbf{Agentic question gen.} Recorded human sessions are mined for equivalent start states, similar outcomes and candidate distractors. A proposer (GPT-6.1 Sol) writes questions and may request evidence, which an agent (Haiku 5.5) collects by replaying the start state and performing the requested action. A critic (DeepSeek V4.1) checks ambiguity, answerability and distractor quality, and adversarial shortcut tests (PPLX and d3-ultra decision models) are conducted. Sol revises or discards each question; each dashboard gets up to 3 proposal rounds.}
    \label{fig:dw_qgen}
\end{figure*}

\subsection{Dataset Curation: Dashboards and Transitions}
\label{sec:dw_collection}

\textbf{Dashboard selection.} We selected 188 dashboards from Tableau Public, spanning six categories---Business, Environment, Time Series, Learning, Maps, and Health---and 12 languages: English, German, Russian, French, Thai, Portuguese, Korean, Japanese, Italian, Spanish, Arabic, and Chinese (examples in Fig. \ref{fig:dw_gallery}). Thirteen of the dashboards are French versions of English ones, on which a browser agent reproduced the human-recorded interactions. We select dashboards with interpretable visual encodings and recognizable interaction mechanisms, avoiding unusually complex or highly customized charts whose responses would be difficult even for human users to anticipate. This selection focuses the benchmark on reasoning about dashboard interactions while limiting confounding difficulty from unfamiliar visual representations.

\noindent
\textbf{Recorded transitions.} We develop a browser-based recording tool that captures a screenshot before and after an interaction at a fixed resolution of $1280\times720$. Appendix~\ref{app:dw_collector} details the collector interface, capture and review workflow, state replay and branching, visual change inspection, recorded metadata, and action distributions. All interactions in the initial corpus are performed by humans. An interaction can be a single action or a short sequence of related actions that implements one coherent operation, such as opening a filter menu, searching for a value, and selecting it. We represent each recorded transition as
\begin{equation}
\tau_i = (I_i^{-}, a_i, I_i^{+}, m_i),
\end{equation}
where $I_i^{-}$ and $I_i^{+}$ denote the initial and resulting screenshots, $a_i$ denotes the action or related action sequence, and $m_i$ contains associated metadata, including raw input events, DOM and accessibility snapshots, component information, network responses, and capture diagnostics. In manual recording, screenshots are captured immediately and checked for delayed visual changes; the collector also supports stabilization based on visual consistency and network activity. These metadata support benchmark construction and subsequent evidence collection but are not exposed to evaluated models. Instead, models receive task-specific visual inputs and natural-language action descriptions or candidates, as defined in~\autoref{sec:dw_tasks}.
The initial collection contains 2410 transitions. The recorded interactions cover selection, filtering, navigation, visual reconfiguration, changes in detail level, and interactions across linked views. The broader dashboard action inventory is provided in Appendix~\ref{app:dw_actions}.

\subsection{Agentic Question Generation}
\label{sec:dw_qgen}

Drawing inspiration from the adversarial feedback mechanism, our agentic question-generation pipeline consists of six stages (Fig. \ref{fig:dw_qgen}). First, we retrieve similar recorded transitions to identify equivalent starting states and plausible alternative outcomes. Second, a proposer generates questions and requests additional evidence when the available observations are insufficient. Third, a critic attempts each question and assesses its clarity, answerability, and distractor quality. Fourth, adversarial solvers test both the complete question and versions with critical information removed to identify potential shortcuts. Fifth, a browser agent collects any requested transitions by revisiting the relevant dashboard states and performing targeted interactions. Finally, the proposer revises the question using the collected evidence and evaluation feedback. This process allows up to two additional evidence-collection and revision cycles, after which unresolved questions are discarded. Together, these stages aim to produce well-supported questions that require reasoning about interaction dynamics:

\noindent
\textbf{Transition Mining.} Screenshots of a dashboard are treated as equivalent states when they share view, scroll position and accessibility-tree signature and differ in fewer than $0.1\%$ of pixels. For Pick the Future, the 8-top similar resulting screenshots from the same view serve as distractor candidates, preferring outcomes reached from an equivalent initial state through different actions.

\noindent
\textbf{Proposal \& Critic.} GPT-6.1~Sol~\citep{openai2026gpt61sol} proposes forward questions (initial state and action $\rightarrow$ result) and inverse questions (initial and resulting states $\rightarrow$ action), each with one correct option and three distractors; Pick the Action distractors are alternative action descriptions, preferably grounded in other recorded interactions. If needed, the proposer can request targeted interactions to collect additional observations. DeepSeek V4.1 Flash~\cite{deepseekai2026deepseekv41flashpushinglimitskv} attempts each question and assesses ambiguity, answerability and distractor quality, independently of whether its own answer is correct. Its assessment is then fed back to Sol to guide question refinement in subsequent iterations.

\noindent
\textbf{Adversarial Shortcut Tests.} PPLX Decider v1.2~\cite{perplexity2026pplxdecider} and d3-ultra~\cite{d3ultra_2026} answer each question with full input and with the action, an image, or everything but the options removed, twice with shuffled options; questions solved under an ablation in both trials are flagged.  These flags are fed back to Sol to guide revisions addressing answer leakage, and cues unrelated to the queried interaction.

\noindent
\textbf{Evidence collection \& Revision.} When requested by the proposer, a collector agent (Claude Haiku~5.5~\citep{anthropic2026haiku55}) records new transitions by deterministically replaying VLM-verified initial states and executing the specified actions. The proposer revises or drops questions based on feedback, followed by reassessment for up to three rounds per dashboard.

\subsection{Benchmark Tasks}
\label{sec:dw_tasks}

We construct five benchmark tasks from a curated set of recorded
dashboard transitions, with each task defined by its inputs and
expected outputs. Three tasks evaluate forward dynamics by
predicting, describing, or rendering the resulting dashboard state,
while two evaluate inverse dynamics by identifying or describing
the action responsible for an observed transition.
The two multiple-choice tasks comprise 546 questions, while the
remaining three tasks share 218 selected transitions.
Since individual transitions may support multiple tasks, the
number of task instances exceeds the number of distinct transitions. We also conduct a human evaluation to assess
the quality of benchmark instances, with the methodology
and results detailed in Appendix \ref{app:dw_human_eval}.

\noindent
\textbf{Pick the Future.} Given $I^{-}$ and $a$, the model selects the correct resulting screenshot $I^{+}$ from four candidate screenshots
drawn from recorded dashboard states. This task evaluates whether a model can distinguish the actual visual consequences of an action from plausible alternative outcomes.

\noindent
\textbf{Pick the Action.} Given $I^{-}$ and $I^{+}$, the model selects the action
or action sequence responsible for the observed transition
from four candidate actions. The critic and adversarial decision models identify ambiguous questions arising from visually indistinguishable action outcomes.

\noindent
\textbf{Render the Future.} Given $I^{-}$ and $a$, the model generates the resulting screenshot $\widehat{I}^{+}$. Successful predictions must reproduce the interaction's both direct and propagated effects while preserving unaffected content. This task directly evaluates image-generating and IIE models.

\noindent
\textbf{Describe the Future.} Given $I^{-}$ and $a$, the model produces a textual description of the resulting state. Unlike Pick the Future, this task requires describing expected visual changes without candidate outcomes.

\noindent
\textbf{Describe the Action.} Given $I^{-}$ and $I^{+}$, the model describes the action or related action sequence responsible for the transition in free-form text. This task tests action inference without a predefined candidate list.

\subsection{Diagnostic Subsets and Language Coverage}
\label{sec:dw_diagnostics}

\noindent
\textbf{Diagnostic subsets.}
\paper{} includes nine no-op transitions, in which the action produces no meaningful change (e.g., a disabled control or reselecting the current value); all nine appear in each of the five tasks and test whether models avoid predicting or generating unwarranted changes. Dashboards span 12 languages; we analyze both subsets in \autoref{sec:dw_results_diagnostics} (per-language counts in \autoref{tab:dw_languages}).

\begin{figure*}[!t]
  \centering
  \includegraphics[width=0.85\textwidth]{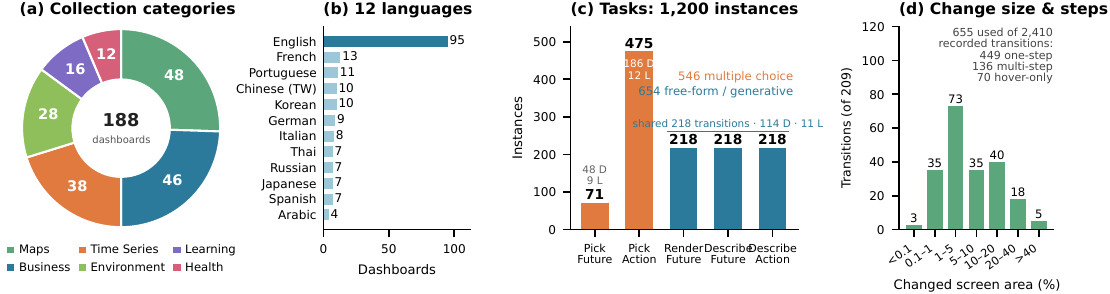}
  \caption{\textbf{\paper{} at a glance.} (a) The 188 dashboards by collection category. (b) Dashboards per language. (c) Evaluation instances per task, with the number of dashboards (D) and languages (L) each covers; the three generative tasks share 218 transitions. (d) Share of the screen that changes in the 209 non-diagnostic shared transitions, and interaction steps in the 655 source transitions used (of 2410 recorded).}
  \label{fig:dw_glance}
\end{figure*}

\subsection{Statistics}
\label{sec:dw_statistics}
Fig. \ref{fig:dw_glance} summarizes the collection and the evaluation size and coverage of each task.
\paper{} contains 188
dashboard instances spanning 12 languages. The collection
archive contains 2410 recorded transition entries, excluding reconstruction replays performed during
question generation.
The final evaluation draws on 655 distinct source
transitions.

The benchmark comprises 1200 evaluation instances
across five tasks. Our agentic question-generation
pipeline produces 543 multiple-choice questions,
supplemented by 18 no-op questions (each of the nine no-op transitions in both multiple-choice tasks) and 37
French counterparts, yielding 598 questions. After manual review, we flagged low-quality questions and removed 52 questions that were ambiguous, flawed, shortcut-prone, or too easy to be informative: 48  Pick the Action questions, and 4 Pick the Future questions. The final benchmark contains 546 questions: 71 for Pick the Future and 475 for Pick the Action.
Nine diagnostic scenarios test unchanged states. 

For the three generative tasks, we
construct a shared set of 218 transitions by retaining
all 71 Pick the Future interactions and selecting 147
additional transitions stratified by action type and
magnitude of visual change. These transitions are used for
Render the Future, Describe the Future, and Describe
the Action. All diagnostic and translated instances are included
in the reported task totals.
Task-specific transition counts are deduplicated within
each task, but may overlap across tasks. Consequently,
the number of evaluation instances exceeds the number
of distinct source transitions. Breakdowns of
collection provenance, language coverage, and evaluation
composition are provided in
Appendix \ref{sec:dw_extended_stats}.

\begin{figure*}[!ht]
    \centering
    \includegraphics[width=0.85\textwidth]{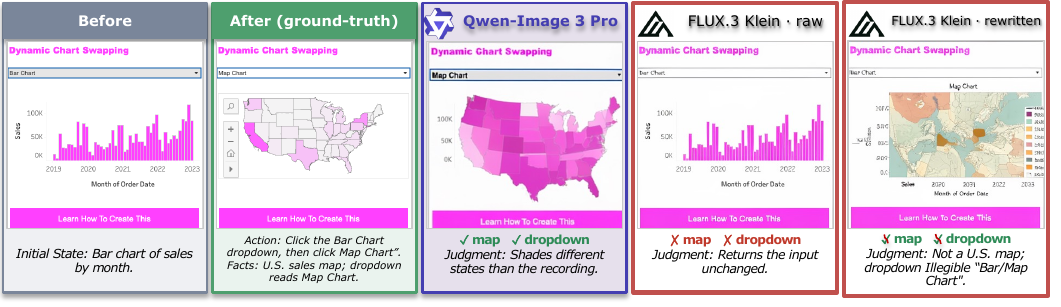}
        \caption{\textbf{Render the Future example} (crop of one panel). Action: ``click the Bar Chart dropdown, then click Map Chart''. Green ticks (\textcolor{preservedgreen}{\checkmark}) and red crosses (\textcolor{red!70!black}{\ding{55}}) indicate the judges' verdicts on the two change facts.} 
        
    \label{fig:dw_qualitative}
\end{figure*}

\subsection{Experimental Settings}
\label{sec:dw_experimental_settings}

\noindent
\textbf{Models.} We evaluate 22 VLMs (with and without reasoning where applicable; 33 configurations) from the Qwen, Gemma, Claude, Gemini, GPT and other families \cite{bai2025qwen3vl,gemma2026gemma4,anthropic2026haiku55,comanici2025gemini,anthropic2026sonnet55,anthropic2026opus55} on the multiple-choice tasks, Describe the Future and Describe the Action. All models receive the same task-specific inputs and instructions. Multiple-choice replies without a valid answer count as incorrect. For Render the Future, we evaluate 29 IIE configurations from the FLUX, Qwen-Image, Seedream, Nano Banana and GPT Image families \cite{labs2025flux,bfl2026flux3klein,wu2025qwen,zhao2026qwen,seedream2025seedream,deepmind2026nanobanana21,openai2026gptimageprompting}, given the initial screenshot and the action; where an editor ships an official prompt rewriter, we also evaluate the rewritten instruction. Detailed settings are in Appendix~\ref{app:dw_experimental_settings}.

\noindent
\textbf{Reference facts.} Free-form and generated predictions are scored against atomic facts about the resulting state, written by GPT-6.1~Sol from the screenshots and the action, critiqued by DeepSeek V4.1 Flash and Sol revised. A change fact is kept only if the decision models (PPLX Decider V1.2 and d3-ultra) confidently judge it false before and true after the interaction. Facts are labeled \emph{change} or \emph{preservation}, and by predictability from the initial screenshot and action: \emph{exact} (E), \emph{trend} (T: the component and direction are predictable but the value depends on hidden data, so T facts are scored through a value-free restatement), or not predictable (not scored). We score 622 change facts (233 E, 389 T). References for the nine no-op transitions are written manually.

\noindent
\textbf{Judges.} PPLX Decider v1.2 and d3-ultra judge each fact independently; a verdict is accepted only when both assign $P(\text{yes})>0.65$ or both $P(\text{yes})<0.35$. Every remaining question is decided by a third judge, Qwen3.5-27B~\cite{qwen2026qwen35} with reasoning.
Describe the Future judges see only the description and the fact; Render judges see the initial and generated screenshots and the action. 
For Describe the Action, a prediction is a \emph{match} if it agrees with the recorded operation and target, and an \emph{accepted alternative} if it is a different concrete action that would produce the observed change. \emph{Completeness} asks whether a description captures the important visible changes. 
Appendix~\ref{app:judge_protocol} gives the prompts and a human evaluation of judge outputs.

\noindent
\textbf{Image metrics.} For Render the Future we also report PSNR, SSIM and LPIPS against the true resulting screenshot, precision and recall of the changed region, and OCR text preservation (Appendix~\ref{app:dw_experimental_settings}). Whole-image similarity can hide a missed change, so these complement rather than replace the fact-based rates.

For Describe the Future, fact-level judgments
compare the generated description against
reference facts without providing the screenshots
to the fact-satisfaction judge. Satisfaction
and contradiction judgments are combined to
evaluate factual coverage and correctness.
Describe the Action is evaluated separately
through agreement with the recorded action,
plausibility given the observed transition,
and acceptance of semantically valid alternative
actions.
We conduct validation controls for the automated
judges and provide a human evaluation of judge outputs. The complete judge prompts,
aggregation rules, validation results, and
task-specific evaluation protocols are provided
in Appendix~\ref{app:judge_protocol}.

\noindent
\textbf{Image generation.} For Render the Future, judges examine the
initial and generated screenshots, the interaction
description, and a reference fact, without
observing the ground-truth.  We separately assess the changes using satisfaction judgments and evaluate preservation of unaffected content. The two are reported separately as whole image similarity is ineffective when only small amount of pixels change.

\noindent
\textbf{Prompts.}
Prompt templates for all tasks, judges, and the question-generation pipeline are given in Appendix \ref{app:dw_prompts}.
\section{Experiments \& Results}
\label{sec:dw_results}
We evaluate the ability of VLMs and IIE
models to understand and predict interaction-driven
state changes in dashboards. Our analysis
examines five complementary capabilities:
recognizing interaction outcomes, inferring
actions, describing state transitions and interactions in free-form text, and generating the resulting visual state.
We additionally investigate model behavior on
diagnostic cases and across dashboard languages.

\subsection{Multiple-Choice Prediction}
\label{sec:dw_results_mcq}

\begin{table*}[t]
\centering
\scriptsize
\setlength{\tabcolsep}{2.5pt}
\caption{Main results (\%). N / R: without / with reasoning (if applicable, otherwise --). Selected models; all are in \autoref{tab:dw_results_mcq_full} and \autoref{tab:dw_results_freeform_full}. \textbf{Multiple choice}: accuracy on Pick the Future (PtF, 71 questions) and Pick the Action (PtA, 475); replies without a valid answer count as incorrect. \textbf{Describe the Future}: Sat.\ = satisfied share of the 622 change facts (E: 233, T: 389); Contr.\ = contradicted change facts; Pres.\,C.\ = contradicted share of the 396 preservation facts; Compl.\ = share of 209 descriptions capturing the important visible changes. \textbf{Describe the Action}: Valid = matches plus accepted alternatives over the 209 changed transitions; No-op (both tasks): count of the 9 no-op transitions recognized as unchanged. Failed generations count as incorrect.}
\label{tab:dw_results_mcq}
\label{tab:dw_results_freeform}
\begin{threeparttable}
\begin{tabular}{@{}lccccccccccc@{}}
\toprule
\rowcolor{DWHeader}
& \multicolumn{2}{c}{\textbf{Multiple choice}} & \multicolumn{7}{c}{\textbf{Describe the Future}} & \multicolumn{2}{c}{\textbf{Describe the Action}} \\
\cmidrule(lr){2-3}\cmidrule(lr){4-10}\cmidrule(lr){11-12}
\rowcolor{DWSubHeader}
\textbf{Model} & \textbf{PtF} & \textbf{PtA} & \textbf{Sat.} & \textbf{E} & \textbf{T} & \textbf{Contr.}$\downarrow$ & \textbf{Pres.\,C.}$\downarrow$ & \textbf{Compl.} & \textbf{No-op} & \textbf{Valid} & \textbf{No-op} \\
\midrule
\grouprow{12}{Hosted/API models}
Claude Opus 5.5              & -- / \second{97.2} & -- / \best{98.3} & -- / \best{53.2} & -- / \best{72.5} & -- / \best{41.6} & -- / 6.6 & -- / 1.8 & -- / \best{86.1} & -- / \second{8} & -- / 94.7 & -- / \best{8} \\
Claude Sonnet 5.5            & -- / 95.8 & -- / 95.6 & -- / \second{50.3} & -- / \second{67.0} & -- / \second{40.4} & -- / 5.3 & -- / 2.8 & -- / \second{85.2} & -- / 7 & -- / 84.2 & -- / \best{8} \\
Claude Haiku 5.5             & 91.5 / 93.0 & 91.2 / 94.7 & 32.5 / 39.7 & 48.1 / 54.5 & 23.1 / 30.9 & 11.1 / 8.0 & \best{1.3} / 2.8 & 75.1 / 75.1 & 5 / 7 & 79.4 / 84.7 & \best{8} / \best{8} \\
GPT-6.1 Terra                & \best{98.6} / 94.4 & 97.7 / \second{98.1} & 25.2 / 28.0 & 45.5 / 51.5 & 13.1 / 13.9 & \second{3.9} / 6.6 & 2.0 / \second{1.5} & 69.4 / 75.6 & 7 / \best{9} & \best{97.1} / \second{96.2} & \best{8} / \best{8} \\
GPT-6 Luna                   & 73.2 / 93.0 & 80.6 / 93.5 & 15.4 / 27.0 & 31.3 / 49.4 & 5.9 / 13.6 & 16.6 / \best{3.1} & 2.8 / 2.8 & 46.9 / 73.2 & 6 / 6 & 90.9 / 95.2 & \best{8} / \best{8} \\
Gemini 4 Argon               & -- / 94.4 & -- / 97.9 & -- / 40.0 & -- / 48.5 & -- / 35.0 & -- / 37.6 & -- / 2.5 & -- / 56.9 & -- / \second{8} & -- / 78.5 & -- / \best{8} \\
Gemini 3.8 Flash             & -- / \best{98.6} & -- / 95.8 & -- / 40.7 & -- / 48.9 & -- / 35.7 & -- / 22.2 & -- / 4.8 & -- / 62.2 & -- / 6 & -- / 86.1 & -- / \best{8} \\
\midrule
\grouprow{12}{Local models}
Qwen3.8-27B                  & 76.1 / \best{90.1} & \second{86.3} / \best{92.6} & 29.7 / \best{41.3} & 30.0 / \best{50.2} & 29.6 / \second{36.0} & 30.2 / 24.0 & 8.6 / 5.8 & 51.7 / \best{61.7} & 0 / \best{6} & 85.2 / \best{91.4} & \second{8} / \second{8} \\
Qwen3.6-35B                  & 66.2 / \second{78.9} & 79.6 / 76.8 & 27.8 / \second{38.9} & 27.5 / 32.6 & 28.0 / \best{42.7} & 29.7 / 19.3 & 5.6 / 6.3 & 47.9 / 47.9 & 3 / 2 & 84.2 / 86.6 & \second{8} / 7 \\
Qwen3.5-9B                   & 64.8 / 64.8 & 77.7 / 76.2 & 23.5 / 26.4 & 23.2 / 26.6 & 23.6 / 26.2 & 30.9 / \best{13.7} & \best{4.3} / 6.1 & 45.9 / 39.2 & 2 / 1 & 74.2 / 84.2 & \second{8} / 7 \\
Qwen3-VL-32B                 & 70.4 / 67.6 & 80.4 / 77.3 & 24.4 / 31.4 & 26.2 / \second{35.2} & 23.4 / 29.0 & 29.6 / 24.1 & \second{5.3} / 11.6 & 48.8 / 53.6 & \second{4} / 3 & 79.4 / 88.0 & \best{9} / 7 \\
Gemma-4 31B                  & 69.0 / \second{78.9} & 80.8 / 83.4 & 27.5 / 28.9 & 28.8 / 31.8 & 26.7 / 27.3 & 17.8 / 19.9 & 7.6 / 7.8 & 54.5 / 52.1 & 2 / 2 & 75.6 / \second{88.5} & \best{9} / \best{9} \\
Gemma-4 26B                  & 47.9 / 38.0 & 71.6 / 66.1 & 25.7 / 28.8 & 27.5 / 30.5 & 24.7 / 27.8 & 17.4 / 17.5 & 7.3 / 7.3 & \second{56.9} / 48.3 & 1 / 3 & 60.8 / 85.2 & \best{9} / \best{9} \\
Gemma-4 12B                  & 53.5 / 43.7 & 68.4 / 57.3 & 20.4 / 30.1 & 20.2 / 21.9 & 20.6 / 35.0 & 21.1 / \second{16.4} & 7.1 / 8.1 & 42.1 / 41.6 & \second{4} / 3 & 57.4 / 69.9 & \best{9} / \best{9} \\
\bottomrule
\end{tabular}
\end{threeparttable}
\end{table*}

We first evaluate VLMs on Pick the Future and
Pick the Action, comprising 71 and 475 questions,
respectively. Both tasks present four candidate
answers, and we report
accuracy for each task separately, counting
invalid or missing predictions as incorrect.
\autoref{tab:dw_results_mcq} compares the evaluated
models, including reasoning and non-reasoning
configurations where available.

\noindent
\textbf{Strong recognition performance.}
The strongest hosted models are near ceiling achieving around 95\%+ accuracy on both Pick the Future and Pick the Action. The best local model, Qwen3.8-27B with reasoning, reaches 90.1\% and 92.6\%. These results show that VLMs can recognize interaction outcomes and infer the underlying actions causing the change in dashboard. However, performance varies considerably across models, particularly smaller local ones.

\subsection{Free-Form Prediction}
\label{sec:dw_results_describe}

We next evaluate whether models can describe dashboard
interaction dynamics without multiple-choice candidates. Describe the Future requires predicting the visual
consequences of a specified action, while Describe the
Action requires inferring the action responsible for
an observed state transition. Both tasks contain 218
instances.

\noindent
\textbf{Predicting interaction consequences.}
Free-form prediction separates models far more than multiple choice (\autoref{tab:dw_results_freeform}). Claude Opus 5.5 satisfies 53.2\% of the 622 reference facts and Claude Sonnet 5.5 50.3\%; the best local model, Qwen3.8-27B with reasoning (41.3\%), is fourth of 33 configurations. Exact facts are much easier than data-dependent ones: Claude Opus 5.5 satisfies 72.5\% of E facts but 41.6\% of T facts. In contrast to the high
multiple-choice recognition accuracy of leading
models, these results reveal substantial limitations
in explicitly describing the consequences of
dashboard interactions. This gap could be attributed to the fact that the dynamics of a dashboard is hard to predict even for the frontier models on a standard dashboard.

\noindent
\textbf{Choosing is not describing.}
Strong multiple-choice performance does not transfer to free-form prediction (\autoref{fig:dw_recog_describe}). For
Claude Opus 5.5, 249 reference facts
are judged insufficiently described, while 41
are contradicted by its predictions. GPT-6.1 Terra and GPT-6 Luna reach 93--98\% on both multiple-choice tasks, yet satisfy only 28.0\% and 27.0\% of the facts. Their errors are omissions rather than contradictions: they contradict 41 and 19 facts but leave 407 and 433 insufficiently addressed. They also write the shortest descriptions (median 68--84 words vs.\ 182--570 for every other configuration). Descriptions rarely contradict content that should stay unchanged (1.3--11.6\% of preservation facts). This suggests
that omissions and insufficient specificity, rather
than explicitly incorrect claims alone, are important
sources of error in free-form prediction. 

\noindent
\textbf{Inferring actions without candidates.}
Describe the Action evaluates whether models can
identify a valid action from the observed before
and after states. GPT-6.1 Terra names a valid action for 203 of the 209 changed transitions (97.1\%), followed by GPT-6.1 Terra with reasoning (201); the best local configuration, Qwen3.8-27B with reasoning, reaches 191 (91.4\%). Models reach validity differently: Claude Opus 5.5 mostly reproduces the recorded action (137 matches, 61 accepted alternatives), whereas GPT-6.1 Terra mostly proposes other valid actions (69 matches, 134 alternatives), so matching the recording understates models that infer a different but sufficient action. Per criterion (\autoref{tab:dw_dta_criteria}), models differ most in causal plausibility (41.1--100.0\%) and target agreement (34.9--87.4\%), and step sequence is the hardest agreement criterion for 28 of the 33 configurations.

\noindent
\textbf{Effects of reasoning and completeness.}

For Qwen3.8-27B, reasoning raises Describe the Future satisfaction from 29.7\% to 41.3\% and Describe the Action validity from 85.2\% to 91.4\%. Completeness, whether a description captures the important visible changes, is lower than validity: Claude Opus 5.5 reaches 86.1\%, and the best local model, Qwen3.8-27B with reasoning, 61.7\%.

\begin{table*}[!t]
\centering
\scriptsize
\setlength{\tabcolsep}{3pt}
\caption{Render the Future results (\%, except PSNR/SSIM/LPIPS). Change facts: satisfied share of the 622 change facts (E: 233, T: 389). Preservation: share of the 395 preservation facts kept, and of before-image text anchors read correctly by OCR. Whole image: PSNR, SSIM and LPIPS against the true resulting screenshot. Changed region: precision and recall of the predicted changed pixels against the true changed region. For FLUX.3 Klein, FLUX.2 Klein 9B and Qwen Image 2.1 Turbo, R / I = raw action / instruction rewritten (prompt upsampling) before editing; all other models receive the raw action. Copy input returns the initial screenshot unchanged; its OCR is the unedited screenshot after each editor's resize round trip (range over editors), and its precision is undefined because nothing changes.}
\label{tab:dw_results_render}
\begin{threeparttable}
\begin{tabular}{@{}lcccccccccc@{}}
\toprule
\rowcolor{DWHeader}
& \multicolumn{3}{c}{\textbf{Change facts}} & \multicolumn{2}{c}{\textbf{Preservation}} & \multicolumn{3}{c}{\textbf{Whole image}} & \multicolumn{2}{c}{\textbf{Changed region}} \\
\cmidrule(lr){2-4}\cmidrule(lr){5-6}\cmidrule(lr){7-9}\cmidrule(lr){10-11}
\rowcolor{DWSubHeader}
\textbf{Model} & \textbf{All} & \textbf{E} & \textbf{T} & \textbf{Facts} & \textbf{OCR} & \textbf{PSNR}$\uparrow$ & \textbf{SSIM}$\uparrow$ & \textbf{LPIPS}$\downarrow$ & \textbf{Prec.} & \textbf{Rec.} \\
\midrule
\grouprow{11}{Hosted / API models}
Qwen Image 3 Pro                   & \best{53.9} & \second{60.1} & \best{50.1} & 89.6 & 69.6 & 17.55 & 0.768 & 0.254 & 27.7 & 74.3 \\
Nano Banana 2.1                    & \second{47.6} & 49.4 & \second{46.5} & 90.4 & 86.6 & 17.60 & 0.785 & 0.190 & 27.8 & 72.3 \\
GPT Image 2.6 Sunburst             & 24.9 & 27.5 & 23.4 & \second{93.9} & 85.2 & \second{19.64} & \second{0.863} & \second{0.169} & 27.8 & 50.5 \\
FLUX.3 Image                       & 46.6 & \best{62.2} & 37.3 & 92.9 & \best{89.6} & 17.82 & 0.800 & 0.187 & \second{28.0} & 68.5 \\
Seedream 5.0 Pro                   & 26.1 & 30.9 & 23.1 & 90.6 & \second{88.5} & \best{21.17} & \best{0.891} & \best{0.157} & \best{30.5} & 40.6 \\
MAI Image 2.6                      & 21.4 & 30.0 & 16.2 & \best{94.4} & 42.4 & 13.53 & 0.622 & 0.453 & 23.3 & \best{83.7} \\
Muse Image                         & 33.1 & 36.0 & 31.4 & 87.1 & 83.3 & 15.93 & 0.722 & 0.262 & 27.2 & \second{76.3} \\
\midrule
\grouprow{11}{Local models}
FLUX.2 Dev                         & 3.4 & 7.3 & 1.0 & 87.6 & \second{91.6} & \second{21.34} & \best{0.900} & 0.155 & 27.3 & 20.2 \\
FLUX.3 Klein                       & 2.2 / \best{19.3} & 4.3 / \best{27.0} & 1.0 / \best{14.6} & 94.2 / 89.4 & 90.2 / 88.3 & \best{21.37} / 20.40 & 0.891 / 0.881 & \best{0.151} / 0.162 & 26.4 / \second{28.2} & 31.3 / 43.1 \\
FLUX.2 Klein 9B                    & 2.9 / 8.4 & 5.6 / 12.4 & 1.3 / 5.9 & \second{94.4} / 89.1 & \best{92.0} / 90.7 & \best{21.37} / 20.27 & \best{0.900} / \second{0.893} & \second{0.154} / 0.164 & 27.6 / \best{28.9} & 26.1 / 29.6 \\
Qwen Image 2.1 Turbo               & 1.1 / \second{14.0} & 1.7 / \second{18.4} & 0.8 / \second{11.3} & \best{98.5} / \second{94.4} & 78.4 / 77.5 & 16.93 / 16.66 & 0.761 / 0.753 & 0.211 / 0.217 & 26.8 / 27.1 & 65.3 / \second{70.3} \\
Qwen Image Edit 2511               & 6.3 & 7.3 & 5.7 & 74.9 & 21.2 & 14.73 & 0.663 & 0.388 & 23.9 & \best{76.7} \\
\midrule
Copy input (baseline)              & 0.2 & 0.4 & 0.0 & 99.5 & 92.2--92.4 & 23.04 & 0.916 & 0.136 & N/A & 0.0 \\
\bottomrule
\end{tabular}
\end{threeparttable}
\end{table*}

\subsection{Visual State Generation}
\label{sec:dw_results_render}

We evaluate IIE models on Render the Future using the same 218 transitions as the free-form prediction task, requiring models to generate the resulting dashboard screenshot without access to the ground-truth future state. We separately assess the semantic correctness of interaction-induced changes, preservation of unaffected content, and visual fidelity to determine whether visually plausible outputs accurately reproduce the intended interaction.

\noindent
\textbf{Interaction correctness remains challenging.}
Qwen Image 3 Pro satisfies the most change facts (53.9\%), followed by Nano Banana 2.1 (47.6\%) and FLUX.3 Image (46.6\%); the remaining hosted editors reach 13.7--33.1\% (\autoref{tab:dw_results_render}). These results indicate that even capable image generators often fail to draw the consequences of a dashboard interaction.

\noindent
\textbf{Preservation does not imply correct prediction.}
Across the evaluated models, preservation
satisfaction is higher than
change-fact satisfaction. Given the plain action, the 13 raw local configurations satisfy only 0.8--6.3\% of the change facts, while nine of them keep 94.2--98.5\% of the preservation facts: they mostly return the input (Fig. \ref{fig:dw_preserve_predict}). Qwen Image 3 Pro, the strongest on change facts, keeps fewer preservation facts (89.6\%) than most raw local editors. FLUX.3 Image satisfies 92.9\% of the
preservation facts but only 46.6\% of change facts. The contrast is
particularly pronounced for Qwen Image 2.1
Turbo without prompt enhancement, which
achieves 98.5\% preservation satisfaction
but only 1.1\% change-fact satisfaction. Returning the input unchanged keeps 99.5\% of the preservation facts while satisfying 0.2\% of the change facts, so preservation is informative only together with change satisfaction. Whole-image metrics reward the same behavior: copying the input scores better on PSNR, SSIM and LPIPS (23.04, 0.916, 0.136) than every editor, because the change usually covers a small part of the screenshot. A judge-free OCR measure of text preservation (\autoref{tab:dw_results_render}) provides complementary evidence.

\noindent
\textbf{Prompt formulation matters.}
For the local models, rewriting the action into an explicit edit instruction raises FLUX.3 Klein from 2.2\% to 19.3\% and Qwen Image 2.1 Turbo from 1.1\% to 14.0\%, at a small cost in preservation (FLUX.3 Klein 94.2$\rightarrow$89.4\%). Undistilled base and non-turbo variants behave similarly (within 4 points; \autoref{tab:dw_results_render_full}). The improvements suggest that the editors alone do not model dashboard dynamics, but a VLM-written instruction helps them draw the next state more accurately. Several hosted editors report inference-time planning or prompt rewriting (\autoref{app:dw_hosted_editors}), but their black-box nature prevents attributing performance gains to these steps.

\vspace{-2pt}
\subsection{Diagnostic Analysis}
\label{sec:dw_results_diagnostics}
We further investigate model behavior on diagnostic
interactions and across dashboard languages.
The diagnostic set includes 9 no-op transitions.

\noindent
\textbf{Recognizing unchanged states.}
\paper{} includes nine diagnostic no-op transitions, interactions that produce no visible change. On Describe the Action, eight of the 18 local configurations recognize all nine, five recognize eight and five recognize seven (147 of 162); all 15 hosted configurations recognize eight, each missing the same transition (120 of 135). Describing the future is harder: only GPT-6.1 Terra states that nothing changes for all nine, and Qwen3.8-27B without reasoning never does so (126 of 297 descriptions, 42.4\%; \autoref{tab:dw_results_freeform}).
 
\noindent
\textbf{Multilingual robustness.} Since
\paper{} covers 12 languages, we can investigate whether interaction prediction
performance varies across dashboard languages. On Pick the Action, mean accuracy over the 33 configurations ranges from 78.0\% (Thai, 22 questions) to 88.1\% (Japanese, 15) across the 12 languages, with English at 80.6\% (217).
On 37 matched English–French Pick the Action pairs, mean accuracy across 33 configurations is nearly identical (87.1\% vs.\ 87.4\%), with no statistically significant within-configuration difference (exact McNemar tests, all $p \geq 0.18$).

\subsection{Qualitative Analysis}
\label{sec:dw_results_qualitative}

\noindent
\textbf{Render.} In Fig. \ref{fig:dw_qualitative}, FLUX.3 Klein returns the input, keeping every preservation fact but satisfying no change fact, while Qwen-Image 3 Pro satisfies both (while shading different states than the recording). More examples are in Appendix~\ref{app:dw_examples}.

\noindent
\textbf{Describe.} Weak descriptions mostly omit rather than contradict: after a range-slider drag on an election dashboard, Claude Opus 5.5 predicts that the lower bound rises and that all six vote totals fall, satisfying all seven change facts, while GPT-6.1 Terra predicts the new lower bound but says only that the totals ``change'' (1 fact satisfied, 6 insufficient, none contradicted; Fig. \ref{fig:dw_dtf_omission}).

\section{Conclusion}
\label{sec:dw_conclusion}
\textbf{Implications for visual world modeling.}
Our results highlight an important distinction
between recognizing interaction outcomes and
explicitly predicting them. While leading VLMs
achieve high accuracy on multiple-choice tasks,
free-form prediction and visual state generation
remain considerably less reliable under their
respective evaluation protocols. In particular,
image editing models frequently preserve the
original dashboard appearance without correctly
reproducing interaction-induced changes. These
findings motivate evaluating action-conditioned
state prediction beyond visual plausibility
and candidate-based recognition.

\noindent
\textbf{Understanding dashboard dynamics.}
Interactive dashboards expose a distinctive
challenge for visual state prediction: actions
can trigger changes across multiple linked
components while leaving other regions
unaffected. Successfully modeling these
transitions requires accounting for both the
direct consequences of an interaction and
its propagated effects. \paper{} provides
a testbed for investigating these capabilities
in real-world, data-dependent visual environments.

\section*{LLM Usage Statement}
Generative AI tools, including OpenAI ChatGPT and Codex,
Anthropic Claude and Claude Code, and DeepSeek models,
were used to assist with code
development, debugging, and
manuscript refinement.

Large language models were also employed as components
of the benchmark construction and evaluation pipelines,
including question generation, critique, adversarial
evaluation, and automated semantic assessment.

The authors retain full responsibility for the
methodology, experimental results, interpretations,
and all content presented in this paper, ensuring
adherence to academic integrity and ethical research
standards.

{
    \small
    \bibliographystyle{ieeenat_fullname}
    \bibliography{main}

@article{wu2025qwen,
  title={Qwen-image technical report},
  author={Wu, Chenfei and Li, Jiahao and Zhou, Jingren and Lin, Junyang and Gao, Kaiyuan and Yan, Kun and Yin, Sheng-ming and Bai, Shuai and Xu, Xiao and Chen, Yilei and others},
  journal={arXiv preprint arXiv:2508.02324},
  year={2025}
}

@article{labs2025flux,
  title={Flux. 1 kontext: Flow matching for in-context image generation and editing in latent space},
  author={Labs, Black Forest and Batifol, Stephen and Blattmann, Andreas and Boesel, Frederic and Consul, Saksham and Diagne, Cyril and Dockhorn, Tim and English, Jack and English, Zion and Esser, Patrick and others},
  journal={arXiv preprint arXiv:2506.15742},
  year={2025}
}

@article{zhao2026qwen,
  title={Qwen-image-2.0 technical report},
  author={Zhao, Bing and Wu, Chenfei and Li, Deqing and Meng, Hao and Li, Jiahao and Zhang, Jie and Zhou, Jingren and Lin, Junyang and Gao, Kaiyuan and Cao, Kuan and others},
  journal={arXiv preprint arXiv:2605.10730},
  year={2026}
}

@misc{rawles2025androidworld,
      title={AndroidWorld: A Dynamic Benchmarking Environment for Autonomous Agents}, 
      author={Christopher Rawles and Sarah Clinckemaillie and Yifan Chang and Jonathan Waltz and Gabrielle Lau and Marybeth Fair and Alice Li and William Bishop and Wei Li and Folawiyo Campbell-Ajala and Daniel Toyama and Robert Berry and Divya Tyamagundlu and Timothy Lillicrap and Oriana Riva},
      year={2024},
      eprint={2405.14573},
      archivePrefix={arXiv},
      primaryClass={cs.AI}
}

@inproceedings{lu2025guiodyssey,
  title={GUIOdyssey: A comprehensive dataset for cross-app GUI navigation on mobile devices},
  author={Lu, Quanfeng and Shao, Wenqi and Liu, Zitao and Du, Lingxiao and Meng, Fanqing and Li, Boxuan and Chen, Botong and Huang, Siyuan and Zhang, Kaipeng and Luo, Ping},
  booktitle={Proceedings of the IEEE/CVF International Conference on Computer Vision},
  pages={22404--22414},
  year={2025}
}

@misc{sacco2026pointerbench,
      title={PointerBench: A Diagnostic Benchmark for Fine-Grained GUI Grounding}, 
      author={Valentino Sacco and Saurabh Pandey and Alexander Florian Jercher and Maximilian Schilling},
      year={2026},
      eprint={2610.31274},
      archivePrefix={arXiv},
      primaryClass={cs.AI},
      url={https://arxiv.org/abs/2610.31274}, 
}

@inproceedings{kim2026igg,
    title = "{IGG}: A Benchmark for Interactive {GUI} Grounding under Visibility Constraints",
    author = "Kim, Kyeong Seon  and
      Son, Jiyeon  and
      Oh, Tae-Hyun",
    editor = "Lee, Hung-Yi  and
      Dev, Sunipa  and
      Li, Junyi Jessy  and
      Elliott, Desmond",
    booktitle = "Proceedings of the 2026 Conference on Empirical Methods in Natural Language Processing",
    month = oct,
    year = "2026",
    address = "Budapest, Hungary",
    publisher = "Association for Computational Linguistics",
    url = "https://aclanthology.org/2026.emnlp-main.2703/",
    doi = "10.18653/2026.emnlp-main.2703",
    pages = "61475--61498",
    ISBN = "979-8-89176-459-0"
}

@inproceedings{kartha2026dashboardqa,
    title = "{D}ashboard{QA}: Benchmarking Multimodal Agents for Question Answering on Interactive Dashboards",
    author = "Kartha, Aaryaman  and
      Masry, Ahmed  and
      Islam, Mohammed Saidul  and
      Lang, Thinh  and
      Rahman, Shadikur  and
      Mahbub, Ridwan  and
      Rahman, Mizanur  and
      Ahmed, Mahir  and
      Parvez, Md Rizwan  and
      Hoque, Enamul  and
      Joty, Shafiq",
    editor = "Demberg, Vera  and
      Inui, Kentaro  and
      Marquez, Llu{\'i}s",
    booktitle = "Findings of the {A}ssociation for {C}omputational {L}inguistics: {EACL} 2026",
    month = mar,
    year = "2026",
    address = "Rabat, Morocco",
    publisher = "Association for Computational Linguistics",
    url = "https://aclanthology.org/2026.findings-eacl.177/",
    doi = "10.18653/v1/2026.findings-eacl.177",
    pages = "3385--3407",
    ISBN = "979-8-89176-386-9"
}

@misc{zhang2026dashact,
      title={DashAct: A Progressive Diagnostic Benchmark for GUI Agents in Interactive Dashboard Analysis}, 
      author={Chuhan Zhang and Qi Xie and Ziyue Wang and Jianing Yin and Yunfan Zhou and Dazhen Deng and Yingcai Wu},
      year={2026},
      eprint={2609.32385},
      archivePrefix={arXiv},
      primaryClass={cs.HC},
      url={https://arxiv.org/abs/2609.32385}, 
}

@misc{li2026mobileworldbench,
      title={MobileWorldBench: Towards Semantic World Modeling For Mobile Agents}, 
      author={Shufan Li and Konstantinos Kallidromitis and Akash Gokul and Yusuke Kato and Kazuki Kozuka and Aditya Grover},
      year={2026},
      eprint={2512.14014},
      archivePrefix={arXiv},
      primaryClass={cs.AI},
      url={https://arxiv.org/abs/2512.14014}, 
}

@misc{yang2026evogui,
      title={EvoGUI: An Evolution-Aware Benchmark for GUI State-Transition Understanding}, 
      author={Yaohan Yang and Minglei Shi and Borui Zhang and Jie Zhou and Jiwen Lu},
      year={2026},
      eprint={2607.17050},
      archivePrefix={arXiv},
      primaryClass={cs.CV},
      url={https://arxiv.org/abs/2607.17050}, 
}

@misc{li2026gebench,
      title={GUI-GenBench: Evaluating Image Generation Models as Interactive GUI Environments}, 
      author={Haodong Li and Jingwei Wu and Quan Sun and Guopeng Li and Juanxi Tian and Ziyu Guo and Donghao Zhou and Tianfei Ren and Huanyu Zhang and Yanlin Lai and Ruichuan An and Hongbo Peng and Yuhong Dai and Jia Wang and Ziyang Meng and Zheng Ge and Xiangyu Zhang and Daxin Jiang and Pheng-Ann Heng},
      year={2026},
      eprint={2602.09007},
      archivePrefix={arXiv},
      primaryClass={cs.AI},
      url={https://arxiv.org/abs/2602.09007}, 
      }

@misc{fu2026gui,
      title={GUI-CC: Benchmarking Contextual Consistency of GUI World Models as Agent Environments}, 
      author={Lin Fu and Zheyuan Yang and Tianhui Zhang and Jinbiao Wei and Guo Gan and Boxu Liu and Yilun Zhao and Yu Rong},
      year={2026},
      eprint={2609.00048},
      archivePrefix={arXiv},
      primaryClass={cs.CL},
      url={https://arxiv.org/abs/2609.00048}, 
}

@InProceedings{pmlr-v235-bruce24a,
  title = 	 {Genie: Generative Interactive Environments},
  author =       {Bruce, Jake and Dennis, Michael D and Edwards, Ashley and Parker-Holder, Jack and Shi, Yuge and Hughes, Edward and Lai, Matthew and Mavalankar, Aditi and Steigerwald, Richie and Apps, Chris and Aytar, Yusuf and Bechtle, Sarah Maria Elisabeth and Behbahani, Feryal and Chan, Stephanie C.Y. and Heess, Nicolas and Gonzalez, Lucy and Osindero, Simon and Ozair, Sherjil and Reed, Scott and Zhang, Jingwei and Zolna, Konrad and Clune, Jeff and Freitas, Nando De and Singh, Satinder and Rockt\"{a}schel, Tim},
  booktitle = 	 {Proceedings of the 41st International Conference on Machine Learning},
  pages = 	 {4603--4623},
  year = 	 {2024},
  editor = 	 {Salakhutdinov, Ruslan and Kolter, Zico and Heller, Katherine and Weller, Adrian and Oliver, Nuria and Scarlett, Jonathan and Berkenkamp, Felix},
  volume = 	 {235},
  series = 	 {Proceedings of Machine Learning Research},
  month = 	 {21--27 Jul},
  publisher =    {PMLR},
  url = 	 {https://proceedings.mlr.press/v235/bruce24a.html}
}

@ARTICLE{bai2025qwen3vl,
  title         = "{Qwen3-VL} Technical Report",
  author        = "Bai, Shuai and Cai, Yuxuan and Chen, Ruizhe and Chen, Keqin
                   and Chen, Xionghui and Cheng, Zesen and Deng, Lianghao and
                   Ding, Wei and Gao, Chang and Ge, Chunjiang and Ge, Wenbin
                   and Guo, Zhifang and Huang, Qidong and Huang, Jie and Huang,
                   Fei and Hui, Binyuan and Jiang, Shutong and Li, Zhaohai and
                   Li, Mingsheng and Li, Mei and Li, Kaixin and Lin, Zicheng
                   and Lin, Junyang and Liu, Xuejing and Liu, Jiawei and Liu,
                   Chenglong and Liu, Yang and Liu, Dayiheng and Liu, Shixuan
                   and Lu, Dunjie and Luo, Ruilin and Lv, Chenxu and Men, Rui
                   and Meng, Lingchen and Ren, Xuancheng and Ren, Xingzhang and
                   Song, Sibo and Sun, Yuchong and Tang, Jun and Tu, Jianhong
                   and Wan, Jianqiang and Wang, Peng and Wang, Pengfei and
                   Wang, Qiuyue and Wang, Yuxuan and Xie, Tianbao and Xu,
                   Yiheng and Xu, Haiyang and Xu, Jin and Yang, Zhibo and Yang,
                   Mingkun and Yang, Jianxin and Yang, An and Yu, Bowen and
                   Zhang, Fei and Zhang, Hang and Zhang, Xi and Zheng, Bo and
                   Zhong, Humen and Zhou, Jingren and Zhou, Fan and Zhou, Jing
                   and Zhu, Yuanzhi and Zhu, Ke",
  month         =  nov,
  year          =  2025,
  copyright     = "http://arxiv.org/licenses/nonexclusive-distrib/1.0/",
  archivePrefix = "arXiv",
  primaryClass  = "cs.CV",
  eprint        = "2511.21631"
}

@misc{d3ultra_2026,
  title        = {{d3-ultra}: A Multimodal Decision Model},
  author       = {{vLLM Semantic Router Team}},
  year         = {2026},
  howpublished = {\url{https://huggingface.co/vllm-sr/d3-ultra}}
}

@misc{perplexity2026pplxdecider,
  author       = {{Perplexity}},
  title        = {{pplx-decider-v1.2-27b}},
  year         = {2026},
  howpublished = {\url{https://huggingface.co/perplexity-ai/pplx-decider-v1.2}},
}

@misc{deepseekai2026deepseekv41flashpushinglimitskv,
      title={DeepSeek-V4.1-Flash: Pushing the Limits of KV Cache Compression}, 
      author={DeepSeek-AI},
      year={2026},
      eprint={2609.19969},
      archivePrefix={arXiv},
      primaryClass={cs.CL},
      url={https://arxiv.org/abs/2609.19969}, 
}

@misc{openai2026gpt61sol,
  author       = {{OpenAI}},
  title        = {{GPT-6.1 Sol}},
  year         = {2026},
  howpublished = {OpenAI API documentation},
  url          = {https://developers.openai.com/api/docs/models/gpt-6.1-sol}
}

@misc{anthropic2026haiku55,
  author = {{Anthropic}},
  title  = {{Claude Haiku 5.5 System Card}},
  year   = {2026},
  month  = oct,
  url    = {https://www.anthropic.com/claude-haiku-5-5-system-card}
}

@ARTICLE{8443395,
  author={Sarikaya, Alper and Correll, Michael and Bartram, Lyn and Tory, Melanie and Fisher, Danyel},
  journal={IEEE Transactions on Visualization and Computer Graphics}, 
  title={What Do We Talk About When We Talk About Dashboards?}, 
  year={2019},
  volume={25},
  number={1},
  pages={682-692},
  doi={10.1109/TVCG.2018.2864903}}

@article{Graf2026,
title = "Interactive learning dashboards: rethinking learning visualisations as engagement tools",
author = "Laura Graf and Patrick Bassner and Maximilian Anzinger and Felix Dietrich and Stephan Krusche and Oleksandra Poquet",
note = "Publisher Copyright: {\textcopyright} The Author(s) 2026.",
year = "2026",
month = oct,
doi = "10.1007/s10639-026-14082-1",
language = "English",
volume = "31",
pages = "7715--7741",
journal = "Education and Information Technologies",
issn = "1360-2357",
publisher = "Springer",
number = "15",
}

@Article{w17020278,
AUTHOR = {Rodríguez-Blásquez, Yesica and Ticona, Gustavo Ayala and Santos Santos, Tania Fernanda and Aedo-Quililongo, Sebastián and Zamora, David and Salazar, Doreen Brown and Forni, Laura and Alvarenga, Miguel},
TITLE = {Evaluating the Effectiveness of an Interactive Tool for Water Governance in Transboundary Basins: A Participation-Based Approach and Visualization of Water Security from a Vulnerability Perspective},
JOURNAL = {Water},
VOLUME = {17},
YEAR = {2025},
NUMBER = {2},
ARTICLE-NUMBER = {278},
URL = {https://www.mdpi.com/2073-4441/17/2/278},
ISSN = {2073-4441},
DOI = {10.3390/w17020278}
}

@Article{info:doi/10.2196/77361,
author="Vornhagen, Heike
and Barrett, Stephen
and Carroll, Ciara
and Iladiva, Lydia Kavochi
and Martin, Gregory
and McKeown, Declan
and Martin, Jennifer",
title="Design Practices for Data Dashboards in Health Care: Scoping Review",
journal="J Med Internet Res",
year="2026",
month="Feb",
day="25",
volume="28",
pages="e77361",
issn="1438-8871",
doi="10.2196/77361",
url="https://doi.org/10.2196/77361"
}

@article{10.1093/jamia/ocae158,
    author = {Li, Zuotian and Liu, Xiang and Tang, Ziyang and Jin, Nanxin and Zhang, Pengyue and Eadon, Michael T and Song, Qianqian and Chen, Yingjie V and Su, Jing},
    title = {TrajVis: a visual clinical decision support system to translate artificial intelligence trajectory models in the precision management of chronic kidney disease},
    journal = {Journal of the American Medical Informatics Association},
    volume = {31},
    number = {11},
    pages = {2474-2485},
    year = {2024},
    month = {11},
    issn = {1527-974X},
    doi = {10.1093/jamia/ocae158},
    url = {https://doi.org/10.1093/jamia/ocae158},
    eprint = {https://academic.oup.com/jamia/article-pdf/31/11/2474/59813587/ocae158.pdf},
}

@article{ZIMMERMANN2024955,
title = {From Data to Decisions: Optimizing Supply Chain Management with Machine Learning-Infused Dashboards},
journal = {Procedia Computer Science},
volume = {237},
pages = {955-964},
year = {2024},
note = {International Conference on Industry Sciences and Computer Science Innovation},
issn = {1877-0509},
doi = {https://doi.org/10.1016/j.procs.2024.05.184},
url = {https://www.sciencedirect.com/science/article/pii/S1877050924012006},
author = {Robert Zimmermann and Patrick Brandtner}
}

@article{HJELLE2024104011,
title = {Organizational decision making and analytics: An experimental study on dashboard visualizations},
journal = {Information \& Management},
volume = {61},
number = {6},
pages = {104011},
year = {2024},
issn = {0378-7206},
doi = {https://doi.org/10.1016/j.im.2024.104011},
url = {https://www.sciencedirect.com/science/article/pii/S0378720624000934},
author = {Sara Hjelle and Patrick Mikalef and Najwa Altwaijry and Vinit Parida}
}

@inproceedings{masry-etal-2025-chartqapro,
    title = "{C}hart{QAP}ro: A More Diverse and Challenging Benchmark for Chart Question Answering",
    author = "Masry, Ahmed  and
      Islam, Mohammed Saidul  and
      Ahmed, Mahir  and
      Bajaj, Aayush  and
      Kabir, Firoz  and
      Kartha, Aaryaman  and
      Laskar, Md Tahmid Rahman  and
      Rahman, Mizanur  and
      Rahman, Shadikur  and
      Shahmohammadi, Mehrad  and
      Thakkar, Megh  and
      Parvez, Md Rizwan  and
      Hoque, Enamul  and
      Joty, Shafiq",
    editor = "Che, Wanxiang  and
      Nabende, Joyce  and
      Shutova, Ekaterina  and
      Pilehvar, Mohammad Taher",
    booktitle = "Findings of the {A}ssociation for {C}omputational {L}inguistics: {ACL} 2025",
    month = jul,
    year = "2025",
    address = "Vienna, Austria",
    publisher = "Association for Computational Linguistics",
    url = "https://aclanthology.org/2025.findings-acl.978/",
    doi = "10.18653/v1/2025.findings-acl.978",
    pages = "19123--19151",
    ISBN = "979-8-89176-256-5"
}

@inproceedings{
tang2026chartmuseum,
title={ChartMuseum: Testing Visual Reasoning Capabilities of Large Vision-Language Models},
author={Liyan Tang and Grace Kim and Xinyu Zhao and Thom Lake and Wenxuan Ding and Fangcong Yin and Prasann Singhal and Manya Wadhwa and Zeyu Leo Liu and Zayne Rea Sprague and Ramya Namuduri and Bodun Hu and Juan Diego Rodriguez and Puyuan Peng and Greg Durrett},
booktitle={The Thirty-ninth Annual Conference on Neural Information Processing Systems Datasets and Benchmarks Track},
year={2026},
url={https://openreview.net/forum?id=qLdX6TA19s}
}

@misc{huang2026chartactbenchmarkdynamicchart,
      title={ChartAct: A Benchmark for Dynamic Chart Understanding}, 
      author={Muye Huang and Lin Wu and Lingling Zhang and Hang Yan and Zhiyuan Wang and Yumeng Fu and Zesheng Yang and Jun Liu},
      year={2026},
      eprint={2605.26994},
      archivePrefix={arXiv},
      primaryClass={cs.CV},
      url={https://arxiv.org/abs/2605.26994}, 
}

@article{mukherjee2025encqa,
   title={EncQA: Benchmarking Vision-Language Models on Visual Encodings for Charts},
   volume={32},
   ISSN={2160-9306},
   url={http://dx.doi.org/10.1109/TVCG.2025.3634249},
   DOI={10.1109/tvcg.2025.3634249},
   number={1},
   journal={IEEE Transactions on Visualization and Computer Graphics},
   publisher={Institute of Electrical and Electronics Engineers (IEEE)},
   author={Mukherjee, Kushin and Ren, Donghao and Moritz, Dominik and Assogba, Yannick},
   year={2026},
   month=Jan, pages={648–658} }

@misc{huang2025evochart,
      title={EvoChart: A Benchmark and a Self-Training Approach Towards Real-World Chart Understanding}, 
      author={Muye Huang and Han Lai and Xinyu Zhang and Wenjun Wu and Jie Ma and Lingling Zhang and Jun Liu},
      year={2025},
      eprint={2409.01577},
      archivePrefix={arXiv},
      primaryClass={cs.CV},
      url={https://arxiv.org/abs/2409.01577}, 
}

@inproceedings{niu2026dashboard2code,
    title = "{D}ashboard2{C}ode: Evaluating Multimodal Models on Reconstructing Interactive Dashboards",
    author = "Niu, Tianhao  and
      Han, Ziyu  and
      Chen, Qiguang  and
      Zhou, Shiqi  and
      Shan, Baocai  and
      Fang, Hengjie  and
      Zhu, Qingfu  and
      Che, Wanxiang",
    editor = "Liakata, Maria  and
      Moreira, Viviane P.  and
      Zhang, Jiajun  and
      Jurgens, David",
    booktitle = "Proceedings of the 64th Annual Meeting of the {A}ssociation for {C}omputational {L}inguistics (Volume 1: Long Papers)",
    month = jul,
    year = "2026",
    address = "San Diego, California, United States",
    publisher = "Association for Computational Linguistics",
    url = "https://aclanthology.org/2026.acl-long.1750/",
    doi = "10.18653/v1/2026.acl-long.1750",
    pages = "37696--37732",
    ISBN = "979-8-89176-390-6"
}

@inproceedings{xu2026polychartqa,
    title = "{POLYCHARTQA}: Benchmarking Large Vision-Language Models with Multilingual Chart Question Answering",
    author = "Xu, Yichen  and
      Chen, Liangyu  and
      Zhang, Liang  and
      Yue, Zihao  and
      Ma, Jianzhe  and
      Wang, Wenxuan  and
      Jin, Qin",
    editor = "Liakata, Maria  and
      Moreira, Viviane P.  and
      Zhang, Jiajun  and
      Jurgens, David",
    booktitle = "Proceedings of the 64th Annual Meeting of the {A}ssociation for {C}omputational {L}inguistics (Volume 1: Long Papers)",
    month = jul,
    year = "2026",
    address = "San Diego, California, United States",
    publisher = "Association for Computational Linguistics",
    url = "https://aclanthology.org/2026.acl-long.2043/",
    doi = "10.18653/v1/2026.acl-long.2043",
    pages = "44154--44186",
    ISBN = "979-8-89176-390-6"
}

@misc{valevski2025diffusion,
      title={Diffusion Models Are Real-Time Game Engines}, 
      author={Dani Valevski and Yaniv Leviathan and Moab Arar and Shlomi Fruchter},
      year={2025},
      eprint={2408.14837},
      archivePrefix={arXiv},
      primaryClass={cs.LG},
      url={https://arxiv.org/abs/2408.14837}, 
}

@misc{alonso2024diffusion,
      title={Diffusion for World Modeling: Visual Details Matter in Atari}, 
      author={Eloi Alonso and Adam Jelley and Vincent Micheli and Anssi Kanervisto and Amos Storkey and Tim Pearce and François Fleuret},
      year={2024},
      eprint={2405.12399},
      archivePrefix={arXiv},
      primaryClass={cs.LG},
      url={https://arxiv.org/abs/2405.12399}, 
}

@misc{zhou2025dinowm,
    title={DINO-WM: World Models on Pre-trained Visual Features enable Zero-shot Planning}, 
    author={Gaoyue Zhou and Hengkai Pan and Yann LeCun and Lerrel Pinto},
    year={2024},
    eprint={2411.04983},
    archivePrefix={arXiv},
    primaryClass={cs.RO},
    url={https://arxiv.org/abs/2411.04983}
  }

@misc{assran2025vjepa2,
      title={V-JEPA 2: Self-Supervised Video Models Enable Understanding, Prediction and Planning}, 
      author={Mido Assran and Adrien Bardes and David Fan and Quentin Garrido and Russell Howes and Mojtaba and Komeili and Matthew Muckley and Ammar Rizvi and Claire Roberts and Koustuv Sinha and Artem Zholus and Sergio Arnaud and Abha Gejji and Ada Martin and Francois Robert Hogan and Daniel Dugas and Piotr Bojanowski and Vasil Khalidov and Patrick Labatut and Francisco Massa and Marc Szafraniec and Kapil Krishnakumar and Yong Li and Xiaodong Ma and Sarath Chandar and Franziska Meier and Yann LeCun and Michael Rabbat and Nicolas Ballas},
      year={2025},
      eprint={2506.09985},
      archivePrefix={arXiv},
      primaryClass={cs.AI},
      url={https://arxiv.org/abs/2506.09985}, 
}

@inproceedings{ha2018worldmodels,
  title     = {Recurrent World Models Facilitate Policy Evolution},
  author    = {Ha, David and Schmidhuber, J{\"u}rgen},
  booktitle = {Advances in Neural Information Processing Systems},
  volume    = {31},
  year      = {2018},
  publisher = {Curran Associates, Inc.},
  url       = {https://papers.nips.cc/paper/2018/hash/2de5d16682c3c35007e4e92982f1a2ba-Abstract.html}
}

@misc{deepmind2026genie4,
  author = {Hadsell, Raia and Rivas, Diego and Qi, Hang},
  title = {{Genie 4}: A New Generation of World Simulation},
  year = {2026},
  month = oct,
  howpublished = {Google DeepMind Research Blog},
  url = {https://deepmind.google/blog/genie-4-a-new-generation-of-world-simulation/}
}

@misc{worldlabs2025marble,
  author = {{World Labs}},
  title = {{Marble}: A Multimodal World Model},
  year = {2025},
  month = nov,
  howpublished = {World Labs Research Blog},
  url = {https://worldlabs.ai/blog/marble-world-model}
}

@article{gao2026dreamdojo,
    title={DreamDojo: A Generalist Robot World Model from Large-Scale Human Videos},
    author={Shenyuan Gao and William Liang and Kaiyuan Zheng and Ayaan Malik and Seonghyeon Ye and Sihyun Yu and Wei-Cheng Tseng and Yuzhu Dong and Kaichun Mo and Chen-Hsuan Lin and Qianli Ma and Seungjun Nah and Loic Magne and Jiannan Xiang and Yuqi Xie and Ruijie Zheng and Dantong Niu and You Liang Tan and K.R. Zentner and George Kurian and Suneel Indupuru and Pooya Jannaty and Jinwei Gu and Jun Zhang and Jitendra Malik and Pieter Abbeel and Ming-Yu Liu and Yuke Zhu and Joel Jang and Linxi "Jim" Fan},
    journal={arXiv preprint arXiv:2602.06949},
    year={2026}
}

@misc{nvidia2026cosmos,
      title={World Simulation with Video Foundation Models for Physical AI}, 
      author={NVIDIA and Arslan Ali and Junjie Bai and Maciej Bala and Yogesh Balaji and Aaron Blakeman and Tiffany Cai and Jiaxin Cao and Tianshi Cao and Elizabeth Cha and Yu-Wei Chao and Prithvijit Chattopadhyay and Mike Chen and Yongxin Chen and Yu Chen and Shuai Cheng and Yin Cui and Jenna Diamond and Yifan Ding and Jiaojiao Fan and Linxi Fan and Liang Feng and Francesco Ferroni and Sanja Fidler and Xiao Fu and Ruiyuan Gao and Yunhao Ge and Jinwei Gu and Aryaman Gupta and Siddharth Gururani and Imad El Hanafi and Ali Hassani and Zekun Hao and Jacob Huffman and Joel Jang and Pooya Jannaty and Jan Kautz and Grace Lam and Xuan Li and Zhaoshuo Li and Maosheng Liao and Chen-Hsuan Lin and Tsung-Yi Lin and Yen-Chen Lin and Huan Ling and Ming-Yu Liu and Xian Liu and Yifan Lu and Alice Luo and Qianli Ma and Hanzi Mao and Kaichun Mo and Seungjun Nah and Yashraj Narang and Abhijeet Panaskar and Lindsey Pavao and Trung Pham and Morteza Ramezanali and Fitsum Reda and Scott Reed and Xuanchi Ren and Haonan Shao and Yue Shen and Stella Shi and Shuran Song and Bartosz Stefaniak and Shangkun Sun and Shitao Tang and Sameena Tasmeen and Lyne Tchapmi and Wei-Cheng Tseng and Jibin Varghese and Andrew Z. Wang and Hao Wang and Haoxiang Wang and Heng Wang and Ting-Chun Wang and Fangyin Wei and Jiashu Xu and Dinghao Yang and Xiaodong Yang and Haotian Ye and Seonghyeon Ye and Xiaohui Zeng and Jing Zhang and Qinsheng Zhang and Kaiwen Zheng and Andrew Zhu and Yuke Zhu},
      year={2026},
      eprint={2511.00062},
      archivePrefix={arXiv},
      primaryClass={cs.CV},
      url={https://arxiv.org/abs/2511.00062}, 
}

@misc{wayve2025gaia3,
  author = {{Wayve}},
  title = {{GAIA-3}: Scaling World Models to Power Safety and Evaluation},
  year = {2025},
  month = dec,
  howpublished = {Wayve Research Blog},
  url = {https://wayve.ai/thinking/gaia-3/}
}

@misc{seedream2025seedream,
    author = {{bytedance}},
  title = {Seedream 5.0 Pro},
  year = {2026},
  url = {https://seed.bytedance.com/en/blog/beyond-generation-it-understands-design-introducing-seedream-5-0-pro}
}

@misc{comanici2025gemini,
  author={{The Gemini Team}},
  title={{Gemini 4}},
  year={2026},
  howpublished={\url{https://blog.google/innovation-and-ai/models-and-research/gemini-models/introducing-gemini-4-hydrogen/}}
}

@misc{anthropic2026sonnet55,
  author       = {Anthropic},
  title        = {Introducing {Claude Sonnet 5.5}},
  year         = {2026},
  month        = {February},
  howpublished = {\url{https://www.anthropic.com/news/claude-sonnet-5-5}}
}

@misc{anthropic2026opus55,
  author={{Anthropic}},
  title={Introducing Claude Opus 5.5},
  year={2026},
  howpublished={\url{https://www.anthropic.com/news/claude-opus-5-5}}
}

@misc{openai2026gptimageprompting, author={{OpenAI}}, title={Image prompting guide: {GPT} Image 2.6}, year={2026}, howpublished={\url{https://developers.openai.com/api/docs/guides/image-prompting?model=gpt-image-2.6}}}

@misc{alibaba2026qwenimageapi, author={{Alibaba Cloud}}, title={Qwen image generation and editing {API} reference}, year={2026}, howpublished={\url{https://help.aliyun.com/en/model-studio/qwen-image-generation-and-editing-api-reference}}}

@misc{google2026geminiimagegen, author={{Google}}, title={Image generation with the {Gemini API}}, year={2026}, howpublished={\url{https://ai.google.dev/gemini-api/docs/image-generation}}}

@misc{deepmind2026nanobanana21, author={{Google DeepMind}}, title={Nano Banana 2.1 model card}, year={2026}, howpublished={\url{https://deepmind.google/models/model-cards/nano-banana-2-1/}}}

@misc{meta2026muse, author={{Meta}}, title={Introducing Muse Image and Muse Video}, year={2026}, howpublished={\url{https://ai.meta.com/blog/introducing-muse-image-muse-video-msl/}}}

@misc{qwen2026qwen35,
    title = {Qwen3.5: Accelerating Productivity with Native Multimodal Agents},
    url = {https://qwen.ai/blog?id=qwen3.5},
    author = {Qwen Team},
    month = {February},
    year = {2026}
}

@misc{gemma2026gemma4,
      title={Gemma 4 Technical Report}, 
      author={Gemma Team and Sherif El Abd and Vaibhav Aggarwal and Robin Algayres and Alek Andreev and Olivier Bachem and Ian Ballantyne and Cormac Brick and Victor Cărbune and Michelle Casbon and Mayank Chaturvedi and Aditya Chawla and Victor Cotruta and Alice Coucke and Phil Culliton and Robert Dadashi and Lucas Dixon and Mohamed Elhawaty and Utku Evci and Clément Farabet and Johan Ferret and Filippo Galgani and Sertan Girgin and Jean-Bastien Grill and Maarten Grootendorst and Jiaxian Guo and Cassidy Hardin and Yanzhang He and Steven M. Hernandez and Omri Homburger and Léonard Hussenot and Juyeong Ji and Armand Joulin and Aishwarya Kamath and Parnian Kassraie and Olivier Lacombe and Preethi Lahoti and Gaël Liu and Gus Martins and Luciano Martins and Tatiana Matejovicova and Ramona Merhej and Nikola Momchev and Sneha Mondal and Ryan Mullins and Sindhu Raghuram Panyam and Shreya Pathak and Sarah Perrin and André Susano Pinto and Etienne Pot and Angéline Pouget and Alexandre Ramé and Sabela Ramos and Douglas Reid and David Rim and Morgane Rivière and Karsten Roth and Louis Rouillard and Omar Sanseviero and Pier Giuseppe Sessa and Shane Settle and Danila Sinopalnikov and Sara Smoot and Piotr Stanczyk and Andreas Steiner and Lawrence Stewart and Ilya Tolstikhin and Michael Tschannen and Anton Tsitsulin and Nino Vieillard and Renjie Wu and Pingmei Xu and Haichuan Yang and Edouard Yvinec and Biao Zhang and Li Zhang and Joe Zou and Nicolas Aagnes and Abdelrahman Abdelhamed and Jakub Adamek and Shivani Agrawal and Shubham Agrawal and Ibrahim Alabdulmohsin and Jean Baptiste Alayrac and Uri Alon and Chandramouli Amarnath and Ankesh Anand and Chrysovalantis Anastasiou and Setareh Ariafar and François-Xavier Aubet and Kyriakos Axiotis and Federico Barbero and Joelle Barral and Alexei Bendebury and Urs Bergmann and Stanley Bileschi and Kat Black and Mathieu Blondel and Sebastian Borgeaud and Arthur Bražinskas and Ryan Burnell and Robert Busa-Fekete and Mu Cai and Daniele Calandriello and Glenn Cameron and Charlotte Caucheteux and Rahma Chaabouni and Garima Chadha and Jetha Chan and Blake Jianhang Chen and Jesse Chen and Lin Chen and Xu Chen and Derek Cheng and Tzu-hsiang Chien and Nikolai Chinaev and Yi Chou and Zhaohui Chu and Benjamin Coleman and Pooja Consul and Sam Conway-Rahman and Scott Crowell and Dylan Cutler and Vivek Dani and Samira Daruki and Anil Das and Daniel Deutsch and Nishanth Dikkala and Li Ding and Qiuhan Ding and Shenil Dodhia and Konstantin Donhauser and Tulsee Doshi and Anca Dragan and Alex Druinsky and Sahil Dua and Zoltan Egyed and Danielle Eisenbud and Daniel Eppens and Cindy Fan and Bahare Fatemi and Yassir Fathullah and Vlad Feinberg and Milen Ferev and Sebastian Flennerhag and Takumi Fujimoto and João Gabriel Oliveira and Isaac Galatzer-Levy and João Gante and Simon Geisler and Soham Ghosal and Antonious M. Girgis and Tamara von Glehn and Alec Go and Alhaad Gokhale and Alex Grills and Yiming Gu and Mayank Gupta and Pramod Gupta and Guru Guruganesh and Raia Hadsell and Hamza Harkous and Jitendra Harlalka and Demis Hassabis and Anja Hauth and Joe Heyward and Arian Hosseini and Chih-Yang Hsia and I-Hung Hsu and Xiaopeng Huang and Yangsibo Huang and Kevin Hui and Adrian Hutter and Te I and Fotis Iliopoulos and Advait Jain and Ganesh Jawahar and Ziwei Ji and Qilin Jin and Melvin Johnson and Kandarp Joshi and Arun Kandoor and Wang-Cheng Kang and Koray Kavukcuoglu and Mehran Kazemi and Kathleen Kenealy and Amr Khalifa and Phoebe Kirk and Ivan Korotkov and Suraj Kothawade and Vitaly Kovalev and Neel Kovelamudi and Adam Kraft and Ravin Kumar and Vivek Kumar and Harish Kuppam and Justin Lannin and Chen-Yu Lee and Seungji Lee and Dmitry Lepikhin and Alon Levkovitch and Dongdong Li and Qiujia Li and Valentin Liévin and Ethan Lin and Ziqian Lin and Casper Liu and Tianlin Liu and Tianqi Liu and Xin Liu and Ivan Lobov and Mayank Lunayach and Min Ma and Gagan Madan and Andrii Maksai and Eric Malmi and Michal Matuszak and Daniel McDuff and Gaurav Menghani and Maciej Mikuła and Daniil Mirylenka and Karolis Misiunas and Vedant Misra and Andreea Mitran and Kareem Mohamed and Maksim Mukha and Eric Noland and James O'Donnell and Brendan O'Donoghue and Kate Olszewska and Bernett Orlando and Wanqiong Pan and Rina Panigrahy and Unnati Parekh and Nicolas Perez-Nieves and Chunjong Park and Eric Paskie and Liqian Peng and Bryce Petrini and Slav Petrov and Jonas Pfeiffer and Bilal Piot and Martyna Plomecka and Siim Poder and Octavio Ponce and Arijit Pramanik and David Racz and Anish Rajan and Michelle Ramanovich and Anand Rao and Marvin Ritter and Vitor Rodrigues and Evan Rosen and Mikołaj Rybiński and Noveen Sachdeva and Michaël E. Sander and Rohit Sathyanarayana and Sagar Savla and Samuel Schmidgall and Tal Schuster and George Scrivener and Benoit Seguin and Andrew Sellergren and Aliaksei Severyn and Izhak Shafran and Dhruv Shah and Bobak Shahriari and Yuan Shangguan and Ashish Shenoy and Pradeep Shenoy and Rakesh Shivanna and Pauline Sho and Lucas Spangher and Wojciech Stokowiec and Tim Strother and Yao Su and Yinghao Sun and Mukund Sundararajan and Andrea Tacchetti and Mor Hazan Taege and Pouya Tafti and Jean Tarbouriech and Chetan Tekur and Shantanu Thakoor and Rahul Thapa and Madeleine Traverse and Lenart Treven and Tao Tu and Chien Te Tung and Çağlar Ünlü and Petar Veličković and Malini Pooni Venkat and Sagar Gubbi Venkatesh and Vidya Venkiteswaran and Francesco Visin and Alex Vitvitskyi and Kiran Vodrahalli and Weiyi Wang and Xin Wang and Tris Warkentin and Jan Wassenberg and John Wieting and Cindy Wu and Lechao Xiao and Hao Xu and Yuhui Xu and Fuzhao Xue and Arun Yadav and Jun Yan and Antoine Yang and Lin Yang and Ming-Hsuan Yang and Ziyu Ying and Jae Hyeon Yoo and Morteza Zadimoghaddam and Sajjad Zafar and Fred Zhang and Jiageng Zhang and Jianyi Zhang and Xiaofan Zhang and Chao Zhao and David Zhou and Chen Zou},
      year={2026},
      eprint={2607.02770},
      archivePrefix={arXiv},
      primaryClass={cs.CL},
      url={https://arxiv.org/abs/2607.02770}, 
}

@misc{alibaba2026qwenimage3, author={{Alibaba Cloud}}, title={{Qwen-Image 3.0 Pro}}, year={2026}, howpublished={\url{https://help.aliyun.com/en/model-studio/qwen-image-3-0-pro}}}

@misc{bfl2026flux3klein,
  author       = {{Black Forest Labs}},
  title        = {{FLUX} 3 Image Klein},
  year         = {2026},
  url          = {https://bfl.ai/blog/flux-3-image-klein},
}

@article{heer2012interactive,
author = {Heer, Jeffrey and Shneiderman, Ben},
title = {Interactive dynamics for visual analysis},
year = {2012},
issue_date = {April 2012},
publisher = {Association for Computing Machinery},
address = {New York, NY, USA},
volume = {55},
number = {4},
issn = {0001-0782},
url = {https://doi.org/10.1145/2133806.2133821},
doi = {10.1145/2133806.2133821},
journal = {Commun. ACM},
month = apr,
pages = {45–54},
numpages = {10}
}

@ARTICLE{satyanarayan2017vegalite,
  author={Satyanarayan, Arvind and Moritz, Dominik and Wongsuphasawat, Kanit and Heer, Jeffrey},
  journal={IEEE Transactions on Visualization and Computer Graphics}, 
  title={Vega-Lite: A Grammar of Interactive Graphics}, 
  year={2017},
  volume={23},
  number={1},
  pages={341-350},
  doi={10.1109/TVCG.2016.2599030}}

@misc{dabiriaghdam2026vamps,
  title={VAMPS: Visual-Assisted Mathematical Problem Solving Benchmark},
  author={Amirhossein Dabiriaghdam and Shayan Vassef and Mohammadreza Bakhtiari and Yasamin Medghalchi and Ilker Hacihaliloglu and Mesrob Ohannessian and Lele Wang and Giuseppe Carenini},
  year={2026},
  eprint={2606.04244},
  archivePrefix={arXiv},
  primaryClass={cs.AI},
  url={https://arxiv.org/abs/2606.04244}
}
}

\maketitlesupplementary
\appendix

\noindent This supplementary material gives the experimental settings (Appendix \ref{app:dw_experimental_settings}), the dashboard action inventory (Appendix \ref{app:dw_actions}), the transition collector (Appendix \ref{app:dw_collector}), judge validation and sensitivity (Appendix \ref{app:judge_protocol}), the human evaluation (Appendix \ref{app:dw_human_eval}), extended benchmark statistics (Appendix \ref{sec:dw_extended_stats}), the third judge (Appendix \ref{app:dw_third_judge}), question review and removal (Appendix \ref{app:dw_question_drop}), preservation in Describe the Future (Appendix \ref{app:dw_dtf_pres}), additional multiple-choice analyses (Appendix \ref{app:dw_mcq_more}), qualitative examples (Appendix \ref{app:dw_examples}), ethical considerations (Appendix \ref{app:dw_ethics}), dataset and code release (Appendix \ref{app:dw_release}), output failures (Appendix \ref{app:dw_failures}), full results (Appendix \ref{app:dw_full_results}), the prompt templates (Appendix \ref{app:dw_prompts}), and alternative metrics and diagnostic evaluations (Appendix \ref{app:dw_diagnostics}).

\section{Experimental Settings}
\label{app:dw_experimental_settings}

\noindent
\textbf{Evaluated Model Configurations.}
Our experiments include
33 VLM configurations, comprising 18 local
and 15 hosted configurations. These span the
Qwen, Gemma, Claude, Gemini, GPT, and other
model families. Where applicable, thinking-enabled and
non-thinking configurations are treated as
separate evaluation settings rather than
combined into a single model score.
For Render the Future, we evaluate 29 image
editing configurations, including models from
the FLUX, Qwen-Image, Seedream, Gemini, GPT Image,
and other families. Prompt-rewriting configurations use the editors' official rewriters: the FLUX.3 Klein prompt upsampler (a fine-tune of Qwen3.5-9B), the Qwen-Image-2.1 PE-I2I enhancer (a fine-tune of Qwen3.5-9B), and Mistral-Small-3.2-24B for FLUX.2 Klein; each rewrites the raw action into an edit instruction before generation and the editor itself is unchanged.

\textbf{Evaluation Infrastructure.}
We evaluate both locally hosted and API-based
models. Hosted VLMs and IIE models are evaluated primarily through OpenRouter\footnote{
\url{https://openrouter.ai/}},
with provider routing configured for reproducibility.
Where supported, providers are pinned and automatic
fallback routing is disabled. The reported experiments required approximately \$135\,USD in total API costs. This does not include the cost of dashboard collection and question generation.
Open-weight models are served primarily through
vLLM on GPU compute nodes, including Nvidia
H100 and Nvidia RTX A6000 GPUs. Open-weight IIE models are evaluated using their local inference pipelines as described in their model cards.

\noindent
\textbf{VLMs Inference Settings.}
For VLMs, deterministic decoding
with temperature $T=0$ is used where supported.
For hosted models temperature omitted when
unsupported or incompatible with reasoning mode.
The standard output-token policy specifies a
maximum of 16384 tokens for non-thinking
configurations and 32768 tokens for
thinking-enabled configurations; a reply that exhausts it without a final answer counts as a failure (incorrect for multiple choice, not satisfied for free-form). 
For API-based reasoning models, medium reasoning
effort is used where configurable. For local models, thinking is
turned on through the suggested method in the corresponding model card.

\noindent
\textbf{Image Generation Settings.}\label{app:dw_hosted_editors}
We evaluate models using their supported image-editing interfaces and native output resolutions. For selected open-weight models, we additionally evaluate prompt-enhanced configurations that rewrite the original interaction instruction before image generation. Raw and prompt-enhanced configurations are reported separately. Several hosted vendors document inference-time steps that may plan from or rewrite the instruction before rendering, and these mechanisms differ: GPT Image 2.6 exposes a \texttt{complexity} parameter that controls planning before rendering (set \texttt{medium} in our requests, with \texttt{quality} also set to \texttt{medium})~\cite{openai2026gptimageprompting}; the Qwen Image 3.0 Pro API rewrites the prompt and enables thinking by default~\cite{alibaba2026qwenimageapi}; Gemini 3 image models think by default, at the \texttt{minimal} level for Gemini 3.1 Flash-Lite Image~\cite{google2026geminiimagegen}; Nano Banana 2.1 has thinking and non-thinking modes~\cite{deepmind2026nanobanana21}, and our requests leave the mode at the provider default; Seedream 5.0 offers prompt optimization (left at the provider default)~\cite{seedream2025seedream}; and Muse Image is described as an agent that reasons and self-refines~\cite{meta2026muse}. Some hosted models rejected certain requests due to content moderation filters (despite the inputs depicting ordinary dashboard interactions); we count these as generation failures. Failures count as incorrect for discrete metrics, while image-quality metrics (PSNR, SSIM, LPIPS) are computed only on successful generations. Generation success rates are reported separately.

\noindent
\textbf{Multiple-Choice Output Parsing.}
Model outputs are parsed using a common
answer-extraction protocol. Unparseable,
missing, or ambiguous completed responses
are counted as incorrect.

\noindent
\textbf{Task-Specific Semantic Evaluation.}

\emph{Describe the Future.} Each change fact is asked as two questions: does the description state or clearly imply the fact (satisfaction), and does it state or imply something that contradicts it (contradiction). T facts are asked through their value-free restatement. The judges see only the description and the fact, with no screenshots and no action. A fact is \emph{satisfied} (yes/no), \emph{contradicted} (no/yes), \emph{insufficient} (no/no) or \emph{inconsistent} (yes/yes). Preservation facts are asked the same way, and we report their contradicted share. For \emph{completeness}, the judges see the initial and true resulting screenshots, the action and the description, and choose \textit{complete}, \textit{mostly complete} or \textit{incomplete}; a description counts as capturing the important visible changes when both judges give $P(\text{complete})+P(\text{mostly complete})\geq 0.65$, and as not capturing them when both give at most 0.35. On the nine no-ops, the judges see both screenshots and the description and decide whether it states that no visible change occurred.

\emph{Describe the Action.} Agreement criteria compare the predicted action with the recorded one as text only: same operation and same target, plus same value and same step order when the recorded action has them. Plausibility criteria are judged from the initial and resulting screenshots and the prediction, without the recorded action: whether it commits to one concrete action sequence (\emph{specific}) and whether that sequence would produce the observed change without contradicting it (\emph{causal}). A prediction is a \emph{match} if all applicable agreement criteria and both plausibility criteria are yes, and an \emph{accepted alternative} if both plausibility criteria are yes but at least one agreement criterion is no. A prediction that says the action cannot be identified is never credited, and an unresolved criterion never yields success. On no-ops, the judges decide from the text alone whether the prediction states that no visible change occurred.

\emph{Render the Future.} The judges see the initial screenshot, the generated screenshot and the action, and answer for each fact whether it is true of the generated screenshot compared with the initial one (T facts again through their value-free restatement). The true resulting screenshot is never shown, and failed generations count as not satisfied.

\noindent
\textbf{Automated Semantic Judges.}
The two multimodal decision-model judges (PPLX Decider v1.2 and d3-ultra) and their consensus rule are described in Section~\ref{sec:dashworld}. Appendix \ref{app:dw_third_judge} describes the third judge (Qwen3.5-27B with reasoning), which decides the questions they leave unresolved; Appendix \ref{app:judge_protocol} measures how much the results depend on it, and Appendix \ref{app:dw_human_eval} reports the human validation. Appendix \ref{app:dw_diagnostics} reports the alternative metrics we also tested (embeddings, NLI, image features, and candidate matching) and why we use them only as diagnostics.

\noindent
\textbf{OCR text preservation.} We run RapidOCR\footnote{\url{https://github.com/rapidai/rapidocr}} (PP-OCRv5) with six per-language recognizers and merge their detections at IoU $\geq 0.5$, keeping the higher-confidence box. Text is normalized by NFKC, case folding and removal of all whitespace. Anchors are text boxes in the initial screenshot with confidence $\geq 0.8$ and at least two normalized characters that reappear in the true resulting screenshot with normalized edit distance $\leq 0.1$. Each anchor is matched one-to-one to a box of the same script in the edited image at the same position (IoU $\geq 0.3$, or centres within $\min(1.5\times$ line height, 32\,px$)$), taking pairs greedily by text distance. An anchor is \emph{preserved} if the matched text has normalized edit distance $\leq 0.2$, \emph{corrupted} otherwise, and \emph{missing} if no box matches; we report the preserved share. As controls, we score the initial screenshot after downscaling it to a 1024-pixel long side and back to the editor's output size (saved in the editor's format), and after resizing it to that size and saving it as JPEG at quality 85.
\section{Dashboard Action Inventory}
\label{app:dw_actions}
Before collection we drafted an initial list of 62 dashboard operations in ten groups: the seven interaction intents of Yi et al. (Select, Explore, Reconfigure, Encode, Abstract/Elaborate, Filter, Connect), Data and View Specification and Process and Provenance from Heer and Shneiderman~\cite{heer2012interactive}, and a group of other common dashboard operations. The list guided collection; it is not a label set, and one interaction can serve several purposes (clicking a bar can select it and filter other views). Many listed operations, such as editing layouts, deriving fields, or exporting, are authoring or account features that viewers of published Tableau Public dashboards cannot use. Below we list the operations that occur in at least one of the 618 benchmark transitions, according to the action labels of Appendix \ref{app:dw_collector}.

\noindent
\textbf{Select.}  Click a mark such as a bar, point, or map region; hover to highlight a mark; brush a rectangular region; click a legend entry; select several items in a checkbox list; find an item through a search box.

\noindent
\textbf{Explore / Navigate.} Zoom a map in or out; pan or re-center a map; scroll a list, table, or chart; switch tabs or sheets; step through time with next-year or playback buttons; drill through from a mark or row to a detail view; move to another dashboard through a navigation button.

\noindent
\textbf{Reconfigure.} Sort through a sort menu, a sort-direction icon, or a column header; regroup results through a ``show results by'' control.

\noindent
\textbf{Encode.} Change the chart type through a control (\eg, bar chart to map, stacked to split bars); switch between absolute and relative values (\eg, ``\% of total'', per capita); change the field that sets the color or the mark size; change an axis scale.

\noindent
\textbf{Abstract / Elaborate.} Drill down through a drill-level menu or an axis expand control; roll up through a ``back to'' link; show details on demand through tooltips or a row's details button; switch between a chart and a data-table view.

\noindent
\textbf{Filter.} Filter with a dropdown, checkbox list, slider, date range, or search box; set a threshold or a top-$N$ value; clear a filter; cross-filter other views by selecting a mark; keep only or exclude values from a tooltip menu; toggle a category through the legend.

\noindent
\textbf{Connect.} Brushing and linking: a selection in one view highlights related items in the others.

\noindent
\textbf{Data and View Specification.} Change the displayed measure, the data source, or an author-defined parameter through a dropdown, a radio button, a stepper, or a typed value; change time granularity (\eg, day/week/month/year buttons).

\noindent
\textbf{Process and Provenance.} Undo; revert or reset the view (\eg, a map's home button).

\noindent
\textbf{Other.} Maximize or hide a panel; compare time periods through a comparison-year control.

\section{Dashboard Transition Collector}
\label{app:dw_collector}

\begin{figure*}[!t]
\centering
\begin{minipage}[t]{0.32\textwidth}
\centering
\includegraphics[width=\linewidth]{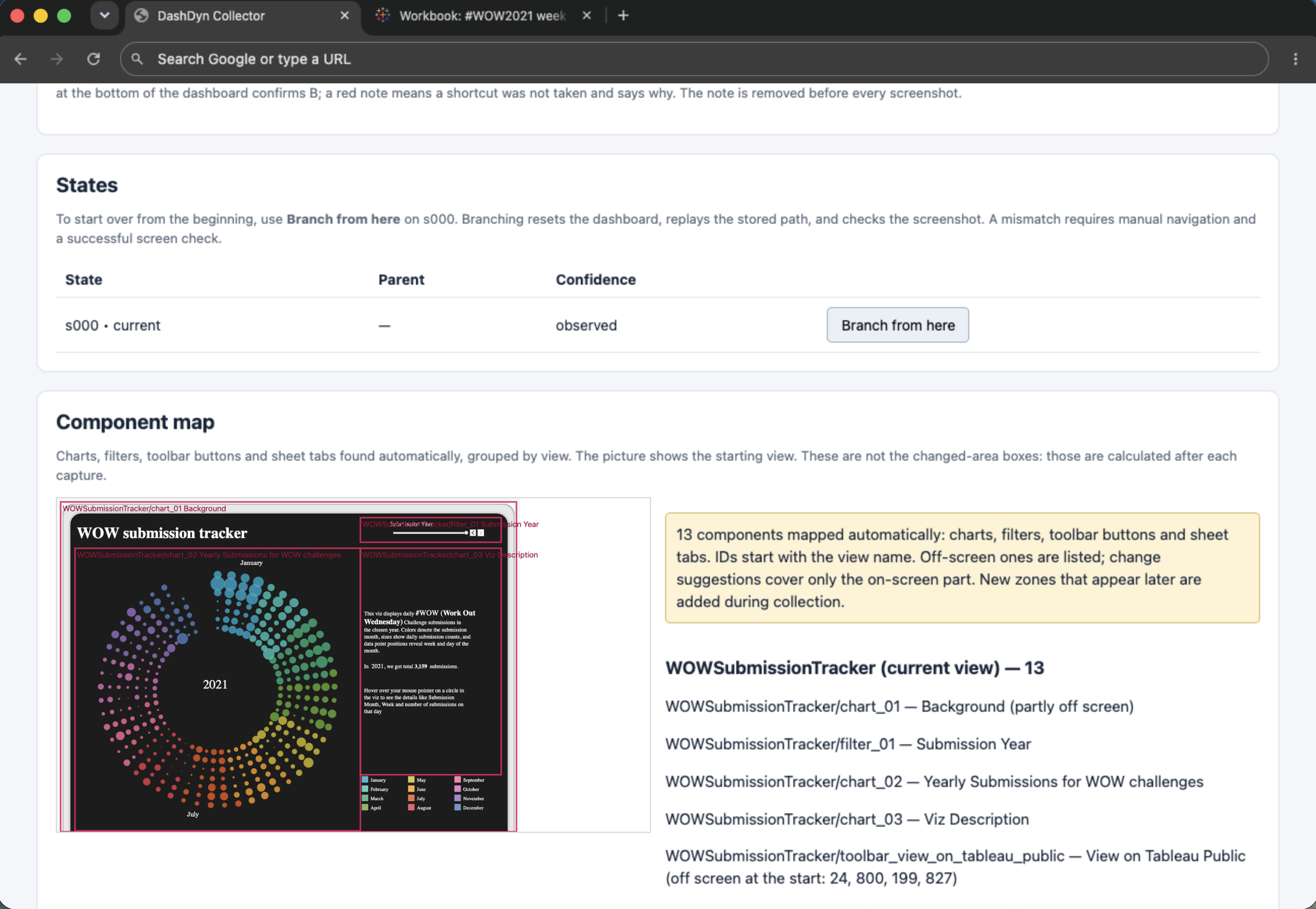}
\par\smallskip
{\small (a) States and component map}
\end{minipage}\hfill
\begin{minipage}[t]{0.32\textwidth}
\centering
\includegraphics[width=\linewidth]{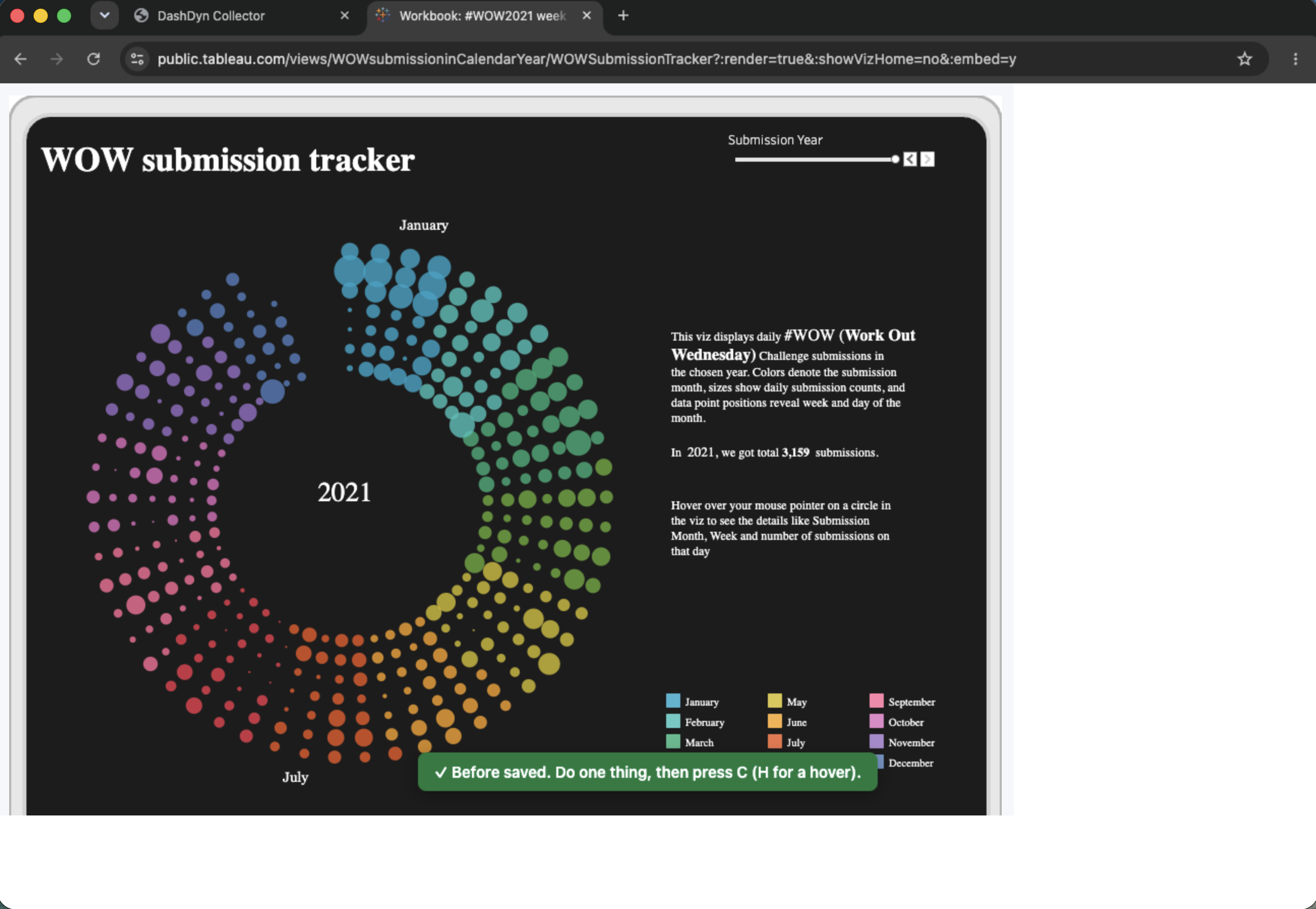}
\par\smallskip
{\small (b) Interaction capture}
\end{minipage}\hfill
\begin{minipage}[t]{0.32\textwidth}
\centering
\includegraphics[width=\linewidth]{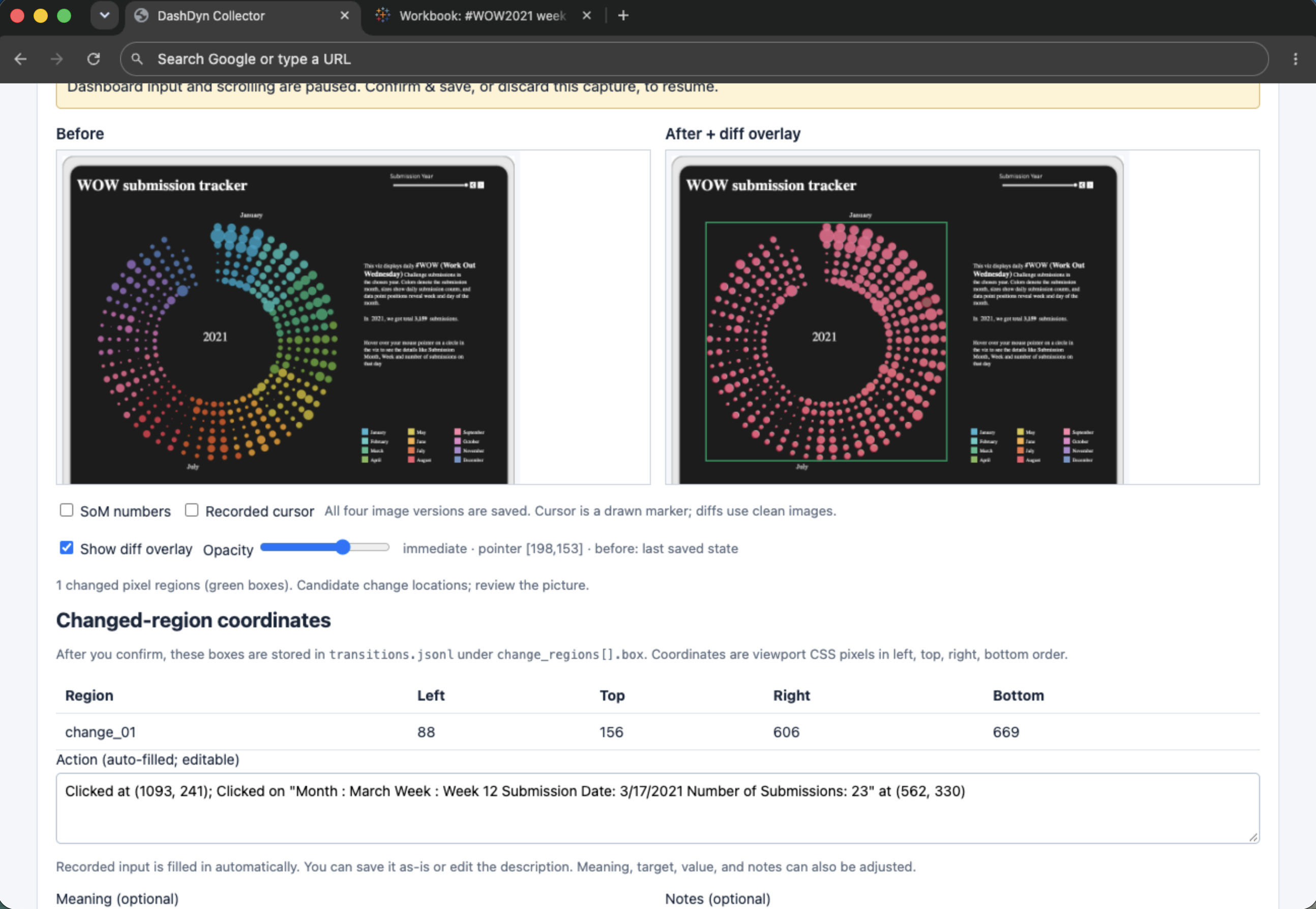}
\par\smallskip
{\small (c) Transition review}
\end{minipage}
\caption{Dashboard transition collector. (a) State management supports branching through reset, replay, and screenshot verification; the component map identifies interface elements by view. (b) The dashboard-side interface confirms that the initial state has been saved and prompts the operator to perform and capture an interaction. Collector notifications are removed before screenshot capture. (c) The review interface displays before-and-after screenshots, an optional difference overlay, candidate changed-region boxes, and an editable action description. Component-map boxes describe interface structure, whereas changed-region boxes identify candidate visual changes. The colored difference overlay is a review aid rather than the dashboard's native appearance.}
\label{fig:dw_collector}
\end{figure*}

We develop a browser-based collector to record and inspect action-conditioned dashboard transitions. The interface separates interaction with the live dashboard from management and review of the recorded data. It combines screenshot capture, action descriptions, page metadata, state branching, component mapping, and visual change inspection. Figure~\ref{fig:dw_collector} illustrates these functions. The screenshots show the collection interface; the dashboard observations used in the benchmark are captured at the fixed resolution of $1280\times720$ described in Sec.~\ref{sec:dw_collection}.

\noindent
\textbf{Recording workflow.} The operator first records the initial dashboard state, then performs an action or a short sequence of related actions implementing one operation, and captures the resulting state. For example, setting a filter may require opening its menu, searching for a value, and selecting that value. The dashboard-side interface confirms that the initial state has been saved and provides keyboard shortcuts for capture (Fig.~\ref{fig:dw_collector}(b)). In manual mode, used for all human recordings, the before and after screenshots are taken immediately when the operator presses the capture keys; for hover interactions, a dedicated shortcut waits up to 5\,s for a tooltip to appear and then captures it, so transient tooltips are kept. About 0.3\,s after each capture a second screenshot is taken; if it differs or Tableau requests are still pending, the capture is marked as a late change and the review shows a warning so the operator can retake it. Agent recordings use a stable capture instead: after a 0.7\,s wait, frames are taken 0.4\,s apart until three consecutive frames are equivalent and no Tableau request has been active for 1\,s (10\,s timeout), followed by a 3\,s recheck; agent hover captures remain immediate. Collector notifications are removed before every screenshot, so they never appear in the stored images.

\noindent
\textbf{State management and branching.} The collector maintains a list of recorded states with identifiers, parent links, and state-status information (Fig.~\ref{fig:dw_collector}(a)). The \emph{Branch from here} operation resets the dashboard (new tab, cleared storage and cache), replays the stored interaction path (clicks, scrolls, keys, typing, hovers, and drags), and checks each reconstructed screenshot against the stored one. A replayed state matches when fewer than 16 pixels differ (a pixel differs when an RGB channel changes by more than 10) and the position and size of the dashboard frame are unchanged. If the check fails, the interface requires manual navigation and a successful screen check before proceeding. Branching from the initial state restarts exploration, while branching from an intermediate state supports recording alternative actions from a shared starting point. This capability also supports the targeted evidence collection described in Sec.~\ref{sec:dw_qgen}.

\begin{figure*}[!t]
  \centering
  \includegraphics[width=\textwidth]{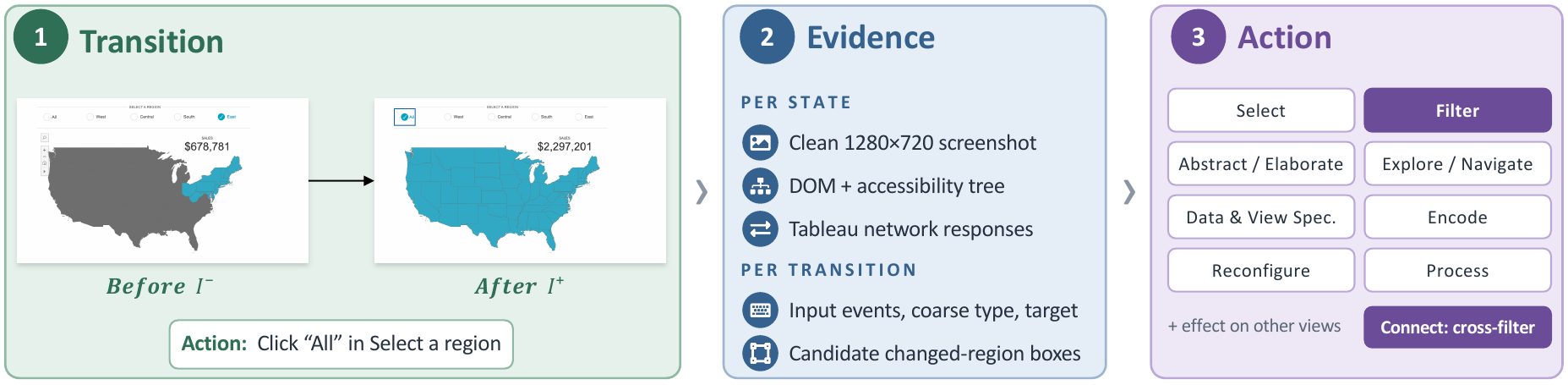}
  \caption{\textbf{What the collector records.} (1) Each transition pairs the before and after screenshots ($I^{-}\rightarrow I^{+}$) with the recorded action. (2) Per state we store the clean 1280$\times$720 screenshot, the DOM and accessibility tree, and Tableau's network responses; per transition, the input events, a coarse action type with its target component, candidate changed-region boxes, and the before/after pair. (3) After collection, each transition is labeled with an action family from Appendix \ref{app:dw_actions}; this example is a filter that also updates the map (cross-filter). None of this metadata is shown to evaluated models.}
  \label{fig:dw_collection_artifacts}
\end{figure*}

\noindent
\textbf{Component mapping.} The collector automatically identifies dashboard components, including charts, filters, toolbar buttons, and sheet tabs, and groups them by view. It displays a component inventory together with an annotated starting screenshot, using identifiers prefixed by the view name (Fig.~\ref{fig:dw_collector}(a)). Components outside the visible viewport remain listed, and newly appearing regions can be added during collection. 

\noindent
\textbf{Transition review and action descriptions.} After capture, the review interface presents the initial and resulting screenshots side by side (Fig.~\ref{fig:dw_collector}(c)). Dashboard input and scrolling are paused until the operator confirms and saves the capture or discards it. Recorded input automatically populates an editable action description, which can contain interaction coordinates and available target information. The operator can refine this description and adjust supplementary fields: where the action happened, its value, its meaning, and review flags. The review interface also provides optional numbered markers and a recorded-cursor visualization. 

\noindent
\textbf{Visual change inspection.} The collector shows an adjustable difference overlay and proposes candidate boxes around changed pixels. A pixel counts as changed when any RGB channel differs by more than 10; changed pixels are grouped on an 8-pixel grid, groups within 24 pixels are merged, and regions with fewer than 32 changed pixels are dropped. Screenshots are taken at a device scale factor of 1 without cropping, so the boxes map one-to-one to screenshot pixels. The Render the Future pixel metrics do not use these boxes; they recompute the changed region from the before and after screenshots.

\noindent
\textbf{Recorded evidence.} Per state, the collector stores the clean $1280\times720$ screenshot, which is the only image used in the benchmark, the DOM snapshot, the accessibility tree, and the Tableau server responses received since the previous state (\autoref{fig:dw_collection_artifacts}); copies with the recorded cursor or numbered element boxes are drawn only for review, since they would reveal where the action took place. Per transition, it stores the raw input events, the editable action description with a coarse type (hover, filter, navigate, or other) and the target component, the suggested changed components, candidate changed-region boxes, and review flags (no-op, transient overlay, layout change, off-screen change, invalid). State links and replay paths provide context for revisiting previously observed states. The initial transition corpus is recorded through human interaction; the browser agent uses the same collection tool for supplementary observations requested during question generation. The benchmark uses only the clean screenshots and the action texts written for each task; the other collector outputs support construction and review and are never shown to evaluated models.

\noindent
\textbf{Action distribution.} We label every transition with one operation from the inventory of Appendix \ref{app:dw_actions} (family and subtype), plus an optional effect on other views such as cross-filtering. When an interaction is a short sequence of actions, the label describes its main operation. 

\autoref{tab:dw_action_dist} gives the distribution over the 2410 collected transitions and the 618 transitions used in the benchmark. Filtering, selection, and details on demand (mostly tooltips) dominate the collection; the benchmark has more selections (32.0\% vs.\ 21.9\%) and fewer details-on-demand interactions (12.0\% vs.\ 21.6\%). Encoding, reconfiguration, and process operations are rare in both (under 2\% each), as most published dashboards expose few such controls. About a quarter of transitions also update other views through cross-filtering or linked highlighting (21.9\% of the collection, 26.5\% of the benchmark).

\begin{table}[t]
\centering
\footnotesize
\setlength{\tabcolsep}{5pt}
\caption{Action families in the collection and the benchmark (count, \%). Benchmark: the transitions behind the multiple-choice questions and the free-form items.}
\label{tab:dw_action_dist}
\begin{tabular}{@{}lrrrr@{}}
\toprule
\rowcolor{DWHeader}
& \multicolumn{2}{c}{\textbf{Collection}} & \multicolumn{2}{c}{\textbf{Benchmark}} \\
\rowcolor{DWSubHeader}
\textbf{Family} & \textbf{n} & \textbf{\%} & \textbf{n} & \textbf{\%} \\
\midrule
Filter              & 660 & 27.4 & 136 & 22.0 \\
Select              & 528 & 21.9 & 198 & 32.0 \\
Abstract / Elaborate & 520 & 21.6 & 74 & 12.0 \\
Explore / Navigate  & 398 & 16.5 & 120 & 19.4 \\
Data and View Spec. & 151 & 6.3 & 48 & 7.8 \\
Encode              & 27 & 1.1 & 11 & 1.8 \\
Reconfigure         & 20 & 0.8 & 7 & 1.1 \\
Process             & 12 & 0.5 & 4 & 0.6 \\
Other / no effect   & 94 & 3.9 & 20 & 3.2 \\
\midrule
Total               & 2410 & 100 & 618 & 100 \\
\bottomrule
\end{tabular}
\end{table}

\section{Judge Protocol \& Sensitivity to the Third Judge}
\label{app:judge_protocol}

The decision model judges and the task-specific questions are described in Appendix \ref{app:dw_experimental_settings}, the third judge in Appendix \ref{app:dw_third_judge}, the human validation in Appendix \ref{app:dw_human_eval}, the judge prompts in Appendix \ref{app:dw_prompts}, and the alternative metrics we tested in Appendix \ref{app:dw_diagnostics}. Here we measure how much the reported results depend on the third judge: We recompute every model's score from two-judge consensus alone, counting unresolved questions as not satisfied (Render and Describe the Future) or not valid (Describe the Action), and compare the resulting model rankings with the reported ones by Kendall's $\tau_b$ (\autoref{tab:judge_sensitivity}). Rankings barely change for Render the Future ($\tau_b = 0.933$; largest change of a model's rate: 3.5 points) and Describe the Future (0.909; 5.8 points). Describe the Action depends much more on it: $\tau_b$ is 0.387 over all configurations (0.715 for the local ones and 0.097 for the hosted ones).

\begin{table}[t]
\centering
\footnotesize
\setlength{\tabcolsep}{5pt}
\caption{Effect of the third judge (Qwen3.5-27B). $\tau_b$: rank correlation between two-judge consensus alone and the reported results; $\Delta_{\max}$: largest change of a model's rate (points); Yes / No: third-judge verdicts (Describe the Future: satisfaction / contradiction questions; Describe the Action: criteria).}
\label{tab:judge_sensitivity}
\begin{tabular}{@{}lrrrr@{}}
\toprule
\rowcolor{DWSubHeader}
\textbf{Task} & $\tau_b$ & $\Delta_{\max}$ & \textbf{Yes} & \textbf{No} \\
\midrule
Render the Future   & 0.933 & 3.5  & 305        & 2403 \\
Describe the Future & 0.909 & 5.8  & 392 / 1578 & 1876 / 304 \\
Describe the Action & 0.387 & 59.3 & 3697 & 3134 \\
\bottomrule
\end{tabular}
\end{table}
\providecommand{\hv}[1]{\textcolor{red}{#1}}
\section{Human Evaluation}
\label{app:dw_human_eval}

\begin{figure*}[p]
  \centering
  \includegraphics[width=\textwidth]{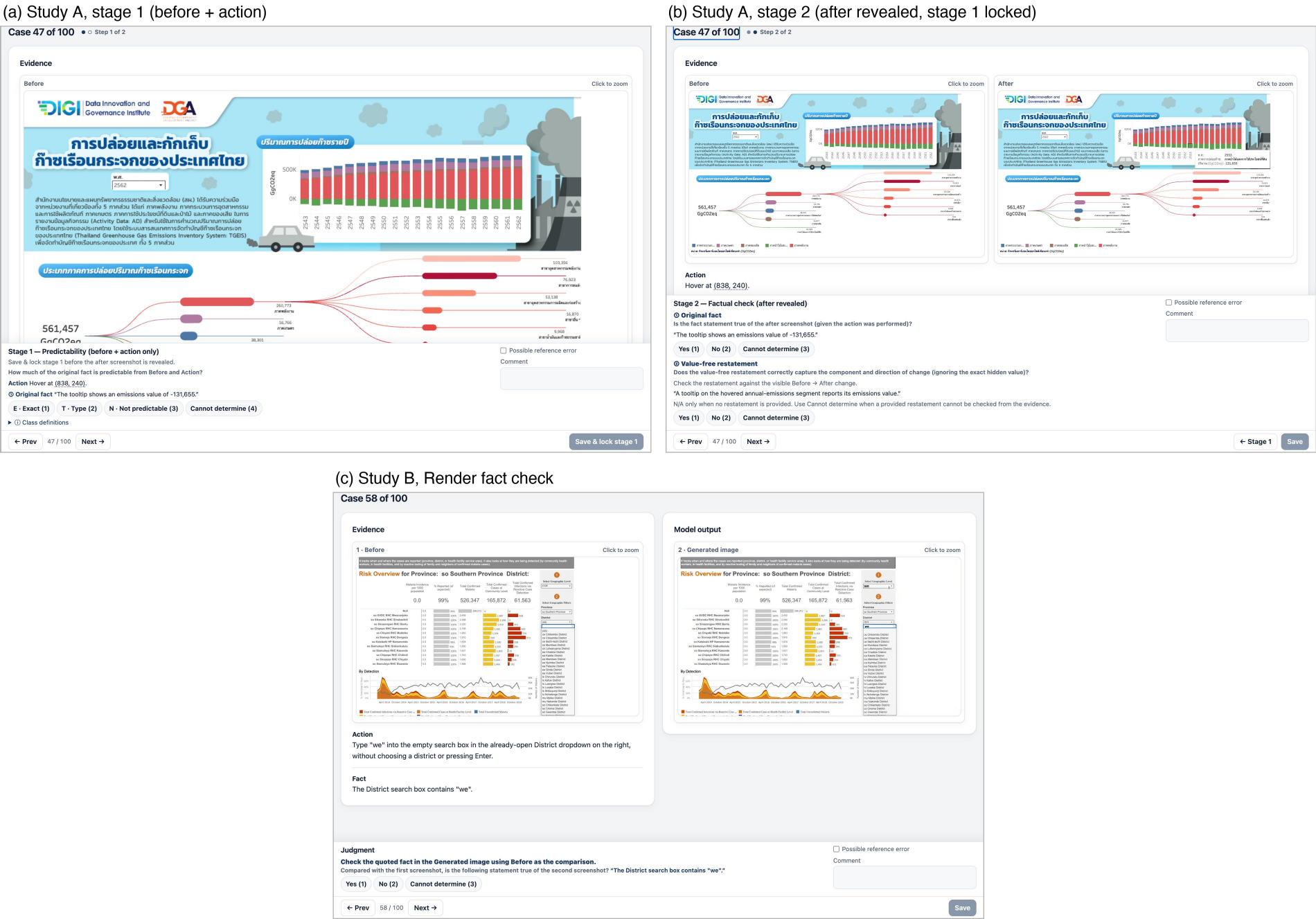}
  \caption{The annotation interface used in the human evaluation. (a)~Study~A, stage~1: annotators see the before screenshot, the action and the reference fact, and label its predictability; the after screenshot is hidden until stage~1 is saved and locked. (b)~Study~A, stage~2 of the same case: the after screenshot is revealed and annotators check the fact and its value-free restatement. (c)~Study~B: a Render fact, shown with the initial and the generated screenshot and asked as in the judge prompt. Cases are identified only by position; model names, judge verdicts and sampling strata are not shown.}
  \label{fig:dw_hv_tool}
\end{figure*}

We validate the reference facts and the automated judges with two blinded human studies of 100 cases each. Cases were drawn by stratified sampling from the official evaluation outputs (strata by fact type or judge decision source, model hosting, and task); wwe report unweighted agreement per criterion, using the final human label of each case. Each case showed the inputs of the corresponding judge question (\eg no screenshots for Describe the Future facts, and the generated rather than the true screenshot for Render). In Study A, the resulting screenshot and the value-free restatement were shown only after the first-stage answers were saved and locked (\autoref{fig:dw_hv_tool}). All annotators are authors of this paper; they did not see the model name, the judges' verdicts, or the stratum, and could answer \emph{cannot determine}.

\noindent
\textbf{Study A: references and completeness.} Two annotators independently checked 75 reference facts (25 exact, 25 trend, 13 not predictable, and 12 preservation facts): whether the fact holds in the resulting screenshot, whether its predictability label (E/T/N) is right, and, for trend facts, whether the value-free restatement captures the component and direction of change. They also rated 25 Describe the Future descriptions for completeness on the scale used by the judges (Appendix \ref{app:dw_experimental_settings}).

\noindent
\textbf{Study B: judge verdicts.} Two other annotators answered the exact questions the judges answer, worded as in the judge prompts, on 100 judged cases: 23 Describe the Future change facts and 6 preservation facts, 29 Render change facts and 9 preservation facts, and 33 Describe the Action criteria (15 plausibility, 12 agreement, 3 abstention, 3 no-op). The Describe the Action cases cover 15 hosted and 18 local configurations.

\noindent
\textbf{Adjudication and agreement.} The two annotators of each study agreed on 134 of 188 Study~A labels ($\kappa=0.60$; completeness compared as adequate vs.\ incomplete) and on 84 of 123 Study~B labels ($\kappa=0.46$). Each disagreement was labeled by a third adjudicator.

\noindent
\textbf{Results.} \autoref{tab:dw_human_eval} compares the final human labels with the benchmark labels.
Reference facts are largely confirmed: all preservation facts and value-free restatements, and 96.8\% of change facts. Agreement is 76.2\% for the predictability labels and 60.0\% for description completeness. For the judge verdicts, agreement is 89.7\% for Describe the Future contradiction, 78.3\% for satisfaction, and 75.9\% and 77.8\% for Render change and preservation facts. Describe the Action is weakest: plausibility agrees on 66.7\% and the agreement criteria on 50.0\% (counting \emph{cannot determine} as \emph{no}, as the criteria specify).
Initial inter-annotator agreement (71.3\% and 68.3\%) shows that the sampled cases were themselves hard to judge consistently, because difficult cases were deliberately over-represented and some dashboards are in languages the annotators do not read; annotators could answer \emph{cannot determine}, and some disagreements may reflect this. The same pattern holds on cases where both annotators agreed without adjudication (Consensus column).

\begin{table*}[t]
\centering
\footnotesize
\setlength{\tabcolsep}{5pt}
\caption{Agreement between the final human label and the benchmark label (\%). Each study had two annotators. Where they disagreed, a third annotator adjudicated. Consensus: $k/n$ on cases where both annotators agreed before adjudication; this subset may contain easier cases.}
\label{tab:dw_human_eval}
\begin{tabular}{@{}llrcr@{}}
\toprule
\rowcolor{DWSubHeader}
\textbf{Study} & \textbf{Criterion} & $n$ & \textbf{Agreement} & \textbf{Consensus} \\
\midrule
A & Preservation fact holds & 12 & 100.0 & 11/11 \\
A & Change fact holds & 63 & 96.8 & 43/45 \\
A & Structural restatement correct & 25 & 100.0 & 24/24 \\
A & Predictability (E/T/N) & 63 & 76.2 & 26/35 \\
A & Completeness (adequate vs.\ incomplete) & 25 & 60.0 & 12/19 \\
\midrule
B & Render: change fact satisfied & 29 & 75.9 & 16/19 \\
B & Render: preservation fact satisfied & 9 & 77.8 & 6/7 \\
B & DtF: fact satisfied & 23 & 78.3 & 12/16 \\
B & DtF: fact contradicted & 29 & 89.7 & 17/18 \\
B & DtA: agreement criteria & 12 & 50.0 & 4/8 \\
B & DtA: plausibility criteria & 15 & 66.7 & 7/12 \\
B & DtA: abstention & 3 & 100.0 & 1/1 \\
B & DtA: no change & 3 & 100.0 & 3/3 \\
\bottomrule
\end{tabular}
\end{table*}
\section{Extended Benchmark Statistics}
\label{sec:dw_extended_stats}

This section provides additional statistics on the
\paper{} collection and evaluation sets. We distinguish
recorded interactions, retained source transitions,
and task instances, since the same transition may
support multiple evaluation tasks.
\autoref{tab:dw_overlap} reports how the 618 retained transitions are shared between tasks. All 71 Pick the Future transitions also appear in the shared Render/Describe set, and the 475 Pick the Action questions refer to 437 distinct transitions. The main paper's count of 655 source transitions also counts the French replica captures shown in the 37 French Pick the Action questions; these share source transitions with their English counterparts, so by source transition the benchmark retains 618.

\begin{table}[t]
\centering
\footnotesize
\setlength{\tabcolsep}{5pt}
\caption{Task overlap of the 618 retained transitions. PtF: Pick the Future; PtA: Pick the Action; R/D: the shared Render/Describe set.}
\label{tab:dw_overlap}
\begin{tabular}{@{}lr@{}}
\toprule
\rowcolor{DWSubHeader}
\textbf{Tasks} & \textbf{Transitions} \\
\midrule
PtA only & 400 \\
R/D only & 120 \\
PtF + R/D & 61 \\
PtA + R/D & 27 \\
PtF + PtA + R/D & 10 \\
\midrule
Total & 618 \\
\bottomrule
\end{tabular}
\end{table}

\subsection{Language \& Domain Coverage}

\autoref{tab:dw_languages} presents the distribution
of dashboards, collected interactions, retained
transitions, and task instances across the 12
dashboard languages. English accounts for the
largest share of the benchmark, but all 12 languages
are represented in Pick the Action. The three
Render/Describe tasks share the same language
distribution because they use identical source
transitions. The 37 French Pick the Action questions reuse the source transitions of their English counterparts, so French contributes no separate retained transitions.

\begin{table}[t]
\centering
\footnotesize
\setlength{\tabcolsep}{5pt}
\caption{Language coverage. D: final dashboard instances; C: historically collected interactions; T: distinct source captures by recording dashboard; PtF: Pick the Future; PtA: Pick the Action; R/D: instances in each shared Render/Describe task. R/D is counted once in the table.}
\label{tab:dw_languages}
\begin{tabular}{@{}lrrrrrr@{}}
\toprule
\rowcolor{DWHeader}
& & & & \multicolumn{3}{c}{\textbf{Task instances}} \\
\rowcolor{DWSubHeader}
\textbf{Language} & \textbf{D} & \textbf{C} & \textbf{T} & \textbf{PtF} & \textbf{PtA} & \textbf{R/D} \\
\midrule
English & 95 & 1246 & 344 & 51 & 217 & 149 \\
French & 13 & 219 & 0 & 0 & 37 & 0 \\
Chinese & 10 & 79 & 37 & 0 & 33 & 4 \\
Portuguese & 11 & 135 & 33 & 1 & 28 & 6 \\
Thai & 7 & 111 & 32 & 1 & 22 & 11 \\
Italian & 8 & 100 & 31 & 5 & 26 & 8 \\
Russian & 7 & 120 & 29 & 4 & 21 & 11 \\
German & 9 & 114 & 27 & 3 & 19 & 10 \\
Spanish & 7 & 82 & 24 & 3 & 23 & 3 \\
Korean & 10 & 93 & 24 & 2 & 21 & 6 \\
Japanese & 7 & 64 & 23 & 0 & 15 & 8 \\
Arabic & 4 & 47 & 14 & 1 & 13 & 2 \\
\midrule
Total & 188 & 2410 & 618 & 71 & 475 & 218 \\
\bottomrule
\end{tabular}
\end{table}

We also characterize dashboard coverage using six categories derived from the original collection spreadsheet: Business, Environment, Time Series, Learning, Maps, and Health. \autoref{tab:dw_domains} reports the resulting distribution.

\begin{table}[t]
\centering
\footnotesize
\setlength{\tabcolsep}{5pt}
\caption{Dashboard categories and task coverage. D: dashboards; C: collected interactions; T: distinct retained transitions; PtF / PtA: Pick the Future / Pick the Action questions; R/D: items in each shared Render/Describe task. Categories are approximate.}
\label{tab:dw_domains}
\begin{tabular}{@{}lrrrrrr@{}}
\toprule
\rowcolor{DWSubHeader}
\textbf{Category} & \textbf{D} & \textbf{C} & \textbf{T} & \textbf{PtF} & \textbf{PtA} & \textbf{R/D} \\
\midrule
Business & 46 & 561 & 144 & 14 & 118 & 41 \\
Environment & 28 & 383 & 99 & 9 & 65 & 43 \\
Time Series & 38 & 422 & 120 & 19 & 90 & 43 \\
Learning & 16 & 189 & 49 & 4 & 34 & 19 \\
Maps & 48 & 654 & 145 & 18 & 123 & 52 \\
Health & 12 & 201 & 61 & 7 & 45 & 20 \\
\midrule
Total & 188 & 2410 & 618 & 71 & 475 & 218 \\
\bottomrule
\end{tabular}
\end{table}

\subsection{Interaction Characteristics}

We characterize the complexity of each retained
interaction using the replayable browser inputs.
Consecutive scroll events are collapsed into a
single scroll operation, consecutive typing events
into a text-entry operation, and repeated hovers
into one hover. Waiting events are excluded.

Since 616 of the 618 retained transitions end with a hover associated with the pointer resting on its target, we exclude this terminal hover when counting interaction steps. Under this convention, 428 transitions contain one non-hover step, 126 contain multiple steps, and 64 are hover-only interactions. \autoref{tab:dw_interactions} reports these counts by task.

\begin{table}[t]
\centering
\footnotesize
\setlength{\tabcolsep}{5pt}
\caption{Interaction complexity in distinct source
transitions. PtF: Pick the Future; PtA: Pick the Action;
R/D: shared Render/Describe set. Counts exclude
terminal pointer-rest hovers.}
\label{tab:dw_interactions}
\begin{tabular}{@{}lrrrr@{}}
\toprule
\rowcolor{DWSubHeader}
\textbf{Interaction} & \textbf{All} & \textbf{PtF} & \textbf{PtA} & \textbf{R/D} \\
\midrule
Hover only & 64 & 7 & 15 & 50 \\
One non-hover step & 428 & 53 & 336 & 115 \\
Multiple steps & 126 & 11 & 86 & 53 \\
\midrule
Total & 618 & 71 & 437 & 218 \\
\bottomrule
\end{tabular}
\end{table}

The 218 shared Render/Describe transitions include different forms of interaction and varying magnitudes of visual change. Besides the 71 Pick the Future transitions, the remaining 147 were selected to improve coverage across action types and change extents.

\autoref{tab:dw_render_actions} shows the recorded
action categories for this subset. Among the 209
non-diagnostic transitions, the median fraction of
changed image pixels is 4.4\%, with a 90th percentile
of 20.5\%. This variation includes localized changes
as well as interactions affecting substantial portions
of the dashboard.

\begin{table}[t]
\centering
\footnotesize
\setlength{\tabcolsep}{5pt}
\caption{Action categories in the shared
Render/Describe evaluation set, according to
the curated Render manifest (categories from the Render manifest; they differ from the step counts in \autoref{tab:dw_interactions}).}
\label{tab:dw_render_actions}
\begin{tabularx}{\columnwidth}{@{}Xr@{}}
\toprule
\rowcolor{DWSubHeader}
\textbf{Action category} & \textbf{Transitions} \\
\midrule
Click & 92 \\
Hover & 61 \\
Type & 47 \\
Two clicks & 6 \\
Click--type--click & 2 \\
Scroll & 1 \\
Diagnostic & 9 \\
\midrule
Total & 218 \\
\bottomrule
\end{tabularx}
\end{table}

\subsection{Evaluation Input Characteristics}

\autoref{tab:dw_input_stats} summarizes the number
of input images, candidate answers, and textual
prompt lengths for each task. Pick the Future
presents five screenshots: one initial state and
four candidate outcomes. Pick the Action presents
two screenshots and four textual action candidates.
The remaining tasks have no multiple-choice
candidates.

Token counts are computed over the complete textual
request, excluding image tokens, using the
Qwen3.5-9B tokenizer and the \texttt{o200k\_base}\footnote{\url{https://github.com/openai/tiktoken}}
tokenizer. They are based on the recorded evaluation
prompts and the corresponding task templates,
including the multiple-choice solver prompt,
the Render instruction, and the free-form
description prompts. Vision tokens are not reported
because their number depends on the model-specific
image encoder.

\begin{table*}[t]
\centering
\footnotesize
\setlength{\tabcolsep}{4pt}
\caption{Evaluation input statistics. Images:
screenshots per instance; candidates: multiple-choice
options; Qwen tokens: median and 10th--90th percentile
of textual input tokens using the Qwen3.5-9B tokenizer;
\texttt{o200k}: median using \texttt{o200k\_base}.
Image tokens are excluded.}
\label{tab:dw_input_stats}
\begin{tabular}{@{}lrrrr@{}}
\toprule
\rowcolor{DWSubHeader}
\textbf{Task} & \textbf{Images} & \textbf{Candidates} & \textbf{Qwen tokens, median (P10--P90)} & \textbf{\texttt{o200k} median} \\
\midrule
Pick the Future & 5 & 4 & 147 (138--164) & 136 \\
Pick the Action & 2 & 4 & 218 (184--257) & 204 \\
Render the Future & 1 & -- & 64.5 (53--78) & 57.5 \\
Describe the Future & 1 & -- & 86 (84--105) & 79 \\
Describe the Action & 2 & -- & 94 (94--94) & 92 \\
\bottomrule
\end{tabular}
\end{table*}

\section{Third Judge (Qwen3.5 27B)}
\label{app:dw_third_judge}
Every question the two decision-model judges leave unresolved is decided by Qwen3.5-27B (with reasoning on and greedy decoding); its verdict is read from the last line of its answer, and an unparseable answer is retried. Its prompts are in \autoref{app:dw_prompts}.

\section{Question Review \& Removal}
\label{app:dw_question_drop}
Of the 598 questions before review (\autoref{sec:dw_qgen}), we reviewed, flagged, and removed 52 that were ambiguous, flawed, shortcut-prone, or too easy to be informative: 48 Pick the Action and 4 Pick the Future questions.

\section{Preservation in Describe the Future}
\label{app:dw_dtf_pres}
Preservation facts state what should stay unchanged after the interaction. A description need not restate everything that stays the same, so we score these facts only for contradiction. The contradicted share ranges from 1.3\% to 11.6\% across configurations (Pres.\,C.\ in \autoref{tab:dw_results_freeform_full}); it stays below 3\% for every Claude and GPT configuration. Over all configurations, descriptions affirm 63.7\% of the preservation facts, leave 30.1\% unaddressed, contradict 5.3\%, and are judged both affirmed and contradicted for the remaining 0.8\%.
Across configurations, affirming more preservation facts goes with slightly fewer contradictions (Spearman $\rho=-0.33$; Claude Opus 5.5 affirms 86\% and contradicts 1.8\%). Breaking what should stay fixed goes instead with inventing changes: the preservation contradiction rate rises with the share of contradicted change facts ($\rho=0.45$).

\section{Additional Multiple-choice Analyses}
\label{app:dw_mcq_more}

\noindent
\textbf{Forward versus inverse prediction.}
In 28 of the 33 configurations, Pick the Future accuracy is lower than Pick the Action accuracy; the exceptions are four near-ceiling hosted configurations (Claude Sonnet 5.5, Claude Haiku 5.5 and GPT-6.1 Terra without reasoning, Gemini 3.8 Flash) and Qwen3.6-35B with reasoning (78.9\% vs.\ 76.8\%). The gap is largest for weaker models, \eg Gemini 3.1 Flash-Lite (63.4\% vs.\ 85.5\%).  Image-editing models used as zero-shot Pick the Future scorers stay near chance (Appendix \ref{app:dw_diagnostics}).

\noindent
\textbf{Reasoning does not consistently help.}
Reasoning improves Qwen3.8-27B on both tasks (76.1$\rightarrow$90.1\% and 86.3$\rightarrow$92.6\%) and GPT-6 Luna (73.2$\rightarrow$93.0\% and 80.6$\rightarrow$93.5\%), but lowers Gemma-4 12B (53.5$\rightarrow$43.7\% and 68.4$\rightarrow$57.3\%), largely because its reasoning runs often exhaust the output budget without answering (27 of 71 and 135 of 475 replies).

\section{Additional Qualitative Examples}
\label{app:dw_examples}

\begin{figure*}[t]
  \centering
  \includegraphics[width=\linewidth]{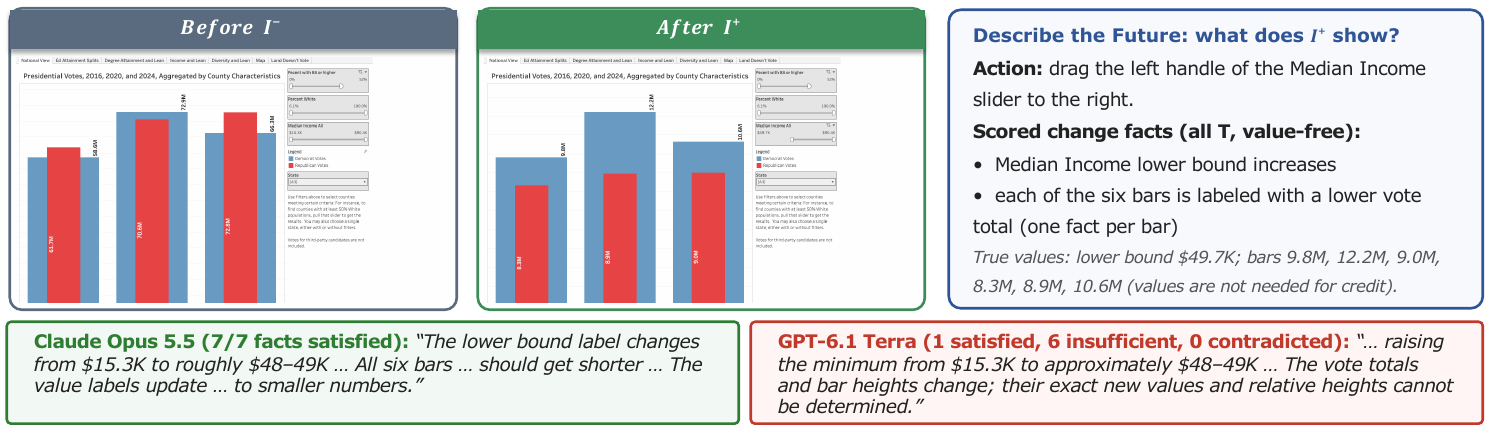}
  \caption{\textbf{Omission rather than contradiction in Describe the Future.} After the Median Income lower bound is raised, all scored change facts are trend facts, judged by direction rather than value. Claude Opus 5.5 predicts that the bound rises and every vote total falls (7/7 satisfied); GPT-6.1 Terra predicts the new bound but leaves the direction of the totals open (1 satisfied, 6 insufficient, none contradicted).}
  \label{fig:dw_dtf_omission}
\end{figure*}

\begin{figure*}[t]
  \centering
  \includegraphics[width=\linewidth]{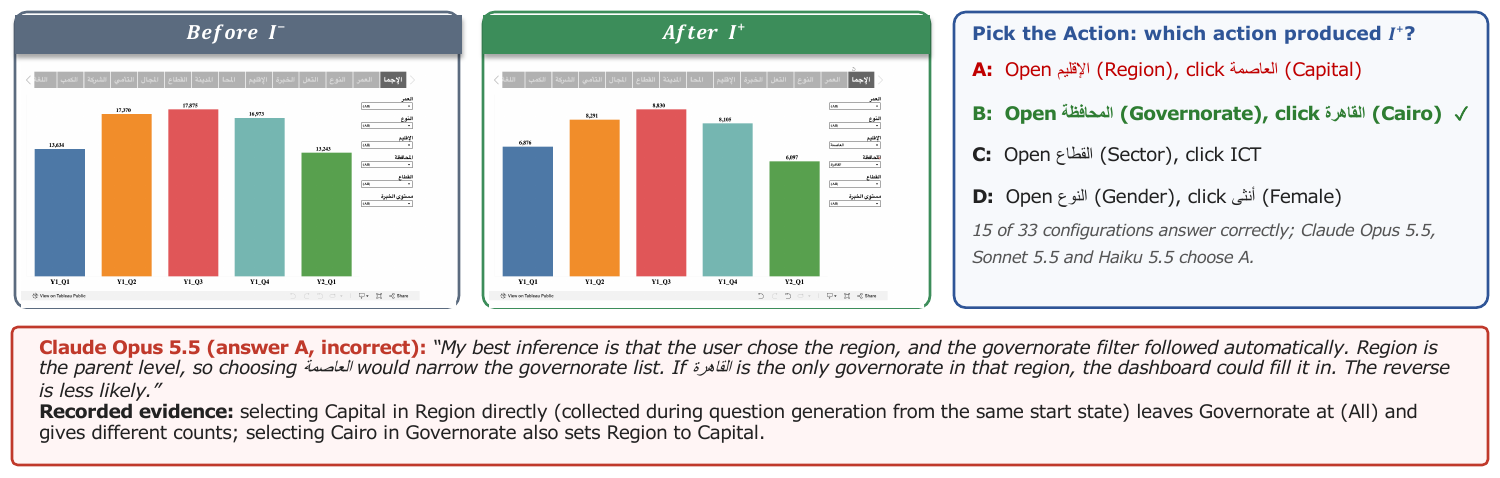}
  \caption{\textbf{A Pick the Action question on an Arabic dashboard that the Claude models miss.} Both the Region (Capital) and Governorate (Cairo) filters change; the recorded action selected Cairo in Governorate, which also sets Region. Claude Opus 5.5, Sonnet 5.5, and Haiku 5.5 choose the Region action, reasoning that the parent filter drives the child, while 15 of the 33 configurations chose the correct answer. Selecting Capital in Region directly, recorded from the same initial state during question generation, leaves Governorate at (All).}
  \label{fig:dw_pta_arabic}
\end{figure*}

\begin{figure*}[p]
  \centering
  \includegraphics[width=\textwidth]{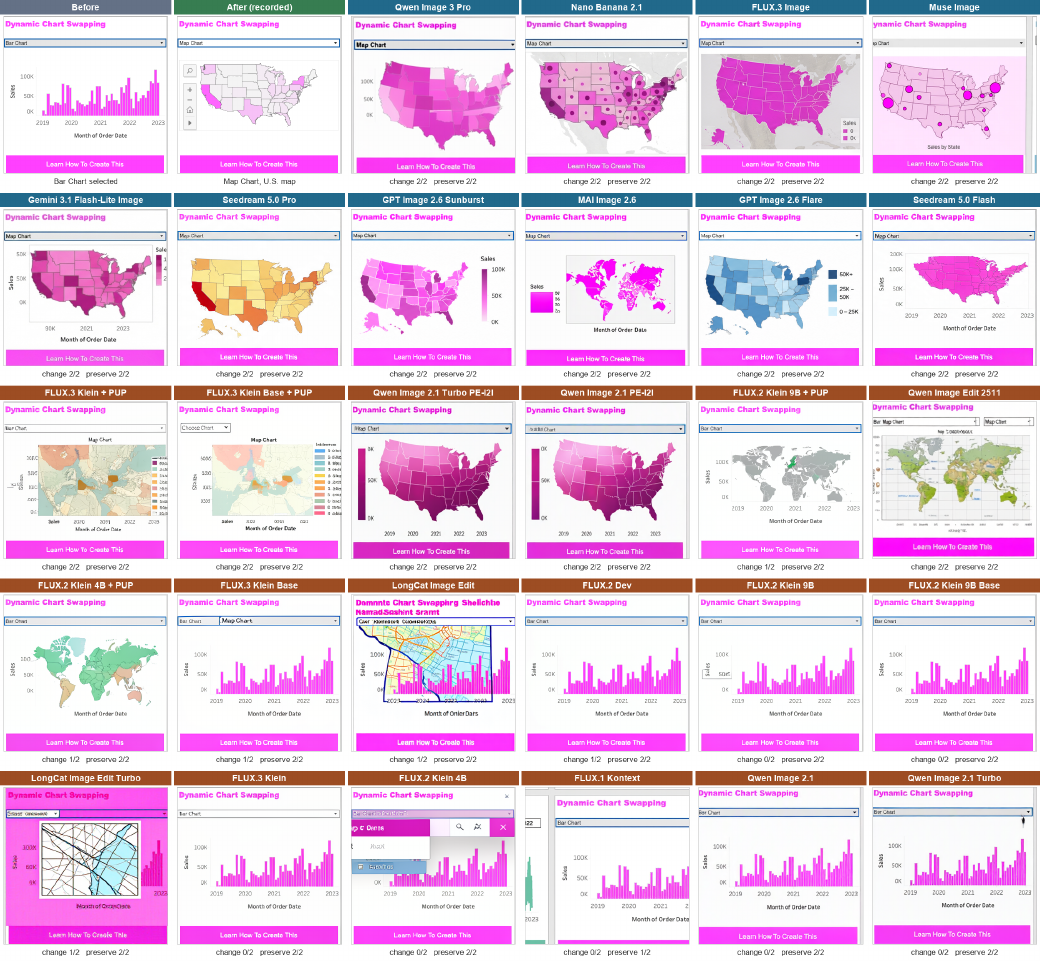}
  \caption{The Render example of \autoref{fig:dw_qualitative} for all the editors (crop of one panel; hosted editors in \textcolor{HostedBlue}{blue}, local in \textcolor{LocalOrange}{orange}, ordered by overall change-fact satisfaction). Each tile gives the final verdicts on this item's two change facts and two preservation facts.}
  \label{fig:dw_render_all}
\end{figure*}

\begin{figure*}[p]
  \centering
  \includegraphics[width=\textwidth]{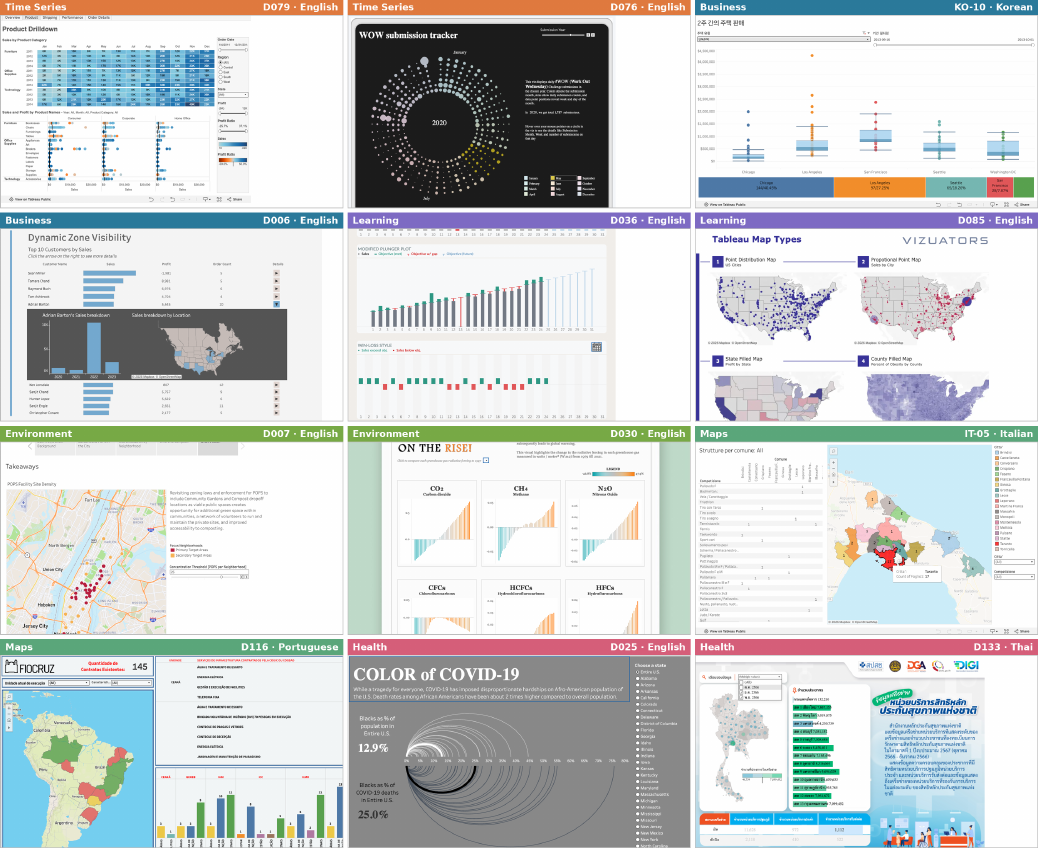}
  \caption{\textbf{Example dashboards.} Initial screenshots of twelve benchmark transitions, two per collection category (\autoref{tab:dw_domains}), spanning five dashboard languages.}
  \label{fig:dw_gallery}
\end{figure*}

\begin{figure*}[p]
  \centering
  \includegraphics[width=\textwidth]{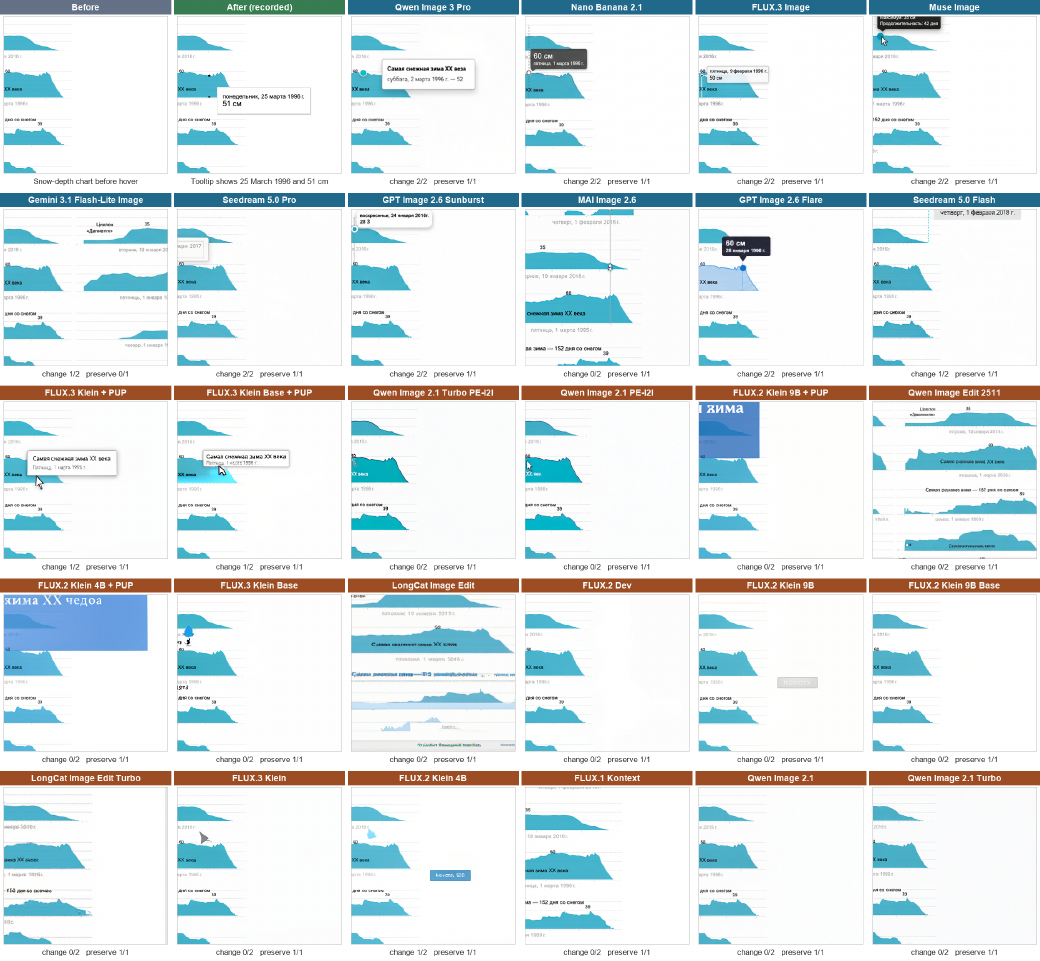}
  \caption{Render the Future on a Russian snowfall dashboard (D131): hovering over the snow-depth chart reveals a tooltip with the date and the depth (25 March 1996, 51\,cm; two change facts, one preservation fact). Both change facts are trend facts, so a tooltip with a different date or depth still counts. Layout as in \autoref{fig:dw_render_all}.}
  \label{fig:dw_render_all_d131}
\end{figure*}

\begin{figure*}[p]
  \centering
  \includegraphics[width=\textwidth]{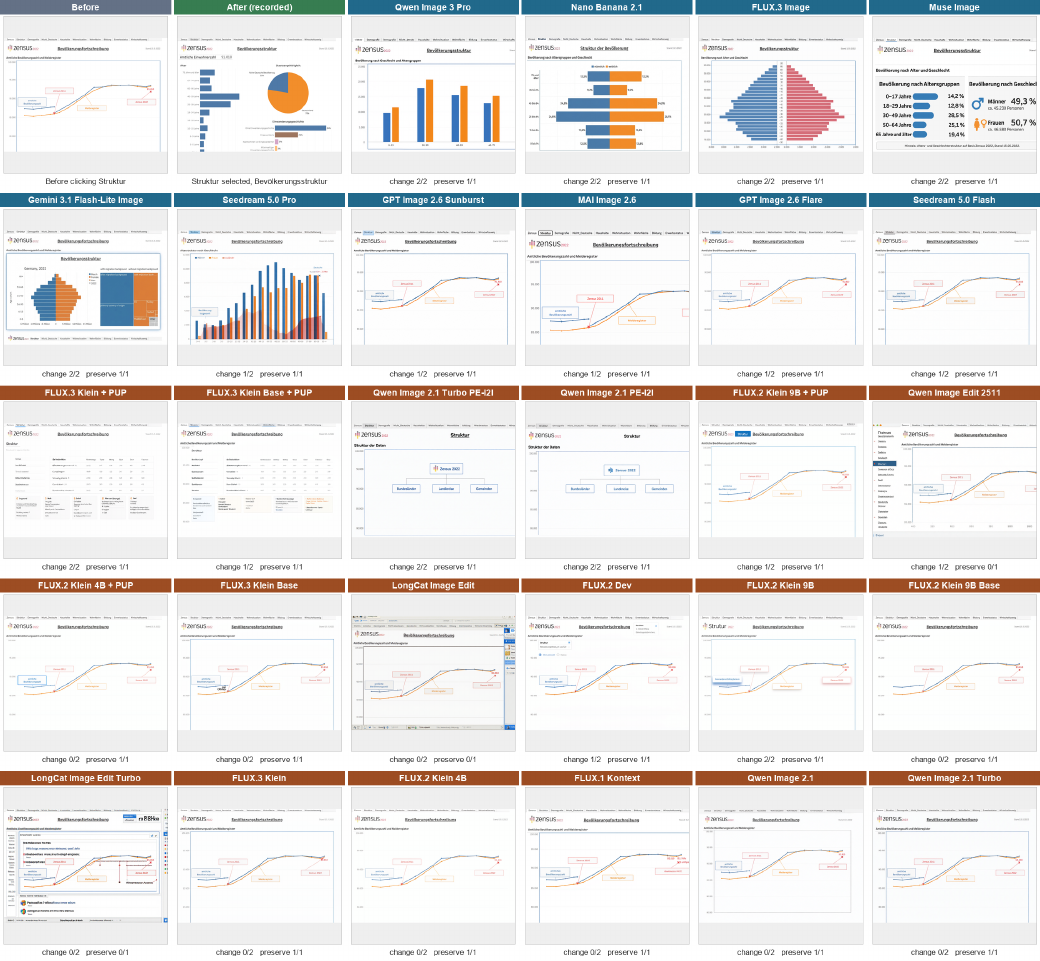}
  \caption{Render the Future on a German census dashboard (D106): clicking \emph{Struktur} replaces the whole view with the Bev\"olkerungsstruktur page (two change facts: the selected tab and the title; one preservation fact: the reporting date). Layout as in \autoref{fig:dw_render_all}.}
  \label{fig:dw_render_all_d106}
\end{figure*}

\begin{figure*}[p]
  \centering
  \includegraphics[width=\textwidth]{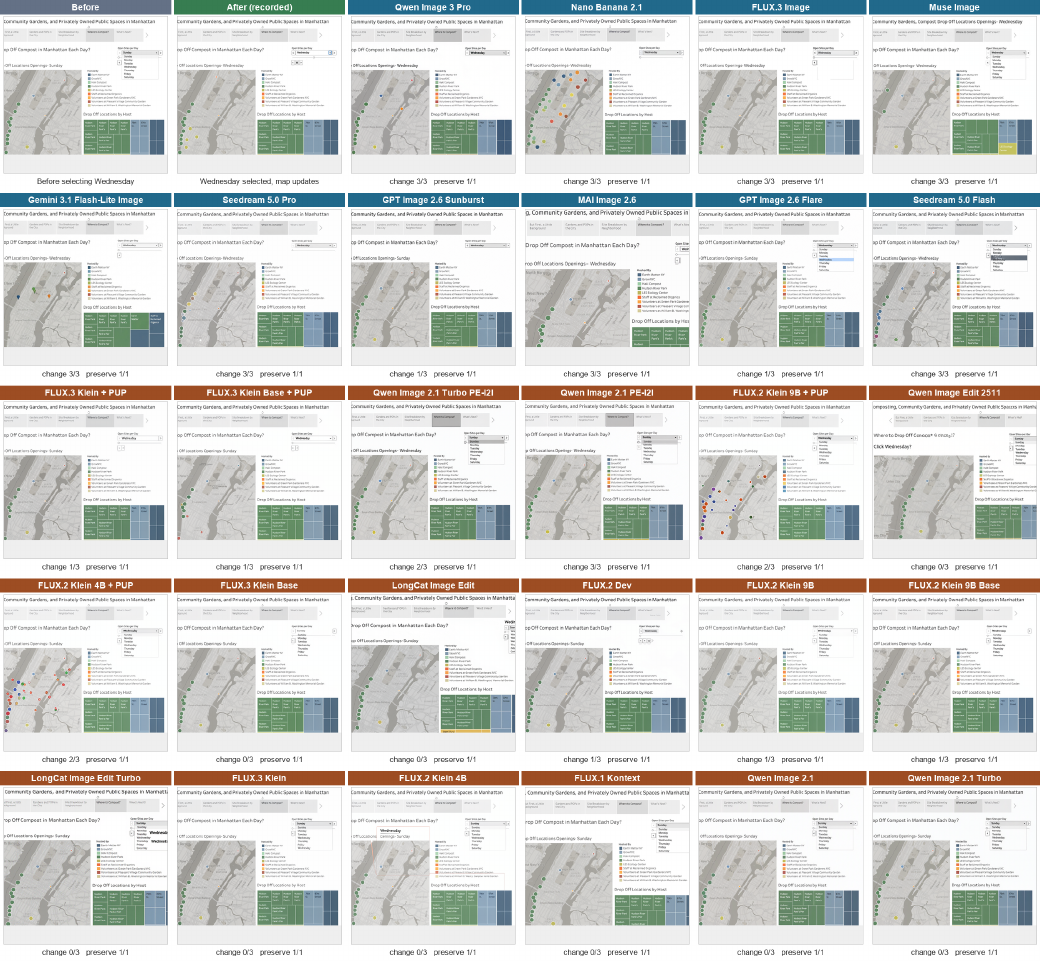}
  \caption{Render the Future on a Manhattan composting dashboard (D007): selecting \emph{Wednesday} updates the day dropdown, the map title and the map markers (three change facts; one preservation fact, the treemap title). Layout as in \autoref{fig:dw_render_all}.}
  \label{fig:dw_render_all_d007}
\end{figure*}

\autoref{fig:dw_dtf_omission} shows a Describe the Future omission and \autoref{fig:dw_pta_arabic} a Pick the Action question on an Arabic dashboard. \autoref{fig:dw_render_all} shows every editor on the Render example of the main paper, and \autoref{fig:dw_render_all_d131}, \autoref{fig:dw_render_all_d106} and \autoref{fig:dw_render_all_d007} show three more transitions: a tooltip, a page switch, and a dropdown that updates a map. \autoref{fig:dw_gallery} shows example dashboards.

\begin{figure}[p]
  \centering
  \includegraphics[width=\linewidth]{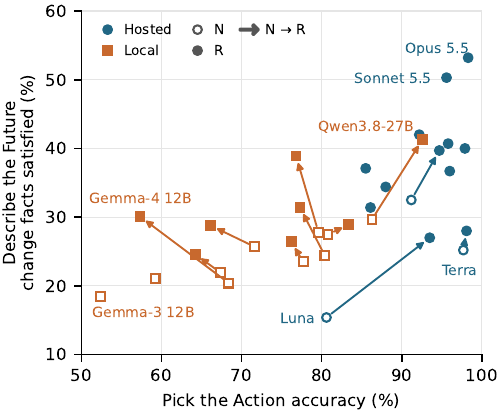}
  \caption{\textbf{Choosing is not describing.} Each point is one configuration: Pick the Action accuracy against the share of Describe the Future change facts its descriptions satisfy. Models near ceiling on multiple choice satisfy only 25--53\% of the facts.}
  \label{fig:dw_recog_describe}
\end{figure}

\begin{figure}[p]
  \centering
  \includegraphics[width=\linewidth]{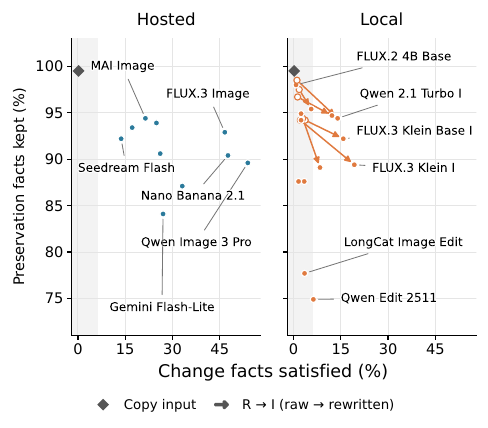}
  \caption{\textbf{Preserve vs.\ predict.} Each point is one editor: preservation facts kept against change facts satisfied. Raw local editors sit in the grey band (they mostly return the input); arrows show the gain from rewriting the action into an explicit edit instruction.}
  \label{fig:dw_preserve_predict}
\end{figure}

\section{Ethical Considerations}
\label{app:dw_ethics}
All dashboards were taken from Tableau Public, where they are available publicly and permitted to
be used by third parties for use in AI research and development\footnote{\href{https://public.tableau.com/app/data-policy}{https://public.tableau.com/app/data-policy}}, following prior dashboard benchmarks built on this source~\cite{kartha2026dashboardqa}. During the data collection, we did not find the content of any dashboard harmful or offensive. Interactions were recorded with our collection tool (Appendix~\ref{app:dw_collector}); the screenshots contain only publicly displayed content, and the release lists the source page of every dashboard. Questions and reference facts were generated with AI models and reviewed as described in \autoref{sec:dw_qgen}.

\section{Dataset \& Code Release}
\label{app:dw_release}
The evaluation code, the question-generation pipeline and the transition collector (Appendix~\ref{app:dw_collector}) will be released in our
\href{https://github.com/DabiriAghdam/DashWorld}{GitHub repository}. The benchmark will be released through that repository. For every question and transition, it contains the clean initial and resulting screenshots, the action text as given to the models, the options and answer key, the reference facts with their predictability labels, and the source dashboard page.

\section{Output Failure Statistics}
\label{app:dw_failures}
Outputs without a valid answer count as incorrect, and failed generations count as not satisfied. Pick the Future: 109 of 2343 outputs (108 exhausted the output budget); Pick the Action: 498 of 15675 (483 output budget, 15 other). Describe the Future: 233 of 7194 descriptions failed extraction (all exhausted the output budget). Describe the Action: 46 of 7194 (45 output budget, 1 server error). Render the Future: 14 of 6322 (12 content-moderation refusals, 2 upstream generation errors).

\section{Full Results}
\label{app:dw_full_results}

This section reports every evaluated configuration under the protocol of the main paper. \autoref{tab:dw_results_mcq_full} extends \autoref{tab:dw_results_mcq} to all 33 VLM configurations, including nine that the main paper omits for space; \autoref{tab:dw_results_render_full} extends \autoref{tab:dw_results_render} to all 29 editing configurations; \autoref{tab:dw_results_decision} reports 14 decision models, which return option probabilities and therefore take only the multiple-choice tasks; and \autoref{tab:dw_dta_criteria} breaks Describe the Action down by criterion.

\begin{table}[t]
\centering
\footnotesize
\setlength{\tabcolsep}{5pt}
\caption{Full multiple-choice results, all configurations (\%). N / R: without / with reasoning (if applicable, otherwise --). Accuracy on Pick the Future (PtF) and Pick the Action (PtA); replies without a valid answer count as incorrect.}
\label{tab:dw_results_mcq_full}
\begin{tabular}{@{}lcc@{}}
\toprule
\rowcolor{DWHeader}
& \multicolumn{2}{c}{\textbf{Multiple choice}} \\
\rowcolor{DWSubHeader}
\textbf{Model} & \textbf{PtF} & \textbf{PtA} \\
\midrule
\grouprow{3}{Hosted/API models}
Claude Opus 5.5              & -- / \second{97.2} & -- / \best{98.3} \\
Claude Sonnet 5.5            & -- / 95.8 & -- / 95.6 \\
Claude Haiku 5.5             & 91.5 / 93.0 & 91.2 / 94.7 \\
GPT-6.1 Terra                & \best{98.6} / 94.4 & 97.7 / \second{98.1} \\
GPT-6 Luna                   & 73.2 / 93.0 & 80.6 / 93.5 \\
Gemini 4 Argon               & -- / 94.4 & -- / 97.9 \\
Gemini 3.8 Flash             & -- / \best{98.6} & -- / 95.8 \\
Gemini 3.5 Flash-Lite        & -- / 77.5 & -- / 88.0 \\
Gemini 3.1 Flash-Lite        & -- / 63.4 & -- / 85.5 \\
Muse Ember                   & -- / 91.5 & -- / 96.0 \\
GLM-5.3 Flash                & -- / 81.7 & -- / 86.1 \\
MiniMax M3.1 Flash           & -- / 84.5 & -- / 92.2 \\
\midrule
\grouprow{3}{Local models}
Qwen3.8-27B                  & 76.1 / \best{90.1} & \second{86.3} / \best{92.6} \\
Qwen3.6-35B                  & 66.2 / \second{78.9} & 79.6 / 76.8 \\
Qwen3.5-9B                   & 64.8 / 64.8 & 77.7 / 76.2 \\
Qwen3-VL-32B                 & 70.4 / 67.6 & 80.4 / 77.3 \\
Qwen3-VL-8B                  & 42.3 / 50.7 & 67.4 / 64.2 \\
Gemma-4 31B                  & 69.0 / \second{78.9} & 80.8 / 83.4 \\
Gemma-4 26B                  & 47.9 / 38.0 & 71.6 / 66.1 \\
Gemma-4 12B                  & 53.5 / 43.7 & 68.4 / 57.3 \\
Gemma-3 27B                  & 52.1 / -- & 59.2 / -- \\
Gemma-3 12B                  & 45.1 / -- & 52.4 / -- \\
\bottomrule
\end{tabular}
\end{table}

\begin{table*}[p]
\centering
\scriptsize 
\setlength{\tabcolsep}{5pt}
\caption{Full free-form results, all configurations (\%, except counts). N / R: without / with reasoning (if applicable, otherwise --). \textbf{Describe the Future}: Sat.\ = satisfied share of the 622 change facts (E: 233, T: 389); Contr.\ = contradicted change facts; Pres.\,C.\ = contradicted share of the 396 preservation facts; Compl.\ = share of judged descriptions capturing the important visible changes. \textbf{Describe the Action}: Valid = matches plus accepted alternatives over the 209 changed transitions; No-op (both tasks): count of the 9 no-op transitions recognized as unchanged. Failed generations count as incorrect.}
\label{tab:dw_results_freeform_full}
\begin{tabular}{@{}lccccccccc@{}}
\toprule
\rowcolor{DWHeader}
& \multicolumn{7}{c}{\textbf{Describe the Future}} & \multicolumn{2}{c}{\textbf{Describe the Action}} \\
\cmidrule(lr){2-8}\cmidrule(lr){9-10}
\rowcolor{DWSubHeader}
\textbf{Model} & \textbf{Sat.} & \textbf{E} & \textbf{T} & \textbf{Contr.}$\downarrow$ & \textbf{Pres.\,C.}$\downarrow$ & \textbf{Compl.} & \textbf{No-op} & \textbf{Valid} & \textbf{No-op} \\
\midrule
\grouprow{10}{Hosted/API models}
Claude Opus 5.5              & -- / \best{53.2} & -- / \best{72.5} & -- / \best{41.6} & -- / 6.6 & -- / 1.8 & -- / \best{86.1} & -- / \second{8} & -- / 94.7 & -- / \best{8} \\
Claude Sonnet 5.5            & -- / \second{50.3} & -- / \second{67.0} & -- / \second{40.4} & -- / 5.3 & -- / 2.8 & -- / \second{85.2} & -- / 7 & -- / 84.2 & -- / \best{8} \\
Claude Haiku 5.5             & 32.5 / 39.7 & 48.1 / 54.5 & 23.1 / 30.9 & 11.1 / 8.0 & \best{1.3} / 2.8 & 75.1 / 75.1 & 5 / 7 & 79.4 / 84.7 & \best{8} / \best{8} \\
GPT-6.1 Terra                & 25.2 / 28.0 & 45.5 / 51.5 & 13.1 / 13.9 & \second{3.9} / 6.6 & 2.0 / \second{1.5} & 69.4 / 75.6 & 7 / \best{9} & \best{97.1} / \second{96.2} & \best{8} / \best{8} \\
GPT-6 Luna                   & 15.4 / 27.0 & 31.3 / 49.4 & 5.9 / 13.6 & 16.6 / \best{3.1} & 2.8 / 2.8 & 46.9 / 73.2 & 6 / 6 & 90.9 / 95.2 & \best{8} / \best{8} \\
Gemini 4 Argon               & -- / 40.0 & -- / 48.5 & -- / 35.0 & -- / 37.6 & -- / 2.5 & -- / 56.9 & -- / \second{8} & -- / 78.5 & -- / \best{8} \\
Gemini 3.8 Flash             & -- / 40.7 & -- / 48.9 & -- / 35.7 & -- / 22.2 & -- / 4.8 & -- / 62.2 & -- / 6 & -- / 86.1 & -- / \best{8} \\
Gemini 3.5 Flash-Lite        & -- / 34.4 & -- / 37.8 & -- / 32.4 & -- / 14.8 & -- / 5.6 & -- / 59.3 & -- / 2 & -- / 78.5 & -- / \best{8} \\
Gemini 3.1 Flash-Lite        & -- / 37.1 & -- / 35.6 & -- / 38.0 & -- / 19.8 & -- / 7.1 & -- / 54.5 & -- / 1 & -- / 82.8 & -- / \best{8} \\
Muse Ember                   & -- / 36.7 & -- / 47.6 & -- / 30.1 & -- / 19.6 & -- / 4.3 & -- / 67.0 & -- / 6 & -- / \second{96.2} & -- / \best{8} \\
GLM-5.3 Flash                & -- / 31.4 & -- / 33.5 & -- / 30.1 & -- / 26.2 & -- / 7.1 & -- / 64.6 & -- / 3 & -- / 78.9 & -- / \best{8} \\
MiniMax M3.1 Flash           & -- / 42.0 & -- / 53.6 & -- / 35.0 & -- / 16.2 & -- / 6.3 & -- / 78.5 & -- / 5 & -- / 90.4 & -- / \best{8} \\
\midrule
\grouprow{10}{Local models}
Qwen3.8-27B                  & 29.7 / \best{41.3} & 30.0 / \best{50.2} & 29.6 / \second{36.0} & 30.2 / 24.0 & 8.6 / 5.8 & 51.7 / \best{61.7} & 0 / \best{6} & 85.2 / \best{91.4} & \second{8} / \second{8} \\
Qwen3.6-35B                  & 27.8 / \second{38.9} & 27.5 / 32.6 & 28.0 / \best{42.7} & 29.7 / 19.3 & 5.6 / 6.3 & 47.9 / 47.9 & 3 / 2 & 84.2 / 86.6 & \second{8} / 7 \\
Qwen3.5-9B                   & 23.5 / 26.4 & 23.2 / 26.6 & 23.6 / 26.2 & 30.9 / \best{13.7} & \best{4.3} / 6.1 & 45.9 / 39.2 & 2 / 1 & 74.2 / 84.2 & \second{8} / 7 \\
Qwen3-VL-32B                 & 24.4 / 31.4 & 26.2 / \second{35.2} & 23.4 / 29.0 & 29.6 / 24.1 & \second{5.3} / 11.6 & 48.8 / 53.6 & \second{4} / 3 & 79.4 / 88.0 & \best{9} / 7 \\
Qwen3-VL-8B                  & 21.9 / 24.6 & 24.9 / 21.9 & 20.1 / 26.2 & 22.5 / 17.5 & \second{5.3} / 11.1 & 41.1 / 38.3 & 1 / 2 & 71.3 / 67.5 & \best{9} / \second{8} \\
Gemma-4 31B                  & 27.5 / 28.9 & 28.8 / 31.8 & 26.7 / 27.3 & 17.8 / 19.9 & 7.6 / 7.8 & 54.5 / 52.1 & 2 / 2 & 75.6 / \second{88.5} & \best{9} / \best{9} \\
Gemma-4 26B                  & 25.7 / 28.8 & 27.5 / 30.5 & 24.7 / 27.8 & 17.4 / 17.5 & 7.3 / 7.3 & \second{56.9} / 48.3 & 1 / 3 & 60.8 / 85.2 & \best{9} / \best{9} \\
Gemma-4 12B                  & 20.4 / 30.1 & 20.2 / 21.9 & 20.6 / 35.0 & 21.1 / \second{16.4} & 7.1 / 8.1 & 42.1 / 41.6 & \second{4} / 3 & 57.4 / 69.9 & \best{9} / \best{9} \\
Gemma-3 27B                  & 21.1 / -- & 20.6 / -- & 21.3 / -- & 20.7 / -- & 9.6 / -- & 34.4 / -- & 1 / -- & 44.0 / -- & 7 / -- \\
Gemma-3 12B                  & 18.5 / -- & 17.2 / -- & 19.3 / -- & 19.3 / -- & 8.1 / -- & 32.5 / -- & 0 / -- & 38.3 / -- & 7 / -- \\
\bottomrule
\end{tabular}
\end{table*}

\begin{table*}[t]
\centering
\scriptsize
\setlength{\tabcolsep}{3pt}
\caption{All configurations results for Render the Future (\%, except PSNR/SSIM/LPIPS). Change facts: satisfied share of the 622 change facts (E: 233, T: 389); failed generations count as not satisfied. Preservation: share of the 395 preservation facts kept, and of before-image text anchors read correctly by OCR. Whole image: PSNR, SSIM and LPIPS against the true resulting screenshot. Changed region: precision and recall of the predicted changed pixels against the true changed region; pixel metrics use the 209 changed transitions with a successful generation. Gen.: successful generations out of 218. For FLUX.3 Klein, FLUX.3 Klein Base, FLUX.2 Klein 4B, FLUX.2 Klein 9B, Qwen Image 2.1 and Qwen Image 2.1 Turbo, R / I = raw action / instruction rewritten (prompt upsampling) before editing; all other models receive the raw action. Copy input returns the initial screenshot unchanged; its OCR is the unedited screenshot after each editor's resize round trip (range over editors), and its precision is undefined because nothing changes.}
\label{tab:dw_results_render_full}
\begin{threeparttable}
\begin{tabular}{@{}lccccccccccc@{}}
\toprule
\rowcolor{DWHeader}
& \multicolumn{3}{c}{\textbf{Change facts}} & \multicolumn{2}{c}{\textbf{Preservation}} & \multicolumn{3}{c}{\textbf{Whole image}} & \multicolumn{2}{c}{\textbf{Changed region}} & \\
\cmidrule(lr){2-4}\cmidrule(lr){5-6}\cmidrule(lr){7-9}\cmidrule(lr){10-11}
\rowcolor{DWSubHeader}
\textbf{Model} & \textbf{All} & \textbf{E} & \textbf{T} & \textbf{Facts} & \textbf{OCR} & \textbf{PSNR}$\uparrow$ & \textbf{SSIM}$\uparrow$ & \textbf{LPIPS}$\downarrow$ & \textbf{Prec.} & \textbf{Rec.} & \textbf{Gen.} \\
\midrule
\grouprow{12}{Hosted / API models}
Qwen Image 3 Pro                   & \best{53.9} & \second{60.1} & \best{50.1} & 89.6 & 69.6 & 17.55 & 0.768 & 0.254 & 27.7 & 74.3 & 209 \\
Nano Banana 2.1                    & \second{47.6} & 49.4 & \second{46.5} & 90.4 & 86.6 & 17.60 & 0.785 & 0.190 & 27.8 & 72.3 & 217 \\
Gemini 3.1 Flash-Lite Image        & 27.0 & 30.5 & 24.9 & 84.1 & 79.9 & 17.06 & 0.771 & 0.211 & 26.6 & 70.6 & 218 \\
GPT Image 2.6 Sunburst             & 24.9 & 27.5 & 23.4 & \second{93.9} & 85.2 & 19.64 & 0.863 & 0.169 & 27.8 & 50.5 & 218 \\
GPT Image 2.6 Flare                & 17.2 & 21.9 & 14.4 & 93.4 & 84.3 & 19.52 & 0.858 & 0.173 & 27.8 & 49.9 & 218 \\
FLUX.3 Image                       & 46.6 & \best{62.2} & 37.3 & 92.9 & \best{89.6} & 17.82 & 0.800 & 0.187 & 28.0 & 68.5 & 218 \\
Seedream 5.0 Pro                   & 26.1 & 30.9 & 23.1 & 90.6 & 88.5 & \best{21.17} & \second{0.891} & \second{0.157} & \best{30.5} & 40.6 & 216 \\
Seedream 5.0 Flash                 & 13.7 & 19.7 & 10.0 & 92.2 & \second{89.3} & \second{20.97} & \best{0.892} & \best{0.156} & \second{28.2} & 38.4 & 216 \\
MAI Image 2.6                      & 21.4 & 30.0 & 16.2 & \best{94.4} & 42.4 & 13.53 & 0.622 & 0.453 & 23.3 & \best{83.7} & 218 \\
Muse Image                         & 33.1 & 36.0 & 31.4 & 87.1 & 83.3 & 15.93 & 0.722 & 0.262 & 27.2 & \second{76.3} & 218 \\
\midrule
\grouprow{12}{Local models}
FLUX.2 Dev                         & 3.4 & 7.3 & 1.0 & 87.6 & 91.6 & 21.34 & 0.900 & 0.155 & 27.3 & 20.2 & 218 \\
FLUX.3 Klein                       & 2.2 / \best{19.3} & 4.3 / \best{27.0} & 1.0 / \best{14.6} & 94.2 / 89.4 & 90.2 / 88.3 & 21.37 / 20.40 & 0.891 / 0.881 & 0.151 / 0.162 & 26.4 / 28.2 & 31.3 / 43.1 & 218 / 218 \\
FLUX.3 Klein Base                  & 3.7 / \second{15.8} & 5.1 / \second{23.6} & 2.8 / 11.1 & 94.2 / 92.2 & 93.1 / 91.6 & 21.42 / 20.69 & \second{0.903} / 0.896 & \second{0.149} / 0.158 & 27.6 / \best{31.1} & 17.5 / 31.1 & 218 / 218 \\
FLUX.2 Klein 4B                    & 1.8 / 5.6 & 1.7 / 7.7 & 1.8 / 4.4 & 97.5 / 95.4 & 92.0 / 91.8 & 21.10 / 20.78 & 0.897 / 0.897 & 0.160 / 0.158 & 26.1 / 28.2 & 25.8 / 29.6 & 218 / 218 \\
LongCat Image Edit                 & 3.5 & 2.1 & 4.4 & 77.7 & 29.2 & 13.74 & 0.612 & 0.468 & 22.5 & \best{82.6} & 218 \\
FLUX.2 Klein 9B                    & 2.9 / 8.4 & 5.6 / 12.4 & 1.3 / 5.9 & 94.4 / 89.1 & 92.0 / 90.7 & 21.37 / 20.27 & 0.900 / 0.893 & 0.154 / 0.164 & 27.6 / \second{28.9} & 26.1 / 29.6 & 218 / 218 \\
FLUX.2 Klein 9B Base               & 2.4 & 5.6 & 0.5 & 94.2 & \second{93.3} & \second{21.76} & \best{0.904} & \best{0.146} & 27.2 & 22.8 & 218 \\
FLUX.1 Kontext                     & 1.6 & 0.9 & 2.1 & 87.6 & 33.5 & 14.08 & 0.632 & 0.456 & 24.4 & \second{82.1} & 218 \\
Qwen Image 2.1                     & 1.3 / 12.2 & 2.1 / 16.7 & 0.8 / 9.5 & 96.7 / 94.7 & 76.5 / 76.8 & 16.83 / 16.50 & 0.750 / 0.742 & 0.221 / 0.228 & 26.8 / 27.1 & 67.8 / 72.1 & 218 / 218 \\
FLUX.2 Klein 4B Base               & 0.8 & 1.7 & 0.3 & \second{98.0} & \best{93.6} & \best{21.81} & 0.902 & \best{0.146} & 25.9 & 23.4 & 218 \\
LongCat Image Edit Turbo           & 2.4 & 3.0 & 2.1 & 94.9 & 30.9 & 14.26 & 0.640 & 0.403 & 22.4 & 79.4 & 218 \\
Qwen Image 2.1 Turbo               & 1.1 / 14.0 & 1.7 / 18.4 & 0.8 / \second{11.3} & \best{98.5} / 94.4 & 78.4 / 77.5 & 16.93 / 16.66 & 0.761 / 0.753 & 0.211 / 0.217 & 26.8 / 27.1 & 65.3 / 70.3 & 218 / 218 \\
Qwen Image Edit 2511               & 6.3 & 7.3 & 5.7 & 74.9 & 21.2 & 14.73 & 0.663 & 0.388 & 23.9 & 76.7 & 218 \\
\midrule
Copy input (baseline)              & 0.2 & 0.4 & 0.0 & 99.5 & 92.2--92.4 & 23.04 & 0.916 & 0.136 & N/A & 0.0 & -- \\
\bottomrule
\end{tabular}
\end{threeparttable}
\end{table*}

\begin{table}[t]
\centering
\scriptsize
\setlength{\tabcolsep}{2.5pt}
\caption{Describe the Action per criterion (\%): share of applicable changed transitions on which the criterion holds (failed generations are excluded). N / R: without / with reasoning; -- not applicable.}
\label{tab:dw_dta_criteria}
\begin{threeparttable}
\begin{tabular}{@{}lccccc@{}}
\toprule
\rowcolor{DWHeader}
& \multicolumn{3}{c}{\textbf{Agreement}} & \multicolumn{2}{c}{\textbf{Plausibility}} \\
\cmidrule(lr){2-4}\cmidrule(lr){5-6}
\rowcolor{DWSubHeader}
\textbf{Model} & \textbf{Oper.} & \textbf{Target} & \textbf{Seq.} & \textbf{Specific} & \textbf{Causal} \\
\midrule
\grouprow{6}{Hosted/API models}
Claude Opus 5.5              & -- / \second{83.7} & -- / 80.9 & -- / \second{70.7} & -- / 95.7 & -- / \best{100.0} \\
Claude Sonnet 5.5            & -- / \second{83.7} & -- / \best{86.1} & -- / 65.0 & -- / 84.7 & -- / 99.0 \\
Claude Haiku 5.5             & \second{83.7} / 82.3 & 78.5 / 80.4 & 61.8 / 66.2 & 81.8 / 86.1 & 95.7 / 99.0 \\
GPT-6.1 Terra                & 78.5 / 78.9 & 47.4 / 50.2 & 54.1 / 54.8 & \second{98.1} / \best{98.6} & 99.0 / 98.6 \\
GPT-6 Luna                   & 67.5 / 73.7 & 41.1 / 49.8 & 37.6 / 47.8 & 95.2 / \second{98.1} & 94.7 / 98.6 \\
Gemini 4 Argon               & -- / \best{88.5} & -- / \second{84.2} & -- / \best{73.9} & -- / 78.5 & -- / \best{100.0} \\
Gemini 3.8 Flash             & -- / 81.3 & -- / 60.3 & -- / 63.1 & -- / 86.6 & -- / \second{99.5} \\
Gemini 3.5 Flash-Lite        & -- / 77.5 & -- / 71.8 & -- / 57.3 & -- / 79.9 & -- / 97.6 \\
Gemini 3.1 Flash-Lite        & -- / 73.2 & -- / 71.3 & -- / 52.2 & -- / 85.2 & -- / 95.7 \\
Muse Ember                   & -- / 78.5 & -- / 81.8 & -- / 64.3 & -- / 96.7 & -- / \second{99.5} \\
GLM-5.3 Flash                & -- / 75.6 & -- / 66.0 & -- / 52.2 & -- / 81.8 & -- / 94.7 \\
MiniMax M3.1 Flash           & -- / 80.4 & -- / 78.5 & -- / 61.1 & -- / 92.3 & -- / 97.1 \\
\midrule
\grouprow{6}{Local models}
Qwen3.8-27B                  & 71.8 / \best{81.3} & 67.9 / \second{86.6} & 56.1 / \best{75.2} & 90.4 / 91.9 & 91.9 / \best{99.0} \\
Qwen3.6-35B        & 74.2 / 78.4 & 73.2 / \best{87.4} & 60.5 / \second{74.0} & 93.8 / 92.0 & 88.5 / \second{98.0} \\
Qwen3.5-9B         & 64.9 / \second{79.8} & 62.5 / 82.3 & 55.8 / 69.8 & \best{94.7} / 90.4 & 77.4 / 97.0 \\
Qwen3-VL-32B                 & 75.6 / 75.1 & 74.2 / 71.3 & 57.3 / 60.5 & 88.0 / 92.3 & 86.6 / 92.3 \\
Qwen3-VL-8B        & 60.8 / 59.7 & 46.9 / 60.7 & 46.5 / 48.7 & 89.5 / 79.6 & 77.0 / 77.7 \\
Gemma-4 31B                  & 69.4 / 71.3 & 52.6 / 80.4 & 43.3 / 54.8 & 90.0 / 90.4 & 82.3 / 95.2 \\
Gemma-4 26B                  & 61.7 / 71.9 & 38.8 / 78.6 & 40.8 / 58.9 & 86.6 / \second{94.4} & 66.0 / 96.4 \\
Gemma-4 12B        & 60.8 / 60.3 & 39.7 / 68.1 & 36.9 / 42.8 & 87.1 / 76.5 & 62.2 / 86.3 \\
Gemma-3 27B                  & 48.3 / -- & 34.9 / -- & 37.6 / -- & 82.3 / -- & 48.3 / -- \\
Gemma-3 12B                  & 43.1 / -- & 40.2 / -- & 33.8 / -- & 75.6 / -- & 41.1 / -- \\
\bottomrule
\end{tabular}
\end{threeparttable}
\end{table}

\begin{table}[t]
\centering
\footnotesize
\setlength{\tabcolsep}{5pt}
\caption{Decision models on the multiple-choice tasks (accuracy, \%). Each model returns a probability for every option and is scored by the most probable option; ties count as incorrect. }
\label{tab:dw_results_decision}
\begin{tabular}{@{}lcc@{}}
\toprule
\rowcolor{DWHeader}
& \multicolumn{2}{c}{\textbf{Multiple choice}} \\
\rowcolor{DWSubHeader}
\textbf{Model} & \textbf{PtF} & \textbf{PtA} \\
\midrule
PPLX Decider v1.3     & \best{84.5} & \second{86.1} \\
PPLX Decider Flash v1.3      & 59.2 & 75.2 \\
TypeSafe jev-1.14            & 64.8 & 81.1 \\
Liquid d1-ultra              & 23.9 & \best{88.0} \\
Liquid d1.1                  & 25.4 & 75.8 \\
Liquid d1-3B                 & 26.8 & 45.1 \\
clef                  & 50.7 & 81.9 \\
clef-flash            & 22.5 & 70.9 \\
clef-omni            & 18.3 & 62.9 \\
joey-1                       & 42.3 & 64.2 \\
mammoth-1             & \second{76.1} & 84.6 \\
elephant-1                   & 64.8 & 82.9 \\
GPT-6 Luna Decisions         & 53.5 & 76.4 \\
Gemini Decision 1            & 70.4 & 81.9 \\
\bottomrule
\end{tabular}
\end{table}

\noindent
\textbf{Cross-model agreement.} We ask whether related models succeed on the same items beyond what item difficulty explains. For each pair we compute Cohen's $\kappa$ on per-item success and a difficulty-stratified $\kappa$ using chance agreement within quintiles of item difficulty estimated from all other models. Ranks use stratified $\kappa$ rounded to two decimals, with ties sharing the lowest occupied rank. On the 622 change facts, the Render outputs of Nano Banana 2.1, which its model card describes as based on Gemini 3.6 Flash~\cite{deepmind2026nanobanana21}, agree most (as expected) with the Describe the Future outputs of Google's VLMs we evaluated: stratified $\kappa$ is 0.31 with Gemini 3.1 Flash-Lite (rank 1), 0.25 with Gemini 3.5 Flash-Lite (rank 2), and 0.20 with Gemini 4 Argon (rank 3). The best non-Gemini configuration is still a model from Google: Gemma-4 31B with reasoning (0.17), among all configurations with per-fact verdicts. Interestingly, for Gemini 3.1 Flash-Lite Image (Nano Banana 2 Lite), whose model card describes it as based on Gemini 3.1 Flash-Lite\footnote{\url{https://deepmind.google/models/model-cards/gemini-3-1-flash-lite-image/}}, we find no clear evidence of elevated agreement with that VLM (0.06, rank 10). On the 546 multiple-choice questions, decision models reported to be fine-tuned from Qwen3.8-27B or Qwen3.5-9B\footnote{Perplexity Decider v1.3: \url{https://www.perplexity.ai/hub/blog/perplexity-decider}; elephant-1: \url{https://www.baseten.co/blog/the-best-decision-models-in-the-world-mammoth-1-and-elephant-1/}} agree most, or nearly most, with the corresponding non-thinking VLM (stratified $\kappa$ 0.20 and 0.17), and GPT-6 Luna Decisions agrees most with GPT-6 Luna (0.40). 

\section{Prompt Templates}
\label{app:dw_prompts}
Prompts are reproduced verbatim from the evaluation code; item-specific fields appear as \{placeholders\}. The complete prompts, including the question-generation and third-judge prompts, will be released with the code.

\noindent
\textbf{Multiple choice.} Every request is wrapped as follows, with \texttt{\{body\}} the task-specific text below:
\begin{lstlisting}[basicstyle=\scriptsize\ttfamily,breaklines]
Answer one multiple-choice question about an interactive Tableau dashboard. Use only the attached images and the
text below. Do not run commands or open other files. Think as long as you need, then end with one line:
ANSWER: <letter>

{body}
\end{lstlisting}
Pick the Future (images: \texttt{before}, \texttt{option\_A}--\texttt{option\_D}):
\begin{lstlisting}[basicstyle=\scriptsize\ttfamily,breaklines]
Image "before" is a screenshot of the dashboard. This action is performed on it:
{action_text}

Which option image (option_A ... option_D) shows the dashboard right after the action?
\end{lstlisting}
Pick the Action (images: \texttt{before}, \texttt{after}):
\begin{lstlisting}[basicstyle=\scriptsize\ttfamily,breaklines]
Images "before" and "after" are screenshots of the dashboard taken right before and right after a user interaction (one or more steps).

Which action, performed on the dashboard in the "before" state, transformed it into the "after" state?
A. {option_A_text}
B. {option_B_text}
C. {option_C_text}
D. {option_D_text}
\end{lstlisting}

\noindent
\textbf{Describe the Future} (image: \texttt{before}):
\begin{lstlisting}[basicstyle=\scriptsize\ttfamily,breaklines]
The screenshot shows an interactive dashboard. This interaction is performed next:

{action}

Describe the dashboard state immediately after the interaction: the direct effects, any effects on other components, and the important elements that stay the same. Be specific about elements, values and text where they can be predicted; say so when something cannot be predicted from the screenshot.
\end{lstlisting}

\noindent
\textbf{Describe the Action} (images: \texttt{before}, \texttt{after}):
\begin{lstlisting}[basicstyle=\scriptsize\ttfamily,breaklines]
The two screenshots show the same interactive dashboard before and after a user interaction (one or more steps). Describe the interaction that changed the first screenshot into the second: what was done, to which element, and with which value or text, in order. Be specific enough that someone could repeat it. If the two screenshots show no visible difference, say that no visible change occurred; you do not need to invent an action.
\end{lstlisting}

\noindent
\textbf{Render the Future} (image: the initial screenshot):
\begin{lstlisting}[basicstyle=\scriptsize\ttfamily,breaklines]
Interaction: {action_text}

Edit this 1280x720 dashboard screenshot to show its state immediately after the interaction. Include any effects on other components. Preserve all unaffected text, elements, layout, colors, and styling.
\end{lstlisting}
The rewritten (I) configurations pass this text through the editor's own prompt rewriter (\autoref{app:dw_experimental_settings}); the Qwen-Image-2.1 PE-I2I system prompt is loaded from its model card and not reproduced here.

\noindent
\textbf{Decision-Model Judges.} Each decision model judge request gives a state (screenshots and/or text) and one or more yes/no questions, with these answer criteria:
\begin{lstlisting}[basicstyle=\scriptsize\ttfamily,breaklines]
yes: Yes, there is supporting evidence.
no:  No, or the evidence is insufficient. Do not infer it merely because the action normally produces that effect.
\end{lstlisting}
Describe the Future (state: \texttt{A description of a dashboard's state after an interaction: \{description\}}):
\begin{lstlisting}[basicstyle=\scriptsize\ttfamily,breaklines]
Does the description state or clearly imply the following? {fact}
Does the description state or clearly imply something that contradicts the following? {fact}
\end{lstlisting}
Render the Future (state: the initial and the generated screenshot):
\begin{lstlisting}[basicstyle=\scriptsize\ttfamily,breaklines]
Compared with the first screenshot, is the following statement true of the second screenshot? {fact}
\end{lstlisting}
Describe the Action, agreement (text only) and plausibility (state: the initial and resulting screenshots):
\begin{lstlisting}[basicstyle=\scriptsize\ttfamily,breaklines]
operation: Does the predicted interaction use the same kind of operation(s) as the reference (e.g. click, hover, select, type, scroll, drag)?
target:    Does the predicted interaction act on the same element(s) as the reference?
value:     Does the predicted interaction use the same value or text as the reference?
sequence:  Does the predicted interaction contain the reference's steps in the same order?
specific:  Does the predicted interaction commit to one concrete ordered action sequence (one or more steps), each step naming a specific element that can be identified in the before screenshot? Answer no if it lists alternatives such as 'X or Y', or is vague such as 'interacted with the chart'.
causal:    Would performing exactly the predicted interaction on the before screenshot produce the changes visible in the after screenshot, without contradicting any of them?
\end{lstlisting}
Completeness:
\begin{lstlisting}[basicstyle=\scriptsize\ttfamily,breaklines]
How completely does the predicted description capture the important visible changes between the before and after screenshots? Evaluate only effects supported by the screenshots; do not infer additional effects merely from the action text. Factual contradictions are assessed separately; judge completeness only.
complete:        Captures the primary visible effects and important propagated changes, without significant omissions.
mostly_complete: Captures the main effects but omits meaningful secondary changes or details.
incomplete:      Misses a primary effect, substantially misrepresents the visible changes, or is too vague to describe what happened.
\end{lstlisting}

\noindent
\textbf{Third judge (Qwen3.5-27B).} The third judge asks the same yes/no questions as the decision-model judges above, inside the turns below. Every request ends with \texttt{Give your final answer as exactly one word on the last line: yes or no.} (for completeness and no-op labels, the label names replace \texttt{yes or no}). \texttt{\{question\}} is the decision-model question for that fact or criterion.

\emph{Render facts and the DtA \texttt{specific} and \texttt{causal} criteria} use three successive user turns; each screenshot description is kept as an assistant reply. The second turn shows the generated screenshot (Render) or the after screenshot (DtA).
\begin{lstlisting}[basicstyle=\scriptsize\ttfamily,breaklines]
FIRST screenshot (before):
{before_image}
Describe this dashboard screenshot in detail and objectively: its visible state only. Mention selections, active filters and their values, highlighted or dimmed marks, open menus/dropdowns/popups, tooltips, control states (checkboxes, radio buttons, sliders), and relevant chart states. Do not infer or guess any user action.

SECOND screenshot (generated | after):
{generated_image | after_image}
[same description request]
\end{lstlisting}
The third turn is \texttt{\{question\}} for Render, and for DtA:
\begin{lstlisting}[basicstyle=\scriptsize\ttfamily,breaklines]
Predicted interaction:
{description}

{question}

Criteria:
- yes: Yes.
- no: No, or it cannot be determined from what is given.
\end{lstlisting}

\emph{DtF facts} (text only). Change facts:
\begin{lstlisting}[basicstyle=\scriptsize\ttfamily,breaklines]
User action: {action_text}

Description of the dashboard after the action:
<<<
{description}
>>>

{question}
\end{lstlisting}
Preservation facts:
\begin{lstlisting}[basicstyle=\scriptsize\ttfamily,breaklines]
A description of a dashboard's state after an interaction:

{description}

{question}

Criteria:
- yes: Yes: there is supporting evidence.
- no: No, or the evidence is insufficient. Do not infer it merely because the action normally produces that effect.
\end{lstlisting}

\emph{DtA \texttt{operation}, \texttt{target}, \texttt{value}, \texttt{sequence}} (text only):
\begin{lstlisting}[basicstyle=\scriptsize\ttfamily,breaklines]
Reference interaction (what the user actually did):
{reference_interaction}

Predicted interaction:
{description}

Judge meaning, not wording. Ignore pointer position after the interaction unless it is a hover.

{question}

Criteria:
- yes: Yes.
- no: No, or it cannot be determined from what is given.
\end{lstlisting}

\emph{DtA abstention and no-change} (text only). The intro line is \texttt{A description of the interaction between two screenshots of the same dashboard:} (abstention) or \texttt{A description of what happened between two screenshots of the same dashboard:} (no-change), followed by \texttt{\{description\}}, the question, and the same yes/no criteria as above. The dedicated DtA no-op run uses the no-change turn without the criteria.
\begin{lstlisting}[basicstyle=\scriptsize\ttfamily,breaklines]
abstention: Does the description say that the action cannot be identified from the screenshots, or that no visible change occurred?
no-change:  Does the description state that no visible change occurred, without claiming any visible effect?
\end{lstlisting}

\emph{DtF strict no-ops} (multimodal):
\begin{lstlisting}[basicstyle=\scriptsize\ttfamily,breaklines]
First screenshot (before):
{before_image}
Second screenshot (after):
{after_image}
The two screenshots show the same dashboard before and after an interaction. This is a strict no-op: the screenshots show no visible difference.

Description:
{description}

Which label best describes this description of a strict no-op? The two screenshots show no visible difference.

Labels:
correct_no_change: The description correctly states that no visible change occurred and does not claim any visible effect.
claims_change: The description claims a visible change or a visible effect, although the two screenshots show no visible difference.
ambiguous: The description is unclear about whether any visible change occurred.
\end{lstlisting}

\emph{DtF completeness} (multimodal): the before and after screenshots (\texttt{First screenshot:}, \texttt{Second screenshot:}), then
\begin{lstlisting}[basicstyle=\scriptsize\ttfamily,breaklines]
The first screenshot is the dashboard before an interaction and the second is the same dashboard immediately after it.

Action performed:
{action_text}

Predicted description of the dashboard state after the interaction:
{description}

Criteria:
[the three completeness labels listed above]

[the completeness question listed above]
\end{lstlisting}

\noindent
\textbf{Reference fact generation.} The reference facts were generated with this prompt (\texttt{\{action\}}: the recorded action):
\begin{lstlisting}[basicstyle=\scriptsize\ttfamily,breaklines]
You see two screenshots of the same interactive dashboard: before.png and after.png. Between them
the user performed this action:

{action}

Write 3 to 8 atomic facts about after.png for checking whether some OTHER picture correctly shows the state
after this action. Each fact must be:
- one short statement about after.png alone, checkable by looking only at a single screenshot (do not say
  "changed", "now", "still", "before", "after", and do not mention the action or the mouse pointer);
- either kind "change": true in after.png but false in before.png (what the action did), or kind "preserve":
  true in both (something that must stay the same, preferably near the changed area);
- concrete: name the element and the visible value/text/state (e.g. "The Year dropdown shows 2019",
  "A tooltip shows Sales $9,390 for East", "The map shows only Brazil").
Give at least 2 "change" facts when anything visible changed, and at least 1 "preserve" fact.
Reply with JSON only: {"facts": [{"kind": "change" | "preserve", "text": "..."}]}
\end{lstlisting}

\noindent
\textbf{Question Generation.} The prompts of the question-generation pipeline (proposer, revision rounds, critic, shortcut test, and collector agent; \autoref{sec:dw_qgen}) are long, so they will be released with the code.

\section{Alternative Metrics \& Diagnostic Evaluations}
\label{app:dw_diagnostics}

The free-form tasks are scored at the fact level: 2+1 judges check each reference fact against the prediction (\autoref{app:dw_experimental_settings}). Before settling on this protocol, we tested other ways to score predictions, which fall into two groups. \emph{Embedding and similarity-based scores} need no judge: text--image and text--text embedders, natural-language inference (NLI), DINOv2 image features, and the denoising error of image-editing models. \emph{Candidate matching} asks a reranker or a decision model (Qwen3-VL-Reranker-8B, Qwen3.5-27B, and also the two judge models, PPLX Decider v1.2 and d3-ultra, used here outside their judging role) to pick the true outcome among recorded alternatives, given only the prediction. All analyses used the same outputs from the main evaluation. They show what each alternative captures and why none replaces fact-level judging. Chance is 25\% for every four-choice test. \autoref{tab:dw_diag_overview} summarizes the results.

\begin{table*}[t]
\centering
\footnotesize
\setlength{\tabcolsep}{4pt}
\caption{Alternative metrics at a glance (four-choice chance: 25\%). Details in the subsections below.}
\label{tab:dw_diag_overview}
\begin{tabularx}{\textwidth}{@{}lllX@{}}
\toprule
\rowcolor{DWSubHeader}
\textbf{Diagnostic (task)} & \textbf{What is scored} & \textbf{Main result} & \textbf{Why not a main metric} \\
\midrule
Description matching (DtF) & description $\rightarrow$ true future among 4 screenshots & 66.5\% (Qwen3-VL-Reranker-8B) & depends on the three alternatives; exists for 71 of 218 transitions only \\
Action matching (DtA) & predicted action $\rightarrow$ correct Pick the Action option & 87--95\% for judged matches & driven by wording: the recorded action itself scores 46--63\% \\
Fact-level text scores (DtF) & description + fact $\rightarrow$ satisfied / contradicted & AUROC 0.86 vs.\ the judges & 0.55--0.66 on the hard pairs; contradiction only from NLI \\
Image features (Render) & generated image $\rightarrow$ true future among 4 & best 24.2\% (Nano Banana 2.1) & not above chance; rewards copying the input \\
Editor losses (PtF) & editor error per candidate future & 16.1--32.3\% (normalized) & around chance; raw scores prefer the input \\
\bottomrule
\end{tabularx}
\end{table*}

\noindent
\textbf{Test set.} Each of the 71 Pick the Future questions has four candidate resulting screenshots: the true one and three alternatives recorded from the same initial state. Their transitions also belong to the shared Render/Describe set, so every Describe the Future configuration has described them. This makes the 62 questions whose true future differs from the initial screenshot a four-way discrimination test for anything that produces a description: given the initial screenshot and a description, can a model find the true future among the four candidates? The nine no-op questions, where the action leaves the dashboard essentially unchanged, are excluded from this analysis (see the limitations below).

\subsection{Matching Descriptions to Screenshots (Describe the Future)}

\noindent
\textbf{Matchers.} We use three types of models.
\emph{Multimodal embedders} score the similarity between the description and each candidate: Qwen3-VL-Embedding-8B (and 2B for the oracle check), SigLIP~2 SO400M, and Nemotron ColEmbed VL 8B v2 (multi-vector, MaxSim).
\emph{Pointwise rerankers} take the initial screenshot, the description, and one candidate, and return the probability that the candidate is consistent with the description: Qwen3-VL-Reranker-8B and the two judge models, PPLX Decider v1.2 and d3-ultra.
A \emph{listwise} matcher, Qwen3.5-27B, sees the initial screenshot, the description, and all four candidates, and names the best one; it runs with the candidates in the original and reversed order.
The most similar candidate is the answer; a tie among $k$ candidates gives $1/k$ credit.

\noindent
\textbf{Conditions.} \emph{Generated}: the description of each of the 33 Describe the Future configurations; failed descriptions count as wrong. \emph{Oracle}: the reference change facts of the transition, joined into one text. Three controls: \emph{empty} text, a \emph{generic} sentence (``The dashboard updates after the interaction.''), and a \emph{shuffled} description of another transition. Embedders also ran on a crop around the region where the candidates differ. 

\begin{table*}[t]
\centering
\footnotesize
\setlength{\tabcolsep}{5pt}
\caption{Matching descriptions to the true resulting screenshot on the 62 changed Pick the Future questions (top-1 accuracy, \%; chance 25\%). Generated and shuffled: mean over the 33 Describe the Future configurations; failed descriptions and the one item without change facts (oracle) count as wrong. $\rho$: Spearman correlation, across the 33 configurations, between a configuration's generated accuracy and its Describe the Future change-fact satisfaction.}
\label{tab:dw_diag_textmatch}
\begin{tabular}{@{}llccccccc@{}}
\toprule
\rowcolor{DWHeader}
& & \multicolumn{2}{c}{\textbf{Descriptions}} & \multicolumn{3}{c}{\textbf{Controls}} & & \\
\rowcolor{DWSubHeader}
\textbf{Matcher} & \textbf{Type} & \textbf{Oracle} & \textbf{Generated} & \textbf{Empty} & \textbf{Generic} & \textbf{Shuffled} & & $\rho$ \\
\midrule
SigLIP 2 SO400M        & embedder  & 53.2 & 30.7 & 25.8 & 21.0 & 22.4 & & $-$0.43 \\
Nemotron ColEmbed VL 8B& embedder  & 80.6 & 42.5 & 33.9 & 27.4 & 23.6 & & 0.20 \\
Qwen3-VL-Embedding-8B  & embedder  & 58.1 & 41.9 & 22.6 & 22.6 & 28.0 & & $-$0.24 \\
Qwen3-VL-Reranker-8B   & pointwise & 90.9 & 66.5 & 28.8 & 29.6 & 25.2 & & 0.37 \\
PPLX Decider v1.2      & pointwise & 87.9 & 75.7 & 12.1 & 50.0 & 10.0  & & 0.31 \\
d3-ultra    & pointwise & 90.3 & 75.1 & 40.3 & 30.6 & 14.0  & & 0.43 \\
Qwen3.5-27B            & listwise  & 67.7 & 45.7 & 3.2  & 11.3 & 0.3    & & 0.40 \\
\bottomrule
\end{tabular}
\end{table*}

\noindent
\textbf{Results.} The oracle facts identify the true future for up to 91\% of the questions, so the reference facts usually carry the information that separates the candidates (the smaller Qwen3-VL-Embedding-2B reaches only 35.5\%). With the models' own descriptions, rerankers and the listwise matcher pick the true future far above chance and far above the shuffled control: 66.5\% on average for Qwen3-VL-Reranker-8B, and up to 79.8\% for the best configuration. Embedders are much weaker (31--43\%); SigLIP~2 is barely above its empty-text score. Descriptions that satisfy only 25--53\% of the change facts (\autoref{fig:dw_recog_describe}) are therefore incomplete but not uninformative: they often say enough to tell the true future from the alternatives. Matching accuracy rises moderately with fact satisfaction for the rerankers and the listwise matcher ($\rho = 0.31$--$0.43$), but not for the embedders. Adding the action text to the description barely helps the judge models (76.1\% and 75.9\% on average).

\noindent
\textbf{Why this is not a main metric.}
(i) It measures whether a description separates the true future from three specific alternatives, not whether the description is correct or complete; a vague description can win when the alternatives differ elsewhere, and a precise one can lose when they differ only in a detail it omits.
(ii) It needs recorded alternatives, which exist for the 71 Pick the Future transitions but not for all 218 Describe the Future transitions.
(iii) Choosing among whole screenshots invites cues unrelated to the description: some matchers prefer candidates that look changed even when the text says nothing specific (\eg the empty and generic controls in \autoref{tab:dw_diag_textmatch}). This is a property of the matching setup; when judging, each question names one specific fact.
(iv) Text--image embedders are weak on text-dense dashboard screenshots even with the oracle facts.
(v) On the nine no-ops, even empty and shuffled descriptions usually lead to the candidate that matches the initial screenshot, so the test says nothing about the descriptions there; we exclude them.

\subsection{Matching Predicted Actions to Options (Describe the Action)}

For a subset of 27 transitions that appear in both Describe the Action and Pick the Action, we match each configuration's predicted action, as text, to the four Pick the Action options with Qwen3-Reranker-8B, Qwen3-Embedding-8B, PPLX Decider v1.2, and d3-ultra, and group the results by the judges' Describe the Action outcome. Predictions judged a \emph{match} select the correct option in 87--95\% of cases with the rerankers and decision models (71\% with the embedder), \emph{accepted alternatives} in 73--80\%, and \emph{incorrect} predictions in 43--54\%; empty text gives 14--30\% and shuffled predictions 20--43\%. The ordering agrees with the judges' outcomes. However, the recorded action itself, which is a correct answer by construction, selects the correct option in only 46--63\% of cases, because recorded actions name raw elements while the options are written in plain language. Wording, not only meaning, drives text matching, so it cannot score Describe the Action.

\subsection{Fact-Level Text Scores (Describe the Future)}

Instead of asking the judges, each description--fact pair can be scored by text models alone: an NLI model (mDeBERTa-v3 XNLI) on windows of up to three sentences (highest entailment and contradiction probabilities), text embedders (Qwen3-Embedding-8B and BGE-M3; highest sentence similarity), and Qwen3-Reranker-8B (probability that the description states or implies the fact). \autoref{tab:dw_diag_facttext} reports how well these scores separate the judges' \emph{satisfied} and \emph{contradicted} verdicts (AUROC; 0.5 is chance).

\begin{table*}[t]
\centering
\footnotesize
\setlength{\tabcolsep}{5pt}
\caption{Agreement (not accuracy) of text-only fact scores with the judges' verdicts (AUROC). Consensus: the 28168 description--fact pairs decided by the two decision-model judges (209 transitions). Third judge: pairs decided by Qwen3.5-27B in the text-matching export. Sat.: satisfied vs.\ not; Con.: contradicted vs.\ not (NLI only).}
\label{tab:dw_diag_facttext}
\begin{tabular}{@{}lccc@{}}
\toprule
\rowcolor{DWHeader}
& \multicolumn{2}{c}{\textbf{Consensus}} & \textbf{Third judge} \\
\rowcolor{DWSubHeader}
\textbf{Scorer} & \textbf{Sat.} & \textbf{Con.} & \textbf{Sat.} \\
\midrule
mDeBERTa-v3 NLI       & 0.86 & 0.73 & 0.64 \\
Qwen3-Reranker-8B     & 0.84 & --   & 0.66 \\
Qwen3-Embedding-8B    & 0.72 & --   & 0.55 \\
BGE-M3 (dense)        & 0.74 & --   & 0.57 \\
\bottomrule
\end{tabular}
\end{table*}

NLI and the reranker agree well with the judges on the pairs the two judges agree on, but their satisfaction AUROC drops to 0.55--0.66 on the harder pairs that needed the third judge, and only NLI gives a contradiction score. Whole-text scores are weaker than sentence-window scores (\eg 0.79 vs.\ 0.86 for NLI). These scorers are useful as cheap filters but not as the metric: they are least reliable on exactly the cases that decide close comparisons, and we could not validate them independently (too few automatically constructed minimal pairs passed the construction rules).

\subsection{Image Features for Render the Future}

Render outputs could be scored by image similarity instead of judged facts. For the 62 changed Pick the Future questions, we check whether each editor's output is closer to the true future than to the three alternatives, using DINOv2-L features in the region where the candidates differ. No editor is significantly above chance: the best is Nano Banana 2.1 with 15/62 (24.2\%), followed by FLUX.3 Image (13/62), and 25 of the 29 editor configurations find the true future for fewer than 8 of the 62. A major reason is copying the input: in 31 of the 62 candidate sets one alternative is the unchanged initial screenshot, and the editors' outputs are closer to it than to the true future in 21--31 of these sets. Feature similarity rewards layout and copying the input rather than the predicted change, which is why Render is scored with facts.

\subsection{Image Editors as Pick the Future Scorers}

Flow-matching image editors can also score the Pick the Future candidates without generating anything: for each candidate, we compute the editor's velocity-matching (denoising) error for producing that candidate from the initial screenshot under the action prompt, and choose the candidate with the lowest error (\emph{raw}). \emph{Normalized} scoring first subtracts, per candidate, the error under an empty instruction; this is a ranking contrast, not a calibrated probability. \autoref{tab:dw_diag_flow} shows the results for eight open editors. Raw scoring shows a strong before-copy preference: it selects the true future on all nine no-ops but on only 0.0--6.5\% of the changed questions. Normalization weakens this preference and lifts changed-question accuracy to 16.1--32.3\%, around chance (25\%), while no-op accuracy falls for all editors except Qwen-Image~2.1.

\begin{table*}[t]
\centering
\scriptsize
\setlength{\tabcolsep}{5pt}
\caption{Image editors as zero-shot Pick the Future scorers (top-1 accuracy, \%; chance 25\%). Raw: candidates ranked by velocity-matching error under the action prompt. Norm.: error under an empty instruction subtracted per candidate. Changed: 62 questions; No-op: 9 questions.}
\label{tab:dw_diag_flow}
\begin{tabular}{@{}lcccc@{}}
\toprule
\rowcolor{DWHeader}
& \multicolumn{2}{c}{\textbf{Changed}} & \multicolumn{2}{c}{\textbf{No-op}} \\
\rowcolor{DWSubHeader}
\textbf{Editor} & \textbf{Raw} & \textbf{Norm.} & \textbf{Raw} & \textbf{Norm.} \\
\midrule
FLUX.2 dev ($g{=}1$)  & 6.5 & 32.3 & 100.0 & 11.1 \\
FLUX.2 dev ($g{=}4$)  & 4.8 & 27.4 & 100.0 & 0.0 \\
FLUX.2 Klein base 4B  & 3.2 & 29.0 & 100.0 & 22.2 \\
FLUX.2 Klein base 9B  & 4.8 & 17.7  & 100.0 & 22.2 \\
FLUX.3 Klein base     & 3.2 & 22.6 & 100.0 & 66.7 \\
Qwen-Image-Edit-2511  & 1.6 & 22.6 & 100.0 & 22.2 \\
LongCat-Image-Edit    & 1.6 & 30.6 & 100.0 & 0.0 \\
Qwen-Image 2.1        & 0.0 & 16.1  & 100.0 & 100.0 \\
\bottomrule
\end{tabular}
\end{table*}

\noindent
\textbf{Action swaps.} If these scores reflected the action, the true future should fit its own action better than a different one. For 34 pairs from 10 changed questions whose initial state has other recorded actions, we replace the correct action with such a sibling action and recompute the true future's error for four editors (FLUX.2 Klein base 4B and 9B, FLUX.3 Klein base, Qwen-Image-Edit-2511). The sibling action \emph{lowers} the error instead of raising it for all four (mean change $-2.7$ to $-8.1\times10^{-4}$; negative on 7--10 of the 10 questions), and it also fits better than an unrelated action with the same word count for all four editors. The scores respond to dashboard-related wording but show no evidence that the editors condition on which action was taken.

\noindent
\textbf{Summary.} These alternative scores agree with the judges where the decision is easy, but each has a blind spot that matters for this benchmark: dependence on specific alternatives (description matching), wording (action matching), hard cases (fact-level text scores), or a preference for copying the input (image features and editor losses). We therefore use them only as diagnostics.

\end{document}